\documentclass{article}
\usepackage[preprint]{tmlr}

\usepackage{amsmath,amssymb,amsthm,mathtools,bm}
\usepackage{booktabs}
\usepackage{array}
\usepackage{microtype}
\usepackage{enumitem}
\usepackage{graphicx}
\usepackage{xcolor}
\usepackage{tikz}
\usetikzlibrary{arrows.meta,positioning,calc,decorations.pathreplacing}
\usepackage{algorithm}
\usepackage{algpseudocode}
\usepackage{hyperref}
\usepackage[normalem]{ulem}
\usepackage[nameinlink,noabbrev]{cleveref}
\hypersetup{colorlinks=true,linkcolor=black,citecolor=black,urlcolor=black}

\definecolor{softgray}{gray}{0.94}
\definecolor{midgray}{gray}{0.55}
\definecolor{darkgray}{gray}{0.25}

\newcommand{\E}{\mathbb{E}}
\newcommand{\R}{\mathbb{R}}
\newcommand{\Cov}{\operatorname{Cov}}
\newcommand{\Var}{\operatorname{Var}}
\newcommand{\tr}{\operatorname{tr}}

\newcommand{\dd}{\mathrm{d}}

\newcommand{\vstar}{v^\star}
\newcommand{\astar}{a^\star}
\newcommand{\SigU}{\Sigma_U}
\newcommand{\crit}{\mathcal{C}}

\newcommand{\pathx}{\xi}
\newcommand{\refdens}{r}

\newcommand{\eps}{\varepsilon}

\newcommand{\rev}[1]{#1} 
\newcommand{\revg}[1]{#1} 

\newtheorem{theorem}{Theorem}
\newtheorem{proposition}{Proposition}

\newtheorem{corollary}{Corollary}
\theoremstyle{definition}

\theoremstyle{remark}
\newtheorem{remark}{Remark}

\title{Where to Learn the Flow: Adaptive Collocation for Flow Matching}

\author{
    \name Yongchao Huang \email yongchao.huang@abdn.ac.uk \\
    \addr Department of Computing Sciences \\
    University of Aberdeen
    \AND
    \name Seongmin Kim \email zlatjdals@ewha.ac.kr \\
    \addr Human-Centered Artificial Intelligence Research Institute \\
    Ewha Womans University
}

\begin{document}

\maketitle

\begin{abstract}
\rev{Flow matching (FM) trains a neural velocity field by regression onto the velocities of paths joining source and target samples, at training times typically drawn from a single schedule shared by all pairs. Yet paths are not equally hard to learn everywhere: some pass through regions where many paths cross in conflicting directions, while others pass only through regions where flow is simple. We propose \emph{pair-conditioned adaptive collocation}, in which each source-target pair $(x_0,x_1)$ draws its training times from its own distribution $q_\phi(t\mid x_0,x_1)$, concentrated where its path is difficult, while importance weighting keeps the original FM objective, and the velocity field it targets, unchanged. Our main signal of difficulty is the local disagreement between path directions, measured by the conditional covariance $\Sigma_U$ around the mean velocity $v^\star$; other signals include acceleration, curvature, sensitivity, solver error, and the training loss and gradient. We show that the reweighting is essential for pair-dependent schedules, derive the variance-minimizing schedules that practical signals should approximate, and show that a practical schedule lowers the variance exactly when it is closer to them, in the $\chi^2$ sense, than the standard schedule is. Mixing with the standard schedule bounds the worst-case increase in variance, and, when gradient noise dominates, lower variance reduces the number of training steps sufficient to approach a stationary point. We also give a deterministic quadrature analogue and an online training algorithm. Our proposed method thus aims to reach the same target with fewer model evaluations, rather than to learn a different flow; empirical evaluation is left to future work.}
\end{abstract}

\tableofcontents
\newpage

\section{Introduction}
\label{sec:intro}

Probability distributions are central objects in statistics and machine learning: they describe uncertainty, variability, and the structure of observed data rather than \rev{merely} individual point predictions \citep{ghahramani2015probabilistic}. Many fundamental learning problems can be \rev{framed as} problems of learning, comparing, or transforming distributions, \rev{among them} density estimation, probabilistic inference, generative modeling, simulation-based inference, and uncertainty-aware prediction. In modern generative modeling in particular, the goal is to learn a mechanism that transforms samples from a simple reference distribution into samples from a complex data distribution.

In image generation, for example, $X_0$ may \rev{be} a sample from a simple source distribution $p_0$, such as Gaussian noise, while $X_1$ \rev{is} a real image, or its latent representation, drawn from the target data distribution $p_1$. Flow matching (FM) learns a time-dependent vector field whose associated ordinary differential equation (ODE) transports samples from $p_0$ towards $p_1$ \citep{lipman2023flowmatching}. A common FM construction first draws a source-target pair $(X_0,X_1)$ and \rev{then} defines an interpolation \citep{liu2023rectified}
\begin{equation}
    X_t=\gamma(t;X_0,X_1),
    \qquad
    t\in[0,1],
\end{equation}
with instantaneous conditional velocity
\begin{equation}
    U_t
    =
    \partial_t\gamma(t;X_0,X_1).
\end{equation}
For the straight path used in rectified flow,
\begin{equation}
    X_t
    =
    (1-t)X_0+tX_1,
    \qquad
    U_t
    =
    X_1-X_0,
    \label{eq:linear_path}
\end{equation}
so the conditional velocity is constant along each source-target path\footnote{For a fixed source-target pair $(X_0,X_1)$, the conditional velocity is obtained by differentiating the interpolation with respect to time:
\[
    U_t
    =
    \partial_t X_t
    =
    \partial_t\bigl[(1-t)X_0+tX_1\bigr]
    =
    -X_0+X_1
    =
    X_1-X_0.
\]
Hence $U_t$ does not depend on $t$ along the straight path.}.

Given a parameterized vector field $v_\theta(x,t)$, \rev{the} standard squared-loss FM objective \rev{trains} this field by regressing it \rev{onto} the conditional velocity at sampled intermediate points. Let $\pi$ denote the coupling used to draw source-target pairs, and let $\refdens(t)$ denote a \textit{reference time density}, commonly the uniform density on $[0,1]$. The reference FM objective is \rev{then}
\begin{equation}
    \mathcal{L}_{\mathrm{FM}}(\theta)
    =
    \E_{(X_0,X_1)\sim\pi}
    \E_{t\sim\refdens}
    \left[
        \left\|
            v_\theta(X_t,t)-U_t
        \right\|_2^2
    \right].
    \label{eq:fm_objective_intro}
\end{equation}
\rev{Each} training evaluation \rev{therefore} requires three ingredients:
a source-target pair $(X_0,X_1)$, a point $X_t=\gamma(t;X_0,X_1)$ along the path connecting that pair, and the corresponding conditional velocity $U_t=\partial_t X_t=\partial_t\gamma(t;X_0,X_1)$. \rev{The velocity field $v_\theta:\R^d\times[0,1]\to\R^d$ is typically parameterized by a neural network with trainable parameters $\theta$, taking the intermediate state $X_t$ and time $t$ (or its embedding) as inputs and returning a $d$-dimensional velocity vector $v_\theta(X_t,t)$. Depending on the data modality, the network may be implemented as a multilayer perceptron (MLP), a U-Net, or a Transformer. The objective in \eqref{eq:fm_objective_intro} therefore trains the network to predict the instantaneous conditional velocity $U_t$ from the observed space-time input $(X_t,t)$.}

This formulation exposes three distinct design choices in FM training. First, one must decide how source and target samples are paired. Second, one must specify the path connecting each pair. Third, one must decide where along each path the FM loss is evaluated. We \rev{summarize} these choices as
\color{black}
\begin{equation}
    (X_0,X_1)\sim\pi,
    \qquad
    X_t=\gamma(t;X_0,X_1),
    \qquad
    t\sim q(t\mid X_0,X_1,\gamma),
    \label{eq:three_designs}
\end{equation}
\color{black}
where $\pi$ denotes the source-target coupling, $\gamma$ specifies the transport path, and $q$ determines how training points are distributed along that path. The reference objective in \eqref{eq:fm_objective_intro} corresponds to the special case $q(t\mid X_0,X_1,\gamma)=\refdens(t)$, in which the same time distribution is used for every source-target pair.

The first two choices, i.e. which samples should be paired and which trajectory should connect them, have been studied \rev{extensively} through optimal-transport couplings, rectification, stochastic interpolants, and non-Euclidean paths \citep{tong2023otcfm,liu2023rectified,albergo2023stochastic,chen2024geometry}. By contrast, the third choice is \rev{usually} treated globally: intermediate times are sampled from a common distribution, such as a uniform, logit-normal, or hand-designed schedule, irrespective of the particular source-target pair \citep{lee2024improvingrf,sun2026curriculum}. Our starting point is \rev{the observation} that the appropriate allocation of training points may instead depend on the geometry and difficulty of the individual transport path.

\begin{figure*}[t]
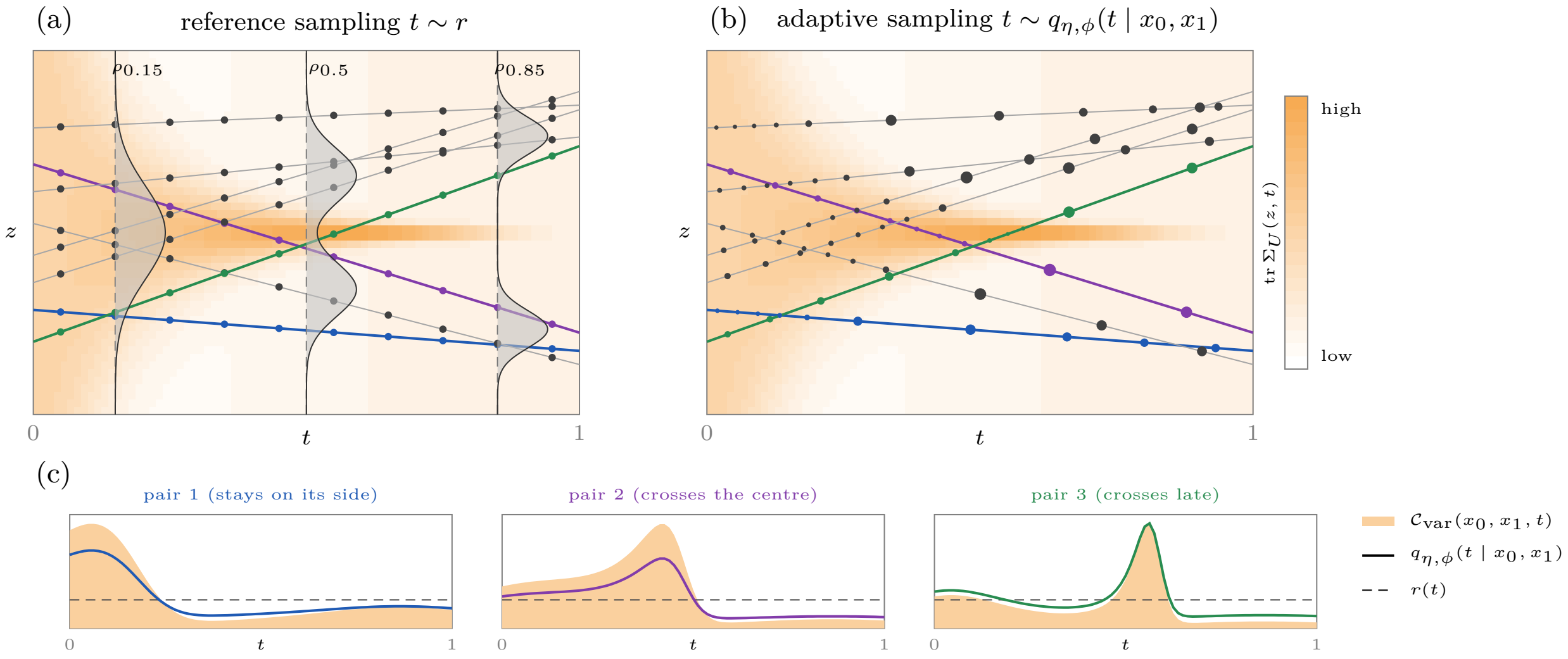

\centering
\resizebox{\linewidth}{!}{%
%
}
\caption{\rev{What pair-conditioned adaptive collocation does, computed exactly for a one-dimensional example: a Gaussian source distribution $p_0$, a two-component target distribution $p_1$, the independent coupling $\pi=p_0\otimes p_1$, and straight conditional paths \eqref{eq:linear_path}, drawn as lines. The shading shows the directional dispersion, that is, the trace $\tr\SigU(z,t)$ of the conditional velocity covariance \eqref{eq:conditional_cov_intro}. It is moderate near $t=0$, where the target endpoint is still undetermined, and largest along the centre at intermediate times, where paths heading to different modes cross; it is large there even though few paths pass through, because the density $\rho_t$ of the intermediate state $X_t$ is small between the modes. \textbf{(a)} Under reference sampling, with the uniform reference time density $\refdens$ of \eqref{eq:fm_objective_intro}, every pair receives the same evenly spread collocation times, regardless of where its path meets high dispersion. The sideways profiles show $\rho_t$ at $t=0.15$, $0.5$, and $0.85$, splitting from one mode into two. \textbf{(b)} With the same budget of ten evaluations per pair, times are drawn from the pair-conditioned proposal \eqref{eq:q_criticality}, using the dispersion itself as the criticality score $\crit$ (denoted $\crit_{\mathrm{var}}$ in Section~\ref{sec:criticality}, \eqref{eq:c_var}), with $\alpha=1$ and $\eps=0.05$, and mixed with $\refdens$ for robustness; this safe mixture, denoted $q_{\eta,\phi}$ and defined in \eqref{eq:mixture_q}, gives weight $\eta=0.8$ to the adaptive part. Each pair's evaluations are thus placed where that pair's path is difficult, so that different pairs receive different temporal meshes. Marker area is proportional to the importance weight $w=\refdens/q_{\eta,\phi}$ \eqref{eq:importance_weight_intro}: densely sampled times carry small weights and sparsely sampled times large ones, so that the weighted evaluations still target the reference FM objective \eqref{eq:fm_objective_intro}, as in \eqref{eq:importance_corrected_intro} (Theorem~\ref{thm:importance}), but with lower variance where the proposal tracks the difficulty. \textbf{(c)} For the three highlighted pairs $(x_0,x_1)$, the criticality along the path, $\crit_{\mathrm{var}}(x_0,x_1,t)$ (shaded), and the resulting proposal $q_{\eta,\phi}(t\mid x_0,x_1)$ (solid), against the uniform reference $\refdens(t)$ (dashed). A pair that stays on its side leaves the dispersed region early, whereas pairs that cross the centre remain in it longer and receive correspondingly later evaluations.}}
\label{fig:overview}
\end{figure*}

\paragraph{Core idea.}
We propose \emph{pair-conditioned \revg{adaptive} collocation}. Rather than using the same time distribution for every source-target pair, we introduce a proposal
$
    q_\phi(t\mid x_0,x_1)
$
that allocates more training points to difficult regions of a path and fewer \rev{to} regions where the transport is \rev{simple}. A general form is
\color{black}
\begin{equation}
    q_\phi(t\mid x_0,x_1,\gamma)
    \propto
    \refdens(t)
    \bigl[
        \eps+\crit(x_0,x_1,t,\gamma)
    \bigr]^\alpha,
    \label{eq:q_criticality}
\end{equation}
\color{black}
where $\refdens$ is a reference time density, $\crit$ is a local criticality score\rev{, assumed non-negative and measurable in $t$}, $\eps>0$ is a small stabilizing constant that ensures nonzero sampling probability even in low-criticality regions, and $\alpha\geq 0$ controls how strongly the proposal concentrates on regions with large criticality. \rev{Non-negativity guarantees that $\eps+\crit\geq\eps>0$, so the power in \eqref{eq:q_criticality} is well defined for every $\alpha\geq0$ and the proposal is positive wherever $\refdens$ is; all the scores developed in Section~\ref{sec:criticality} satisfy this requirement.}
When $\alpha=0$, the proposal reduces to the reference density, whereas larger $\alpha$ places progressively more training samples in difficult regions. The score may reflect conditional velocity dispersion, material acceleration, curvature, local stiffness, a solver's local truncation error (LTE), a direct loss or gradient proxy\footnote{More generally, the framework admits two levels of adaptive computational allocation. At the path level, the sampling or coupling distribution $(X_0,X_1)\sim\pi_{\mathrm{train}}$ determines which source-target pairs receive more computation, and may incorporate pair-level quantities such as optimal-transport cost\rev{, provided each pair is weighted by $\dd\pi/\dd\pi_{\mathrm{train}}$, since otherwise the population minimizer changes (Appendix~\ref{app:criticality})}. Within each selected path, $t\sim q_\phi(t\mid X_0,X_1)$ determines where that computation is spent, using space-time quantities such as velocity dispersion, curvature, LTE, local transport geometry, or constraint violations. Thus pair-level difficulty controls which paths are emphasized, while local criticality controls where along each path the temporal mesh is refined.}. The essential distinction from global time sampling is \rev{therefore} that different source-target pairs may induce different temporal meshes. \rev{Figure~\ref{fig:overview} illustrates this on a simple example.}
\color{black}
Unless otherwise stated, we treat the prescribed path $\gamma$ as fixed throughout and suppress the dependence of $q_\phi$ and $\crit$ on $\gamma$ in the notation.
\color{black}

\paragraph{Preserving the reference objective.}
Adaptive collocation replaces the reference sampling $t\sim\refdens$ in \eqref{eq:fm_objective_intro} by the pair-conditioned proposal $t\sim q_\phi(t\mid X_0,X_1)$. \rev{Naively} averaging the resulting FM losses would\rev{, in general,} change the population objective, \rev{since} some regions of a path are now sampled more frequently than others \rev{(for a pair-conditioned proposal, this changes not only the objective but its population minimizer; see Appendix~\ref{app:why_ic})}. When the purpose of adaptation is \rev{solely} to redistribute finite training computation, we correct for this change of sampling measure using the importance weight
\begin{equation}
    w(t,x_0,x_1)
    =
    \frac{\refdens(t)}
         {q_\phi(t\mid x_0,x_1)}.
    \label{eq:importance_weight_intro}
\end{equation}
The resulting importance-corrected objective is
\begin{equation}
    \mathcal{L}_{\mathrm{IC}}(\theta)
    =
    \E_{(X_0,X_1)\sim\pi}
    \E_{t\sim q_\phi(\cdot\mid X_0,X_1)}
    \left[
        w(t,X_0,X_1)
        \left\|
            v_\theta(X_t,t)-U_t
        \right\|_2^2
    \right].
    \label{eq:importance_corrected_intro}
\end{equation}
Provided $q_\phi(t\mid x_0,x_1)>0$ wherever $\refdens(t)>0$, \eqref{eq:importance_corrected_intro} \rev{coincides with} the reference FM objective in \eqref{eq:fm_objective_intro}. Adaptive collocation can therefore change where finite training computation is spent, without \rev{altering} the population objective being optimized. This separates two questions that are otherwise easily conflated: what objective should be optimized, and where should \rev{it} be evaluated most efficiently?

\paragraph{The second moment of transport.}
A particularly useful criticality signal arises from the local distribution of transport directions. At a space-time point $(z,t)$, many conditional paths may pass through \rev{its} neighbourhood while carrying different velocities. Under squared-loss FM, the population-optimal velocity field is their conditional mean,
\begin{equation}
    \vstar(z,t)
    =
    \E[U_t\mid X_t=z].
    \label{eq:conditional_mean_intro}
\end{equation}
We complement this first moment \rev{with} the conditional covariance
\begin{equation}
    \SigU(z,t)
    =
    \Cov(U_t\mid X_t=z).
    \label{eq:conditional_cov_intro}
\end{equation}
Together, $\vstar(z,t)$ and $\SigU(z,t)$ describe \rev{the} average direction of transport and the \rev{dispersion} of the conditional directions around \rev{it: the} first determines where the flow moves on average, \rev{whereas} the second measures how strongly the plausible directions disagree. In particular,
$
    \tr\SigU(z,t)
$
measures the total directional dispersion around the conditional mean\footnote{\rev{The covariance matrix $\SigU(z,t)$ is symmetric and positive semidefinite, with nonnegative eigenvalues $\lambda_1,\ldots,\lambda_d$, each representing the conditional velocity variance along its corresponding principal direction. By the spectral decomposition and the definition of conditional covariance,
\begin{align*}
    \sum_{i=1}^d \lambda_i
    &=
    \tr\SigU(z,t)
    =
    \tr\E\!\left[
        (U_t-\vstar(z,t))(U_t-\vstar(z,t))^\top
        \,\middle|\,
        X_t=z
    \right]
    \\
    &=
    \E\!\left[
        \tr\!\left(
            (U_t-\vstar(z,t))(U_t-\vstar(z,t))^\top
        \right)
        \,\middle|\,
        X_t=z
    \right]
    =
    \E\!\left[
        \|U_t-\vstar(z,t)\|_2^2
        \,\middle|\,
        X_t=z
    \right],
\end{align*}
where the third equality follows from the linearity of the trace and expectation, and the last follows from $\tr(aa^\top)=a^\top a=\|a\|_2^2$ for any vector $a\in\R^d$. The expectation is taken over the conditional distribution of $U_t=\partial_t\gamma(t;X_0,X_1)$ induced by the random source-target pairs $(X_0,X_1)\sim\pi$ conditioned on $X_t=z$, with $z$ and $t$ fixed. Thus the trace measures the expected squared deviation of the conditional velocities from their mean, aggregating variance across all principal directions independently of the choice of orthonormal coordinate system.}}. A large value indicates a noisy local regression target, \rev{for which accurate estimation of} $\vstar(z,t)$ requires more local information\rev{; it} may also \rev{signal} path crossing or an \rev{ill-suited} source-target coupling \rev{(i.e. one that pairs sources and targets so that their conditional paths cross unnecessarily, as with the independent coupling $\pi=p_0\otimes p_1$; see Section~\ref{sec:two_meanings})}.

This second-moment view is related to recent analyses of conditional-velocity variance in FM \citep{yang2026stable} and to risk-sensitive treatments that retain higher-order conditional information \citep{ramezani2025risk}. Our use \rev{of it differs}: we \rev{employ} local, space-time-dependent velocity dispersion primarily as a \emph{collocation signal} for deciding where the mean velocity field should be learned more carefully. Importance correction then \rev{ensures that} this computational adaptation \rev{preserves} the original squared-loss FM objective.

More broadly, \textit{velocity dispersion} is only one measure of \textit{local transport difficulty}. Rapid changes in the learned velocity field, strong trajectory curvature, local stiffness, large numerical integration error, or violations of physical and geometric constraints can all indicate regions in which a coarse temporal allocation is inadequate. This \rev{suggests} a general principle: \textit{regions where the transport field is simple and slowly varying require relatively few evaluations, whereas regions of high ambiguity, curvature, stiffness, or numerical error should receive denser collocation}. The resulting framework connects FM training with adaptive quadrature and adaptive mesh refinement, \rev{in which} computational effort is \rev{likewise} concentrated in regions that are difficult to resolve.

\rev{The benefit of adaptive collocation therefore depends on how uneven transport difficulty is. When difficulty is spread roughly evenly along and across paths, the optimal proposal stays close to the reference schedule and little is gained. The framework is instead expected to be most useful when difficulty is concentrated in narrow temporal windows or varies substantially between source-target pairs. Such heterogeneity arises naturally for complex, multimodal, or heavy-tailed target distributions, where many conditional paths cross and directional dispersion is pronounced; under simple couplings, such as the independent coupling, which induce frequent path crossings; in few-step generation, where errors in a small number of hard-to-integrate regions dominate sample quality; in scientific and inverse problems, including simulation-based and Bayesian posterior inference, where the transport may involve sharp features or physical and geometric constraints; and, more generally, whenever the training budget is small relative to the complexity of the transport. In high-dimensional settings, a uniform schedule spends many evaluations on regions that are already well resolved, so allocating them carefully matters all the more; there, criticality is better estimated through learned critics or loss-based proxies than through local kernel estimates (see Section~\ref{sec:limitations}).}

\paragraph{Contributions.}
This paper develops a theory-first framework for \revg{adaptive collocation in} flow-matching training\rev{; it makes no empirical claims}. Its main contributions are \rev{as follows}:
\begin{enumerate}[leftmargin=1.5em]
    \item \rev{We treat where training evaluations are placed along each path as a design choice of its own, separate from how samples are paired and which paths connect them. We let each source-target pair choose its own training times, placing more of them where its path is hard to learn. A simple reweighting keeps the training target exactly the same as in standard flow matching, and we show that this reweighting is necessary (Section~\ref{sec:method}, Appendix~\ref{app:why_ic}).}
    \item \rev{We show when this makes training more efficient. We derive the ideal schedules, show exactly when a practical schedule improves on the standard one, and add a safeguard that limits the cost of a poor schedule. We also show that, when gradient noise dominates, less noisy gradients reduce the number of training steps needed, provided the saving outweighs the cost of building the schedule (Section~\ref{sec:optimal_q}, Proposition~\ref{prop:bounded_weights}, Appendix~\ref{app:sgd_cost}).}
    \item \rev{We measure how hard a path is to learn mainly by how strongly the paths meeting at a point disagree in direction. We prove that, for straight paths, the mean flow accelerates only where this disagreement, weighted by the density of the paths, changes in space. We add further signals from the learned flow, the ODE solver, and the training loss and gradient, and relate them to the ideal schedules. Persistently high disagreement can also show that the pairing or the paths themselves should be changed (Sections~\ref{sec:prelim} and~\ref{sec:criticality}).}
    \item \rev{We give a practical online training algorithm, together with a deterministic version based on adaptive numerical integration and a randomized version that keeps training unbiased (Sections~\ref{sec:quadrature} and~\ref{sec:algorithm}, Appendix~\ref{app:amr}).}
\end{enumerate}

\section{Flow Matching as Local Velocity Regression}
\label{sec:prelim}

\subsection{Transport paths and the classic flow-matching problem}

We \rev{begin by formalizing} the construction \rev{introduced} \footnote{\rev{For an accessible introduction to FM, see e.g. } \url{https://www.cs.utexas.edu/~lqiang/rectflow/html/intro.html}.} in Section~\ref{sec:intro}. Let $p_0$ and $p_1$ be distributions on $\R^d$, and let $\pi\in\Pi(p_0,p_1)$ denote the source-target coupling, where $\Pi(p_0,p_1)$ is the set of joint distributions with marginals $p_0$ and $p_1$. For each pair $(x_0,x_1)$, the differentiable path $\gamma(t;x_0,x_1)$ satisfies
\begin{equation}
    \gamma(0;x_0,x_1)=x_0,
    \qquad
    \gamma(1;x_0,x_1)=x_1.
    \label{eq:endpoint_conditions}
\end{equation}
As defined in Section~\ref{sec:intro}, $X_t=\gamma(t;X_0,X_1)$ denotes the intermediate state and $U_t=\partial_t\gamma(t;X_0,X_1)$ its conditional velocity. The reference FM objective in \eqref{eq:fm_objective_intro} trains $v_\theta$ to predict $U_t$ from the space-time input $(X_t,t)$.

This regression problem \rev{serves} to construct \rev{generative} dynamics. At inference \rev{time}, a new state $Z_t$ evolves according to
\begin{equation}
    \dot Z_t=v_\theta(Z_t,t),
    \qquad
    Z_0\sim p_0,
    \label{eq:inference_ode}
\end{equation}
where $v_\theta$ is the learned velocity field, and $Z_t$ denotes the generated trajectory, in contrast to the prescribed training interpolation $X_t$. Integrating \eqref{eq:inference_ode} from $t=0$ to $t=1$ transports samples from the source distribution towards the learned \rev{approximation of the} target distribution.

\subsection{Mean velocity and directional dispersion}

The regression target $U_t$ is \rev{in general not uniquely determined} by the observed pair $(X_t,t)$\rev{:} different source-target paths may pass through the same space-time neighbourhood while carrying different conditional velocities. As introduced in \eqref{eq:conditional_mean_intro} and \eqref{eq:conditional_cov_intro}, their first two conditional moments are
\begin{equation}
    \vstar(z,t)=\E[U_t\mid X_t=z],
    \qquad
    \SigU(z,t)=\Cov(U_t\mid X_t=z).
    \label{eq:mean_cov_recall}
\end{equation}
Here $\vstar(z,t)$ is the mean transport direction at $(z,t)$, while $\SigU(z,t)$ measures the local dispersion of the possible conditional directions around that mean. \rev{Note that $\SigU(z,t)$ is a property of the space-time point $(z,t)$, aggregating over all conditional paths that pass through it, rather than of any individual path; see Appendix~\ref{app:dispersion_illustration} for an illustration.}
The following decomposition explains why these two quantities arise naturally from squared-loss FM.

\begin{theorem}[Mean-dispersion decomposition]
\label{thm:risk_decomp}
\color{black}
Assume that $\E[\|U_t\|_2^2]<\infty$. 
\color{black}
For any measurable vector field $v$ with finite second moment and any fixed $t$,
\begin{equation}
    \E\!\left[
        \|v(X_t,t)-U_t\|_2^2
        \,\middle|\,t
    \right]
    =
    \E\!\left[
        \|v(X_t,t)-\vstar(X_t,t)\|_2^2
        \,\middle|\,t
    \right]
    +
    \E\!\left[
        \tr\SigU(X_t,t)
        \,\middle|\,t
    \right].
    \label{eq:risk_decomp}
\end{equation}
Consequently, the population minimizer of the squared-loss FM regression problem is $\vstar$, while $\tr\SigU$ is the irreducible conditional variance of its target.
\end{theorem}
\noindent\textit{Proof.} See Appendix~\ref{app:proof_risk_decomp}.

The result has a simple statistical interpretation. We may write
\begin{equation}
    U_t
    =
    \vstar(X_t,t)+\zeta_t,
    \qquad
    \E[\zeta_t\mid X_t,t]=0,
    \qquad
    \Cov(\zeta_t\mid X_t,t)=\SigU(X_t,t),
    \label{eq:heteroscedastic}
\end{equation}
where $\zeta_t := U_t-\vstar(X_t,t)$ is the zero-mean residual variation of the conditional velocity around its local mean. FM can therefore be viewed as a \textit{heteroscedastic velocity-regression problem}: the \rev{magnitude} of target variation \rev{varies with} the space-time location.

This observation \rev{bears} directly \rev{on} adaptive collocation. When $\tr\SigU(z,t)$ is small, conditional paths passing near $(z,t)$ largely agree on their direction, and relatively few observations may suffice to estimate the local mean velocity. \rev{Conversely, when} $\tr\SigU(z,t)$ is large, the directions disagree more strongly, so substantially more local information may be required before their empirical average stabilizes. The same large dispersion may\rev{, however,} also indicate path crossing or an \rev{ill-suited} source-target coupling rather than estimation difficulty alone\rev{; we return to this distinction in Section~\ref{sec:two_meanings}}.

\begin{figure}[t]
\centering
\begin{tikzpicture}[>=Latex,scale=0.95]
    \coordinate (z) at (0,0);
    \fill (z) circle (2pt);
    \node[below=3pt] at (z) {$(z,t)$};

    \draw[->,thick] (0,0) -- (1.75,0.28);
    \draw[->,thick] (0,0) -- (1.20,1.08);
    \draw[->,thick] (0,0) -- (0.62,-1.22);
    \draw[->,thick] (0,0) -- (-0.72,1.02);
    \draw[->,thick] (0,0) -- (-1.02,-0.58);

    \draw[->,very thick,dashed] (0,0) -- (0.42,0.18);

    \node[right=4pt] at (1.78,0.28) {$U_t^{(1)}$};
    \node[right=4pt] at (1.22,1.08) {$U_t^{(2)}$};
    \node[right=4pt] at (0.62,-1.22) {$U_t^{(3)}$};
    \node[left=4pt] at (-0.72,1.02) {$U_t^{(4)}$};
    \node[left=4pt] at (-1.02,-0.58) {$U_t^{(5)}$};
    \node[above=3pt] at (0.45,0.19) {$\vstar$};

    \node[align=left,anchor=west,text width=5.6cm] at (2.9,0.30)
    {\small large directional dispersion\\
     \small $\Longrightarrow$ difficult local mean estimation\\
     \small $\Longrightarrow$ denser collocation};
\end{tikzpicture}
\caption{Local transport ambiguity. Multiple conditional paths can pass through the same space-time neighbourhood $(z,t)$ with different velocities $U_t^{(i)}$. Squared-loss FM learns their conditional mean $\vstar(z,t)$, while $\SigU(z,t)$ measures their directional dispersion. We use this second moment as one signal for allocating additional training evaluations to difficult regions. \rev{A worked two-path example is given in Appendix~\ref{app:dispersion_illustration}.}}
\label{fig:dispersion}
\end{figure}
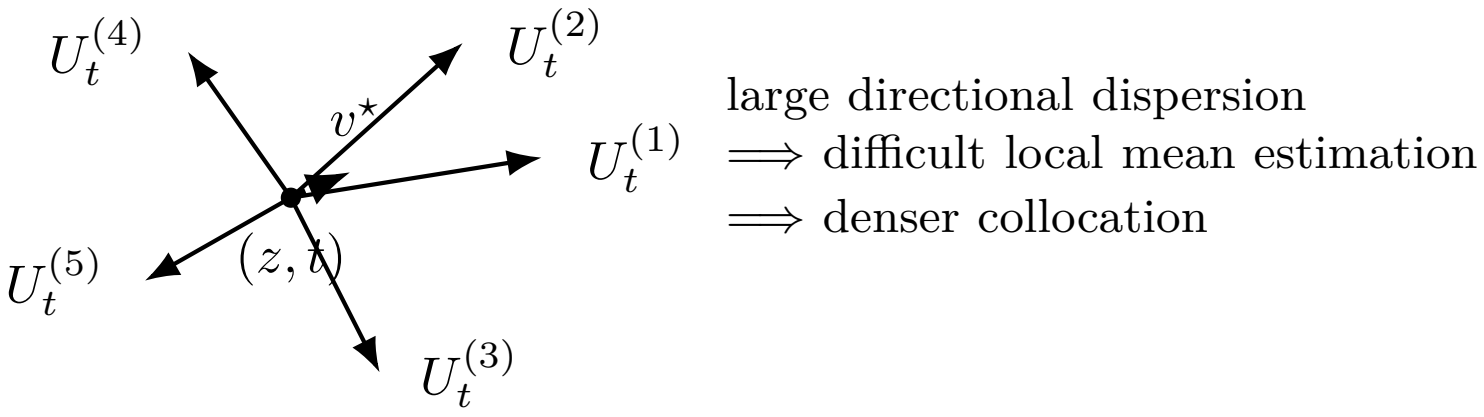

\subsection{Why straight conditional paths can still induce a difficult marginal flow}

One might \rev{expect} the geometry of the prescribed conditional path itself to provide a sufficient measure of training difficulty. This \rev{fails} for the straight interpolation in \eqref{eq:linear_path}, \rev{for which}
$
    \partial_t^2\gamma(t;x_0,x_1)=0.
$
Its conditional velocity $U_t=X_1-X_0$, as defined in \eqref{eq:linear_path}, is constant along the path, so every individual source-target segment has zero acceleration and zero curvature. \rev{Consequently}, if the criticality score $\crit(x_0,x_1,t)$ in \eqref{eq:q_criticality} were defined only through the prescribed-path acceleration, for example
$
    \crit(x_0,x_1,t)
    =
    \left\|
        \partial_t^2\gamma(t;x_0,x_1)
    \right\|,
$
then $\crit(x_0,x_1,t)=0$ everywhere along a straight conditional path\rev{, providing} no basis for adaptive collocation.

The marginal velocity field learned by FM can nevertheless have much richer geometry. Although each teacher direction $U_t=X_1-X_0$ is constant along its own segment, the population field
$
    \vstar(z,t)=\E[U_t\mid X_t=z]
$
averages the directions of all conditional paths that reach the same space-time location. \rev{The composition of this ensemble} changes with both $z$ and $t$, so $\vstar$ may vary sharply even when every individual teacher path is straight.
A natural measure of this variation is the \textit{material acceleration}\footnote{In continuum mechanics, material acceleration measures the rate of change of velocity experienced by a particle as it moves through a time-dependent velocity field. It \rev{comprises} both the local temporal change $\partial_t v$ and the change caused by moving through spatially varying velocities, $(v\cdot\nabla)v=J_vv$. Thus a particle can accelerate even when the velocity field is locally constant in time. \rev{For an introductory treatment, see e.g. } \url{https://www.me.psu.edu/cimbala/Learning/Fluid/Material_Acc/material_acceleration.htm}.} of a velocity field. For the learned field $v_\theta$, define
\begin{equation}
    a_\theta(z,t)
    :=
    \partial_t v_\theta(z,t)
    +
    J_{v_\theta}(z,t)v_\theta(z,t),
    \label{eq:material_acc}
\end{equation}
where $a_\theta(z,t)$ denotes the material acceleration and $J_{v_\theta}(z,t)$ is the Jacobian of $v_\theta$ with respect to its spatial argument $z$. The first term $\partial_t v_\theta$ measures explicit temporal change in the velocity field, while the second term $J_{v_\theta}v_\theta$ measures the change encountered as a trajectory moves through spatially varying velocities. Along the inference trajectory $\dot Z_t=v_\theta(Z_t,t)$, their sum equals $\mathrm{d}v_\theta(Z_t,t)/\mathrm{d}t$. \rev{In a one-dimensional space-time diagram such as Figure~\ref{fig:criticality_geometry}a, it appears as the bending of a trajectory.}

This distinction \rev{matters} for adaptive collocation. Straight conditional segments are geometrically simple by construction, but the marginal transport field obtained by averaging many such segments need not be. We therefore measure local difficulty primarily through the marginal field and the local distribution of conditional directions, rather than through the curvature of an individual \rev{segment}.

\color{black}
\subsection{\texorpdfstring{Connection \rev{between} dispersion and acceleration}{Connection between dispersion and acceleration}}
The directional dispersion \rev{$\SigU(z,t)$} and \rev{the} material acceleration have distinct meanings, but they are related at the population level. Let $\rho_t$ be the density of $X_t$\rev{, and let $\astar(z,t)$ denote the material acceleration of the population field $\vstar$, defined analogously to \eqref{eq:material_acc}}. Under suitable regularity conditions, \rev{$\SigU$ and $\astar$ satisfy the following identity}.

\begin{proposition}[Dispersion-acceleration identity]
\label{prop:disp_acc_relation}
Assume that $(X_0,X_1)\sim\pi$, $X_t = \gamma(t;X_0,X_1)$, and \rev{that} $\vstar$ and $\SigU$ are defined \rev{as} in \eqref{eq:mean_cov_recall}. Suppose that $\gamma(\cdot;X_0,X_1)$ is twice continuously differentiable \rev{in $t$} and \rev{that}
\[
\E_{(X_0,X_1)\sim\pi}\sup_{t\in[0,1]}(\|U_t\|_2^2 + \|\dot U_t \|_2)<\infty.
\]
\rev{Assume further that $\rho_t$, $\rho_t\vstar$, and $\rho_t(\SigU+\vstar{\vstar}^\top)$ are continuously differentiable in $(z,t)$ on $\R^d\times(0,1)$, and that $\vstar$, $\SigU$, and $\E[\dot U_t\mid X_t=z]$ are continuously differentiable wherever $\rho_t(z)>0$.} Then, for straight conditional paths \rev{(}for which $\dot U_t =0$\rev{)},
\begin{equation}
    \astar(z,t) = -\dfrac{1}{\rho_t(z)} \nabla_z\cdot (\rho_t(z) \SigU(z,t)),\qquad
    \rho_t(z)>0,
    \label{eq:disp_acc_relation}
\end{equation}
where $\astar:=\partial_t \vstar + J_{\vstar}\vstar$.
\end{proposition}
\noindent\textit{Proof.} See Appendix~\ref{app:proof_disp_acc_relation}.

Proposition~\ref{prop:disp_acc_relation} \rev{makes this} population-level relationship \rev{explicit} for straight conditional \rev{paths: the mean flow accelerates only where the density-weighted dispersion $\rho_t\SigU$ varies in space}. The key point of \eqref{eq:disp_acc_relation} is that the acceleration depends on the \rev{spatial divergence of the} full matrix \rev{$\rho_t\SigU$}, rather than \rev{on} its trace or diagonal entries \rev{alone}. \rev{Consequently}, $\tr\SigU(z,t)$ and $\astar(z,t)$ capture different aspects of the conditional velocity distribution\rev{, and neither can in general be recovered from the other}.

\color{black}

\section{\texorpdfstring{\revg{Pair-Conditioned Adaptive Collocation}}{Pair-Conditioned Adaptive Collocation}}
\label{sec:method}

\subsection{Pair-conditioned time proposals}

We now make the pair-conditioned proposal $q_\phi(t\mid x_0,x_1)$ introduced in \eqref{eq:q_criticality} precise. Here $\phi$ denotes any parameters or design choices used to construct the adaptive proposal, for example through a learned or estimated criticality score. To ensure that importance correction remains valid, we require
\begin{equation}
    q_\phi(t\mid x_0,x_1)>0
    \qquad
    \text{whenever}
    \qquad
    \refdens(t)>0.
    \label{eq:support_condition}
\end{equation}
For a sampled source-target pair $(X_0,X_1)\sim\pi$, we draw $T\sim q_\phi(\cdot\mid X_0,X_1)$, where $T$ denotes the random collocation time, and evaluate the FM velocity residual $\|v_\theta(X_T,T)-U_T\|_2^2$ from \eqref{eq:fm_objective_intro} at the corresponding state $X_T=\gamma(T;X_0,X_1)$.

The proportional construction in \eqref{eq:q_criticality} can be written explicitly as
\begin{equation}
    q_\phi(t\mid x_0,x_1)
    =
    \frac{
        \refdens(t)
        [\eps+\crit(x_0,x_1,t)]^\alpha
    }{
        \int_0^1
        \refdens(s)
        [\eps+\crit(x_0,x_1,s)]^\alpha
        \dd s
    },
    \label{eq:q_generic}
\end{equation}
where $\crit$, $\eps$, and $\alpha$ have the meanings given in \eqref{eq:q_criticality}, and $s$ is a dummy integration variable used to normalize the proposal over $[0,1]$. Because $\eps>0$, the proposal \rev{assigns positive density} wherever the reference density $\refdens$ is positive, provided the normalizing integral is finite. When $\alpha=0$, \eqref{eq:q_generic} reduces to the reference time density $\refdens$.

Equation~\eqref{eq:q_generic} can be interpreted as a pair-specific temporal mesh. Two source-target pairs may encounter very different transport geometry at the same time $t$: one path may require dense collocation around \rev{that time}, while another \rev{requires} few evaluations in the same temporal region. The proposal $q_\phi(t\mid x_0,x_1)$ allows the training allocation to reflect this path-dependent difficulty.

\subsection{Importance-corrected adaptive collocation}

To formalize how adaptive sampling enters the FM objective, we define the \textit{per-sample squared velocity residual}
\begin{equation}
    \ell_\theta(t;x_0,x_1)
    :=
    \left\|
        v_\theta\!\left(
            \gamma(t;x_0,x_1),t
        \right)
        -
        \partial_t\gamma(t;x_0,x_1)
    \right\|_2^2,
    \label{eq:ell_def}
\end{equation}
where $\ell_\theta(t;x_0,x_1)$ measures the discrepancy between the learned velocity $v_\theta$ and the prescribed conditional velocity $\partial_t\gamma$ at the selected point on the path.

\rev{Recall} the importance weight
$
w(t,x_0,x_1)=\refdens(t)/q_\phi(t\mid x_0,x_1)
$
\rev{from} \eqref{eq:importance_weight_intro}. The following result \rev{confirms} that this correction \rev{permits} the collocation distribution \rev{to be changed} without changing the reference FM objective.

\begin{theorem}[Importance-corrected adaptive collocation]
\label{thm:importance}
Suppose the support condition in \eqref{eq:support_condition} holds. Then
\begin{equation}
    \mathcal L_{\mathrm{FM}}(\theta)
    =
    \E_{(X_0,X_1)\sim\pi}
    \E_{T\sim q_\phi(\cdot\mid X_0,X_1)}
    \left[
        w(T,X_0,X_1)
        \ell_\theta(T;X_0,X_1)
    \right],
    \label{eq:importance_loss}
\end{equation}
where $\mathcal L_{\mathrm{FM}}$ is the reference objective in \eqref{eq:fm_objective_intro}. Hence pair-conditioned adaptive collocation changes where the FM objective is evaluated, but not its population value or minimizers.
\end{theorem}
\noindent\textit{Proof.} See Appendix~\ref{app:proof_importance}.

The result is \rev{a direct} application of importance sampling within each source-target pair\rev{, but} its role is \rev{nonetheless central}: the proposal $q_\phi$ may depend strongly on local transport geometry or numerical difficulty, while the importance weight $w$ compensates exactly for this non-uniform allocation. The learning target and the computational allocation can therefore be designed separately. \rev{The correction is not merely cosmetic: without it, a pair-conditioned proposal shifts the population minimizer away from $\vstar$, whereas a time-only schedule does not (Proposition~\ref{prop:weighted_minimizer}, Appendix~\ref{app:why_ic}).}

When $q_\phi$ is constructed or periodically updated using the current model $v_\theta$, we treat it as a \rev{fixed} sampling proposal during the ordinary FM parameter update. In particular, gradients with respect to $\theta$, i.e. the trainable parameters of the velocity field model $v_\theta$, are not propagated through $q_\phi$ or the corresponding importance weight $w$. With this convention, \rev{the importance-weighted gradient $w(T,X_0,X_1)\,\nabla_\theta\ell_\theta(T;X_0,X_1)$, with $T\sim q_\phi$,} remains an unbiased estimator of the gradient of the reference FM objective. Differentiating through the sampling distribution would instead define a different optimization problem and \rev{would} generally \rev{require} additional score-function terms.

\subsection{A safe mixture proposal}

A highly concentrated adaptive proposal may occasionally assign very small probability to regions that retain non-negligible probability under the reference density. The corresponding importance weight $w=\refdens/q_\phi$ can then become large\rev{, inflating} estimator variance. \rev{Simply omitting the weights is not a remedy, since for a pair-conditioned proposal this biases the population target (Appendix~\ref{app:why_ic}). Instead}, to control this effect, we mix an adaptive density $\widetilde q_\phi(t\mid x_0,x_1)$ with the reference density:
\begin{equation}
    q_{\eta,\phi}(t\mid x_0,x_1)
    =
    (1-\eta)\refdens(t)
    +
    \eta\,\widetilde q_\phi(t\mid x_0,x_1),
    \qquad
    0\leq\eta<1,
    \label{eq:mixture_q}
\end{equation}
where $\widetilde q_\phi$ denotes the adaptive component, for example the proposal in \eqref{eq:q_generic}, and $\eta$ controls how strongly the final sampling distribution departs from the reference schedule. At $\eta=0$, sampling is entirely governed by $\refdens$, while larger $\eta$ places progressively more weight on the adaptive proposal.

\begin{proposition}[\rev{Properties of the safe mixture}]
\label{prop:bounded_weights}
\rev{Let $0\leq\eta<1$ and let $\widetilde q_\phi(\cdot\mid x_0,x_1)$ be any probability density on $[0,1]$. Then the mixture proposal in \eqref{eq:mixture_q} satisfies the following.}
\begin{enumerate}[label=(\roman*),leftmargin=1.8em]
    \item \rev{\emph{Unbiasedness.} It satisfies the support condition \eqref{eq:support_condition}, so the importance-corrected objective \eqref{eq:importance_loss} under $q_{\eta,\phi}$ equals the reference FM objective, whatever the choice of $\widetilde q_\phi$.}
    \item \rev{\emph{Bounded weights.}} For every $t$ with $\refdens(t)>0$,
    \begin{equation}
        0
        \leq
        \frac{\refdens(t)}
             {q_{\eta,\phi}(t\mid x_0,x_1)}
        \leq
        \frac{1}{1-\eta}.
        \label{eq:weight_bound}
    \end{equation}
    \item \rev{\emph{Bounded variance inflation.} For a fixed pair $\pathx=(x_0,x_1)$, the importance-weighted residual $w(T,\pathx)\,\ell_{\theta,\pathx}(T)$ with $T\sim q_{\eta,\phi}(\cdot\mid\pathx)$ satisfies
    \[
        \E_{T\sim q_{\eta,\phi}}\!\left[w(T,\pathx)^2\,\ell_{\theta,\pathx}(T)^2\,\middle|\,\pathx\right]
        \leq
        \frac{1}{1-\eta}\,
        \E_{T\sim\refdens}\!\left[\ell_{\theta,\pathx}(T)^2\,\middle|\,\pathx\right].
    \]}
\end{enumerate}
\end{proposition}
\noindent\textit{Proof.} See Appendix~\ref{app:proof_bounded_weights}.

The parameter $\eta$ therefore has both a computational and \rev{a} statistical interpretation. It controls how aggressively training can concentrate on critical regions and, through \eqref{eq:weight_bound}, places an explicit upper bound on the corresponding importance weights. \rev{Proposition~\ref{prop:bounded_weights} makes the resulting guarantees precise. By part~(i), the corrected objective remains unbiased whatever the choice of $\widetilde q_\phi$; by part~(iii), the second moment of the corrected estimator never exceeds $1/(1-\eta)$ times that obtained under reference sampling, however poorly $\widetilde q_\phi$ reflects the true difficulty. The same bound holds for the importance-weighted gradient estimator, which is the quantity that drives the parameter updates (Corollary~\ref{cor:mixture_chi2}, Appendix~\ref{app:mixture_chi2}). The parameter $\eta$ thus trades adaptivity against worst-case variance: larger values allow stronger concentration on critical regions but weaken the bound, while the worst-case increase in variance vanishes as $\eta\to0$. These bounds concern the worst case only; when $\widetilde q_\phi$ approximates the oracle allocations of Section~\ref{sec:optimal_q}, the corrected estimator may have substantially lower variance than reference sampling.} Thus $\eta$ provides a simple safeguard against excessive variance \rev{without sacrificing the benefits of adaptive allocation}.

\section{Criticality Score Proposals: Where Should We Collocate?}
\label{sec:criticality}

The framework in Section~\ref{sec:method} is agnostic to the particular criticality score $\crit(x_0,x_1,t)$, i.e. the scalar used in \eqref{eq:q_criticality}. We now develop several choices that capture different notions of local transport difficulty. Some \rev{of these} are naturally defined at a space-time location $(z,t)$. For any such score $\crit(z,t)$, we use its pair-conditioned version
$
\crit(x_0,x_1,t)
:=
\crit(\gamma(t;x_0,x_1),t),
$
so that it can be inserted directly into the proposal $q_\phi(t\mid x_0,x_1)$ in \eqref{eq:q_generic}.

\begin{figure}[t]
\centering
\resizebox{\ifdim\linewidth<14.3cm \linewidth\else 14.3cm\fi}{!}{%
\begin{tikzpicture}[>=Latex,font=\scriptsize]
\begin{scope}[yscale=1.0]
    \draw[->,gray] (0,-1.9) -- (8.5,-1.9) node[below left] {$t$};
    \draw[->,gray] (0,-1.9) -- (0,2.5) node[below left] {$z$};
    \node[below,gray] at (0,-1.9) {$0$};
    \node[below,gray] at (8,-1.9) {$1$};
    \draw[gray] (8,-1.95) -- (8,-1.85);
    \coordinate (P) at (1.9,1.2);
    \foreach \s in {0.55,0.2,-0.15,-0.5}{
        \draw[->,gray!70,thin] ($(P)+(-0.9,-0.9*\s)$) -- ($(P)+(1.0,1.0*\s)$);
    }
    \draw[red!70!black,thick] (P) circle (0.22);
    \node[align=center,anchor=south] at (1.9,1.75)
        {$\crit_{\mathrm{var}}$: conditional\\slopes disagree ($\SigU$)};
    \draw[very thick,blue!70!black,domain=0:8,samples=120,smooth]
        plot (\x,{-1.3+0.12*\x+1.1*(1+tanh(1.8*(\x-5)))});
    \node[blue!70!black,anchor=north west] at (0.1,-1.25) {$Z_t$};
    \draw[->,thick] (2.6,-0.988) -- (3.6,-0.868);
    \node[anchor=north] at (3.2,-0.98) {$v_\theta$: slope};
    \draw[->,thick,orange!80!black] (4.55,-0.39) -- (4.25,0.15);
    \node[orange!80!black,align=right,anchor=east] at (4.3,0.3)
        {$\crit_{\mathrm{acc}}$:\\slope changes fast};
    \fill (4.2,-0.679) circle (1.2pt);
    \draw[dashed,thick,green!45!black] (4.2,-0.679) -- (5.0,-0.264);
    \fill[green!45!black] (5.0,-0.264) circle (1.2pt);
    \fill (5.0,0.4) circle (1.2pt);
    \draw[<->,green!45!black] (5.12,-0.264) -- (5.12,0.4);
    \node[green!45!black,align=left,anchor=west] at (5.2,-0.35)
        {$\crit_{\mathrm{LTE}}$: Euler step\\misses the curve};
    \draw[thin,blue!50,domain=6.0:8,samples=60,smooth]
        plot (\x,{-1.3+0.12*\x+1.1*(1+tanh(1.8*(\x-5)))+0.04*exp(1.3*(\x-6))});
    \draw[thin,blue!50,domain=6.0:8,samples=60,smooth]
        plot (\x,{-1.3+0.12*\x+1.1*(1+tanh(1.8*(\x-5)))-0.04*exp(1.3*(\x-6))});
    \node[blue!50!black,align=center,anchor=north] at (7.1,1.0)
        {$\crit_{\mathrm{sens}}$: neighbouring\\trajectories separate ($J_{v_\theta}$)};
    \foreach \x in {0.4,1.2,1.6,1.8,1.95,2.1,2.3,2.8,3.6,4.1,4.4,4.6,4.75,4.9,5.05,5.2,5.4,5.7,6.3,6.8,7.3,7.7}{
        \draw[red!70!black] (\x,-1.97) -- (\x,-1.83);
    }
    \node[red!70!black,anchor=north] at (4.0,-2.05) {collocation times drawn from $q_\phi(t\mid x_0,x_1)$};
    \node[font=\small] at (-0.3,2.7) {(a)};
\end{scope}
\begin{scope}[xshift=9.6cm,yshift=-1.6cm]
    \draw[->,gray] (0,0) -- (3.9,0) node[below left] {$z^{(1)}$};
    \draw[->,gray] (0,0) -- (0,4.2) node[below left] {$z^{(2)}$};
    \draw[dashed,gray!60] (1.6,2.2) circle (1.4);
    \draw[very thick,blue!70!black] (0.15,0.8) -- (1.6,0.8) arc (-90:0:1.4) -- (3.0,3.9);
    \coordinate (Q) at ({1.6+1.4*cos(-45)},{2.2+1.4*sin(-45)});
    \fill (Q) circle (1.3pt);
    \draw[gray] (1.6,2.2) -- (Q);
    \fill[gray] (1.6,2.2) circle (0.8pt);
    \node[gray,anchor=south east] at (1.75,1.35) {$R=1/\kappa$};
    \draw[->,thick] (Q) -- ++(0.75,0.75) node[anchor=west] {$v$};
    \draw[->,thick,orange!80!black] (Q) -- ++({-0.55+0.25},{0.55+0.25})
        node[anchor=south] {$a_\theta$};
    \draw[->,densely dashed,orange!80!black] (Q) -- ++(-0.55,0.55)
        node[anchor=east] {$a_\perp$};
    \draw[->,densely dashed,orange!80!black] (Q) -- ++(0.25,0.25);
    \node[orange!80!black,anchor=north west] at ($(Q)+(0.2,0.12)$) {$a_\parallel$};
    \node[align=center,anchor=north] at (1.9,-0.25)
        {$\crit_{\mathrm{curv}}=\|a_\perp\|_2/\|v\|_2^2$};
    \node[font=\small] at (-0.3,4.3) {(b)};
\end{scope}
\end{tikzpicture}%
}
\caption{Geometric meaning of the criticality scores. \textbf{(a)} A space-time diagram with time $t$ on the horizontal axis and a one-dimensional slice of the state $z$ on the vertical axis, in which the slope of a curve is a velocity and the bending of a curve is an acceleration. Straight conditional paths (grey) crossing near a space-time point carry conflicting slopes, so that $\SigU$ and $\crit_{\mathrm{var}}$ are large there. Along a trajectory $Z_t$ of the learned ODE (blue), $v_\theta$ is the local slope; $\crit_{\mathrm{acc}}$ is large where the slope changes rapidly; an Euler step along the tangent (dashed green) then misses the trajectory, which $\crit_{\mathrm{LTE}}$ estimates \rev{by comparison with a Heun step}; and $\crit_{\mathrm{sens}}$ is large where neighbouring trajectories separate. The marks on the time axis illustrate a pair-conditioned proposal $q_\phi$ that concentrates collocation times in these difficult intervals. \textbf{(b)} Turning requires at least two spatial dimensions and is therefore shown in state space: the acceleration splits into a component $a_\parallel$ along the velocity, which changes the speed, and a component $a_\perp$ across it, which changes the direction. The curvature score is the reciprocal of the radius of the osculating circle (dashed).}
\label{fig:criticality_geometry}
\end{figure}
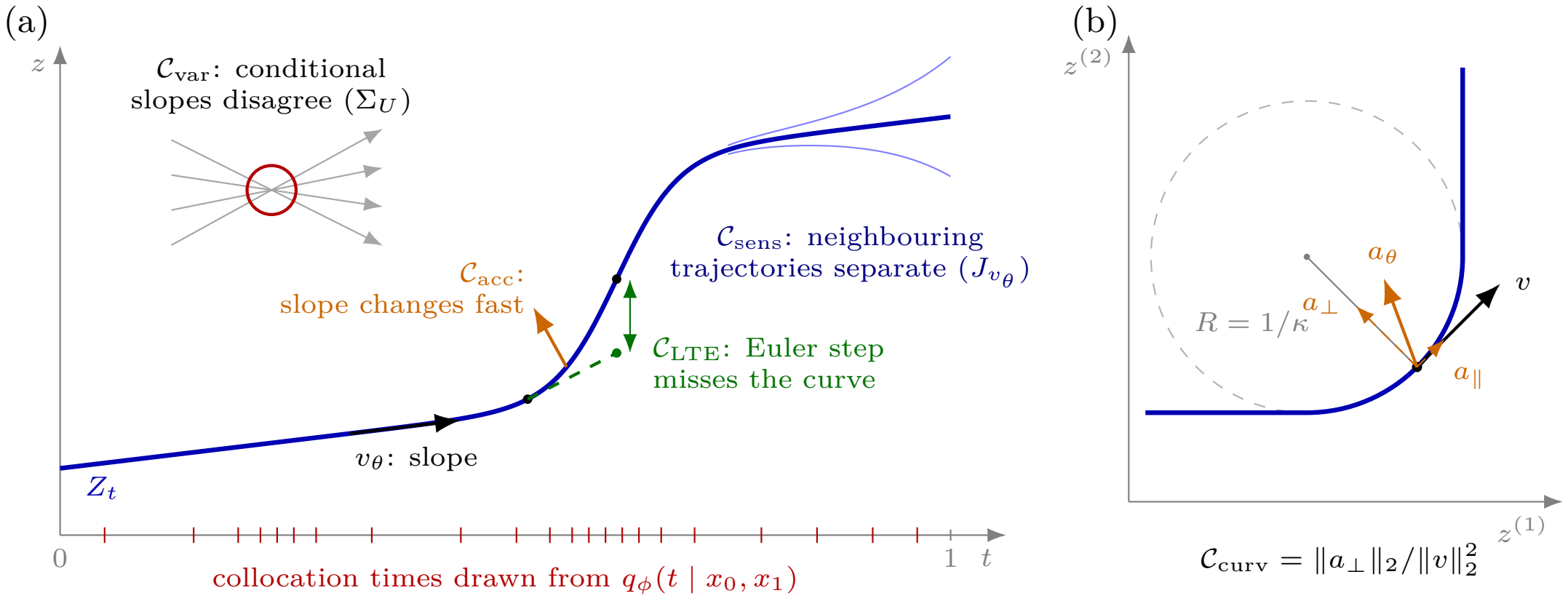

\rev{Figure~\ref{fig:criticality_geometry} summarizes the geometric meaning of the scores developed below.}

\subsection{Directional disagreement: where is the conditional target noisy?}

Our primary criticality signal is the conditional velocity dispersion introduced in Section~\ref{sec:prelim}. We define
\begin{equation}
    \crit_{\mathrm{var}}(z,t)
    :=
    \tr\SigU(z,t),
    \label{eq:c_var}
\end{equation}
where $\SigU(z,t)=\Cov(U_t\mid X_t=z)$ is the conditional velocity covariance defined in \eqref{eq:mean_cov_recall}. Thus $\crit_{\mathrm{var}}(z,t)$ measures the total disagreement\footnote{\rev{Note that for a fixed pair the conditional velocity $U_t=\partial_t\gamma(t;x_0,x_1)$ is deterministic; the pair-conditioned score does not measure variation of this single velocity. Rather, the pair determines \emph{where} its path is at time $t$, and $\crit_{\mathrm{var}}$ evaluates at that location the disagreement among \emph{all} conditional paths, drawn from $\pi$, that pass through it. Consequently, $\crit_{\mathrm{var}}(x_0,x_1,t)$ can vary with $t$ even along a straight path with constant velocity, peaking where the path crosses regions traversed by many paths with conflicting directions. \rev{A worked two-path example is given in Appendix~\ref{app:dispersion_illustration}.}}} among conditional transport directions passing through $(z,t)$ \rev{(Figure~\ref{fig:criticality_geometry}a)}. Along a particular source-target path, the corresponding pair-conditioned score is
$
\crit_{\mathrm{var}}(x_0,x_1,t)
=
\tr\SigU(\gamma(t;x_0,x_1),t).
$

The statistical motivation is direct. Suppose $U_t^{(1)},\ldots,U_t^{(M)}$ are approximately \textit{independent} draws from the local conditional distribution of $U_t$ near $(z,t)$, and let
$
\widehat v_M=M^{-1}\sum_{m=1}^M U_t^{(m)}
$
denote their empirical mean direction. Then
\begin{equation}
    \Cov(\widehat v_M\mid z,t)
    =
    \frac{1}{M}\SigU(z,t).
    \label{eq:sample_mean_cov}
\end{equation}
Hence \rev{a given} number of local samples \rev{yields} a noisier estimate of the population velocity $\vstar(z,t)$ when $\tr\SigU(z,t)$ is large. This \rev{provides} a statistical \rev{rationale for allocating} more collocation points to high-dispersion regions.

\rev{This rationale can be made quantitative. Suppose space-time is partitioned into regions $\mathcal B_1,\ldots,\mathcal B_J$, and that the mean velocity in each region is estimated by averaging $n_j$ approximately independent conditional velocities observed there. By \eqref{eq:sample_mean_cov}, such a local estimate $\widehat v_j$ is unbiased with covariance $\SigU/n_j$, so its expected squared error is $\E\|\widehat v_j-\vstar\|_2^2=\tr\SigU/n_j$, which averages to $s_j^2/n_j$ over the region, where $s_j^2$ is the average of $\tr\SigU$ over $\mathcal B_j$. Weighting each region by its reference probability $a_j$, the quantity $\mathcal E=\sum_j a_j s_j^2/n_j$ is the reference-weighted mean squared error of the local estimates. By Theorem~\ref{thm:risk_decomp}, this is precisely the reducible part of the FM risk, $\E\|v-\vstar\|_2^2$, of a local-mean estimator; the irreducible part $\E[\tr\SigU]$ is unaffected by allocation. We call $\mathcal E$ a \emph{proxy} because a parametric model $v_\theta$ shares information across regions rather than fitting independent local means, and because $\vstar$ and $\SigU$ vary within each region.}

\begin{proposition}[Optimal local sample allocation]
\label{prop:allocation}
Partition space-time into regions $\mathcal B_1,\ldots,\mathcal B_J$. Let $a_j>0$ denote the reference importance of region $\mathcal B_j$\rev{, for example its probability $a_j=\Pr((X_t,t)\in \mathcal B_j)$ with $t\sim\refdens$}, and define
$
s_j^2
:=
\E[\tr\SigU(X_t,t)\mid (X_t,t)\in \mathcal B_j]
$
as its average conditional velocity variance\rev{, assumed positive for all $j$. Suppose that a total budget of $N$ local velocity observations is to be distributed across the regions, with $n_j>0$ observations allocated to $\mathcal B_j$, and that the mean velocity in each region is estimated by averaging the observations it receives.}
\color{black}
Consider the continuous allocation problem of minimizing the following objective over $n_1,\ldots,n_J>0$, subject to $\sum_{j=1}^J n_j=N$:
\begin{equation}
    \mathcal E(n_1,\ldots,n_J)
    :=
    \sum_{j=1}^J\frac{a_j s_j^2}{n_j},
    \label{eq:allocation_problem}
\end{equation}
where $\mathcal E$ is the proxy estimation error:
\color{black}
the reference-weighted mean squared error of the local mean-velocity estimates, and hence a proxy for the reducible part of the FM risk in Theorem~\ref{thm:risk_decomp}.
The problem \eqref{eq:allocation_problem} has the unique minimizer
\begin{equation}
    n_j
    =
    N
    \frac{\sqrt{a_j}\,s_j}
         {\sum_{k=1}^J\sqrt{a_k}\,s_k},
    \label{eq:neyman_like}
\end{equation}
\rev{with minimal proxy error $\mathcal E_{\min}=N^{-1}\bigl(\sum_{j=1}^J\sqrt{a_j}\,s_j\bigr)^2$.} For equal region weights $a_j$, the optimal allocation is therefore proportional to the local standard deviation $s_j$.
\end{proposition}
\noindent\textit{Proof.} See Appendix~\ref{app:proof_allocation}.

Proposition~\ref{prop:allocation} formalizes the rule ``sample more where the directions disagree'', but \rev{with} an important qualification\rev{: under} this local mean-estimation criterion, the allocation \rev{scales} with the conditional standard deviation $s_j$, rather than with the variance $s_j^2$. \rev{This is the familiar Neyman allocation of stratified sampling \citep{rice2007mathematical}. By comparison, the uniform allocation $n_j=N/J$ yields $\mathcal E_{\mathrm{unif}}=J N^{-1}\sum_{j=1}^J a_j s_j^2$, and the Cauchy--Schwarz inequality gives $\mathcal E_{\min}\leq\mathcal E_{\mathrm{unif}}$, with equality if and only if all the products $\sqrt{a_j}\,s_j$ are equal. The gain from adaptive allocation is therefore largest when these products are heterogeneous across regions, that is, when transport difficulty is unevenly distributed, consistent with the discussion in Section~\ref{sec:intro}.} Integer sample counts can be obtained by rounding the continuous allocation in \eqref{eq:neyman_like} while preserving the total budget $N$.

\subsection{Two meanings of high directional variance}
\label{sec:two_meanings}

The allocation result above motivates denser collocation when the directional dispersion $\tr\SigU(z,t)$ is large. However, a large value of $\tr\SigU(z,t)$ can have two related but distinct implications.

\paragraph{Estimation difficulty.}
The conditional mean velocity $\vstar(z,t)$ in \eqref{eq:mean_cov_recall} may \rev{remain well defined} even when the individual conditional targets $U_t$ fluctuate strongly around it. In this case, the covariance relation \eqref{eq:sample_mean_cov} shows that additional local observations reduce the sampling uncertainty of the empirical mean $\widehat v_M$. Adaptive collocation is therefore a natural response: more observations are allocated where estimating $\vstar(z,t)$ accurately requires more information.

\paragraph{Transport ambiguity.}
Large $\tr\SigU(z,t)$ can also reveal structural disagreement created by the source-target coupling $\pi$ or path family $\gamma$. For example, if two conditional paths reaching the same space-time location carry velocities $U_t^{(1)}=u$ and $U_t^{(2)}=-u$ \rev{with equal conditional probability}, then their conditional mean is $\vstar(z,t)=0$, even though neither conditional trajectory has zero velocity. Additional samples estimate this mean more accurately but do not remove the underlying conflict between the transport directions.

\rev{High directional variance should therefore} not always be interpreted simply as a request for more collocation points. \rev{Where the dispersion is moderate and the local mean can be estimated more accurately with additional data, increasing the local sampling density through $q_\phi$ is appropriate.} By contrast, persistently strong directional disagreement may indicate that the coupling $\pi$ or path $\gamma$ itself should be reconsidered. Importantly, the magnitude of $\tr\SigU$ alone does not determine which regime applies; \rev{distinguishing the two is a diagnostic task that} may require examining the local directional structure or how the \color{black}estimated \color{black} dispersion evolves during training.

This distinction also clarifies \textit{the complementary roles of transport design and collocation design}. Methods such as optimal-transport conditional flow matching modify the coupling $\pi$ to simplify conditional transport \citep{tong2023otcfm}, while rectification modifies the induced transport geometry to produce straighter trajectories \citep{liu2023rectified}. \revg{Adaptive} collocation instead primarily addresses where along the chosen paths training computation should be allocated. In the notation of \eqref{eq:three_designs}, the former \rev{concern} the choices of $\pi$ and $\gamma$, whereas our proposal adapts the collocation distribution $q_\phi(t\mid x_0,x_1)$.

\subsection{Estimating local velocity dispersion}

The quantities $\vstar(z,t)$ and $\SigU(z,t)$ in \eqref{eq:mean_cov_recall} condition on the exact event $X_t=z$, which \rev{has probability zero in a continuous state space, so they} cannot be estimated directly from finite samples. \rev{A simple remedy} is to pool nearby transport observations using a space-time kernel.

Given transport samples $\{(X_{t_i}^{(i)},t_i,U_{t_i}^{(i)})\}_{i=1}^M$, define the local weight
\begin{equation}
    \omega_i(z,t)
    =
    K_{\mathrm s}(X_{t_i}^{(i)}-z)
    K_{\mathrm t}(t_i-t),
    \label{eq:kernel_weights}
\end{equation}
where $K_{\mathrm s}$ and $K_{\mathrm t}$ are \textit{spatial} and \textit{temporal} kernels with bandwidths $h_{\mathrm s}>0$ and $h_{\mathrm t}>0$, respectively. The bandwidths control the sizes of the neighbourhoods over which observations are regarded as locally comparable. The corresponding weighted estimates are
\begin{align}
    \widehat v(z,t)
    &=
    \frac{\sum_i \omega_i(z,t)U_{t_i}^{(i)}}
         {\sum_i \omega_i(z,t)},
    \label{eq:kernel_mean}
    \\
    \widehat\Sigma_U(z,t)
    &=
    \frac{
        \sum_i
        \omega_i(z,t)
        \bigl(U_{t_i}^{(i)}-\widehat v(z,t)\bigr)
        \bigl(U_{t_i}^{(i)}-\widehat v(z,t)\bigr)^\top
    }{
        \sum_i\omega_i(z,t)
    }.
    \label{eq:kernel_cov}
\end{align}
Here $\widehat v(z,t)$ estimates the conditional mean velocity $\vstar(z,t)$, while $\widehat\Sigma_U(z,t)$ estimates \rev{the} local directional covariance $\SigU(z,t)$ \citep{nadaraya1964estimating,watson1964smooth}.
\rev{Both estimators arise as the mean and covariance of a single weighted empirical distribution of nearby velocities; a step-by-step derivation is given in Appendix~\ref{app:kernel_estimators}.}
In high-dimensional state spaces, the full covariance need not be stored: the scalar score $\tr\widehat\Sigma_U$ can be estimated directly from weighted squared deviations, or a low-rank or sketched approximation can be maintained.

\color{black}
\rev{When the observations are collected under adaptive proposals rather than under $\refdens$, the pairs observed near a given time are over-represented in proportion to their proposal densities, and the estimates above then target a tilted conditional mean rather than $\vstar$ (cf.\ Proposition~\ref{prop:weighted_minimizer}). This is corrected by replacing $\omega_i(z,t)$ with $w_i\,\omega_i(z,t)$ in \eqref{eq:kernel_mean} and \eqref{eq:kernel_cov}, where $w_i=w(t_i,X_0^{(i)},X_1^{(i)})$ is the importance weight \eqref{eq:importance_weight_intro} computed with the proposal actually used to collect observation $i$, namely the full mixture density $q_{\eta,\phi}$ when the safe mixture \eqref{eq:mixture_q} is used. For a proposal that depends on $t$ only, the weight is common to all pairs observed at a given time and cancels as the temporal bandwidth shrinks, so the correction is essential only for pair-conditioned proposals.}
\color{black}

\paragraph{A model-based alternative.}
Kernel estimation is not the only way to construct a local difficulty map. The per-sample residual $\ell_\theta(t;x_0,x_1)$ defined in \eqref{eq:ell_def} \rev{reflects} both local conditional dispersion and current model error\rev{, in accordance with Theorem~\ref{thm:risk_decomp}}. A lightweight critic $c_\psi(z,t)$, with parameters $\psi$, can therefore be trained to predict a local moving average of $\ell_\theta$. Early in training, this quantity reflects both irreducible target variation and \rev{model error}; as the velocity model improves, it increasingly reflects persistent local difficulty\rev{, dominated by the irreducible term $\tr\SigU$}. Such a critic provides an inexpensive online approximation when direct covariance estimation is costly.

\subsection{Velocity change and material acceleration}

Directional dispersion measures disagreement among conditional targets. A complementary question is whether the learned marginal field itself changes rapidly along a generated trajectory. \rev{Recall from} \eqref{eq:material_acc} \rev{that the material acceleration is}
$
a_\theta=\partial_t v_\theta+J_{v_\theta}v_\theta.
$
We therefore define the acceleration-based criticality score
\begin{equation}
    \crit_{\mathrm{acc}}(z,t)
    :=
    \|a_\theta(z,t)\|_2.
    \label{eq:c_acc}
\end{equation}
A large $\crit_{\mathrm{acc}}$ \rev{indicates} that a particle following the learned ODE experiences a rapid change in velocity, either because the field changes explicitly with time or because the trajectory enters a region with different local velocities. \rev{In the space-time diagram of Figure~\ref{fig:criticality_geometry}a, this appears as a rapid change in the slope of the trajectory.}

When derivatives of $v_\theta$ are inconvenient to compute, a finite-difference proxy can be used. For a small step $h>0$, let $z_{t+h}$ denote the state obtained by advancing the learned ODE from $z_t$ to time $t+h$. Then
\begin{equation}
    \crit_{\Delta v}(z_t,t;h)
    :=
    \frac{
        \|v_\theta(z_{t+h},t+h)-v_\theta(z_t,t)\|_2
    }{h}
    \label{eq:c_deltav}
\end{equation}
approximates the magnitude of the material derivative of the velocity along the trajectory. If the velocity changes little, a coarse temporal mesh may already resolve the dynamics; rapid changes suggest that additional collocation points \rev{are likely to be} useful.

\subsection{Curvature: where does the flow turn?}

Material acceleration $a_\theta$ mixes changes in speed with changes in direction. To isolate the turning component, let
$
v=v_\theta(z,t)
$
and define a regularized approximation to the projection onto directions orthogonal to $v$ by\footnote{Without regularization, $P_v^\perp=I-vv^\top/\|v\|_2^2$ is the orthogonal projector onto the subspace perpendicular to $v$, satisfying $P_v^\perp v=0$. With $\delta>0$, exact orthogonality is relaxed for numerical stability:
$
P_v^\perp v
=
\delta v/(\|v\|_2^2+\delta),
$
which approaches zero as $\delta\to0$ or when $\|v\|_2^2\gg\delta$.}
\begin{equation}
    P_v^\perp
    :=
    I
    -
    \frac{vv^\top}{\|v\|_2^2+\delta},
    \label{eq:orthogonal_projection}
\end{equation}
where $I$ is the identity matrix and $\delta>0$ is a small stabilizing constant that avoids division by zero when the local speed is small\rev{. The curvature score is then}
\begin{equation}
    \crit_{\mathrm{curv}}(z,t)
    :=
    \frac{
        \|P_v^\perp a_\theta(z,t)\|_2
    }{
        \|v\|_2^2+\delta
    }.
    \label{eq:c_curv}
\end{equation}

This quantity is a regularized trajectory-curvature score: $P_v^\perp a_\theta$ retains the component of acceleration that changes the direction of motion rather than merely its speed\rev{, and for $\delta=0$ the score reduces to the classical curvature of the trajectory, the reciprocal of the radius of the circle that best fits the path locally (Figure~\ref{fig:criticality_geometry}b). It is therefore large where the learned trajectory bends sharply, and it depends on the shape of the path rather than on how quickly the path is traversed. This distinguishes it from $\crit_{\mathrm{acc}}$, which also responds to changes of speed and grows with the speed itself. Its use for collocation rests on a simple numerical observation: \textit{a sharply bending trajectory is poorly approximated by the straight segments of a coarse ODE step}. By a second-order Taylor expansion, an Euler step of size $h$ deviates from the true trajectory by approximately $\tfrac12 h^2 a_\theta$, whose component perpendicular to the direction of motion has size $\tfrac12 h^2\|P_v^\perp a_\theta\|_2=\tfrac12 h^2\|v\|_2^2\,\crit_{\mathrm{curv}}$ for $\delta=0$. Regions of high curvature are therefore those in which the learned field must be resolved most carefully if it is to be integrated accurately with few steps, and they are natural candidates for denser training-time collocation.}

\paragraph{\rev{Construction of the score.}}
\rev{The form of \eqref{eq:c_curv} follows from 4 steps.

\emph{Step 1: separate speeding up from turning.} Let $e_v:=v/\|v\|_2$ denote the unit direction of motion, and split the acceleration into a part along this direction and a part perpendicular to it:
\begin{equation*}
    a_\theta=a_\parallel+a_\perp,
    \qquad
    a_\parallel:=(e_v^\top a_\theta)\,e_v,
    \qquad
    a_\perp:=a_\theta-a_\parallel .
\end{equation*}
The parallel part $a_\parallel$ can only make the particle speed up or slow down, whereas the perpendicular part $a_\perp$ can only make it change direction. For $\delta=0$, the projection \eqref{eq:orthogonal_projection} keeps exactly the perpendicular part, since $vv^\top/\|v\|_2^2=e_ve_v^\top$ and hence
\begin{equation*}
    P_v^\perp a_\theta
    =
    (I-e_ve_v^\top)\,a_\theta
    =
    a_\theta-(e_v^\top a_\theta)\,e_v
    =
    a_\perp .
\end{equation*}
The numerator of \eqref{eq:c_curv} therefore ignores changes of speed and retains only turning.

\emph{Step 2: confirm that only $a_\perp$ turns the particle.} Along a trajectory $Z_t$ of the learned ODE, write $v=v_\theta(Z_t,t)$, so that $\dd v/\dd t=a_\theta(Z_t,t)$ by the definition of material acceleration in \eqref{eq:material_acc}. The speed $\|v\|_2=(v^\top v)^{1/2}$ then changes at the rate
\begin{equation*}
    \frac{\dd\|v\|_2}{\dd t}
    =
    \frac{1}{2(v^\top v)^{1/2}}\,\frac{\dd(v^\top v)}{\dd t}
    =
    \frac{2v^\top a_\theta}{2\|v\|_2}
    =
    e_v^\top a_\theta ,
\end{equation*}
which involves only the parallel part. Applying the quotient rule to $e_v=v/\|v\|_2$ and substituting this rate,
\begin{equation*}
    \frac{\dd e_v}{\dd t}
    =
    \frac{1}{\|v\|_2}\frac{\dd v}{\dd t}
    -
    \frac{v}{\|v\|_2^2}\,\frac{\dd\|v\|_2}{\dd t}
    =
    \frac{a_\theta}{\|v\|_2}
    -
    \frac{e_v\,(e_v^\top a_\theta)}{\|v\|_2}
    =
    \frac{a_\perp}{\|v\|_2}.
\end{equation*}
The direction of motion thus changes only through $a_\perp$, and $\|a_\perp\|_2/\|v\|_2$ is the rate of turning per unit time.

\emph{Step 3: measure turning per unit distance.} The rate per unit time depends on how fast the particle moves: the same bend taken twice as fast is turned through twice as quickly. To obtain a property of the path alone, we measure turning per unit distance travelled instead. Since distance is covered at the rate $\|v\|_2$, this requires one further division by $\|v\|_2$, giving
\begin{equation*}
    \kappa
    =
    \frac{\|a_\perp\|_2/\|v\|_2}{\|v\|_2}
    =
    \frac{\|a_\perp\|_2}{\|v\|_2^2},
\end{equation*}
which is \eqref{eq:c_curv} with $\delta=0$, and is the classical curvature. For example, motion at constant speed $c$ around a circle of radius $R$ has $a_\parallel=0$ and $\|a_\perp\|_2=c^2/R$, so that $\kappa=(c^2/R)/c^2=1/R$, whatever the speed $c$; this confirms that the score measures the shape of the path rather than its speed.

\emph{Step 4: regularize where the speed is small.} Where $\|v\|_2$ approaches zero, the direction of motion, and hence curvature, is undefined, and $\|a_\perp\|_2/\|v\|_2^2$ may become arbitrarily large. 
\color{black}
Adding $\delta>0$ avoids division by zero and yields a finite score for finite acceleration,
\color{black}
 while leaving it essentially unchanged wherever $\|v\|_2^2\gg\delta$.
}

\paragraph{\rev{Where the score applies.}}
As discussed in Section~\ref{sec:prelim}, this score should be applied to the learned marginal ODE rather than to the prescribed straight teacher segment, whose curvature is identically zero. Curvature has also been used to adapt consistency-flow training and inference-time ODE steps \citep{tian2026cacfm,li2026catflow}. Here it serves instead as one possible signal for training-time pair-conditioned collocation, with \rev{Theorem~\ref{thm:importance} ensuring that the reference objective is preserved}.

\subsection{Local sensitivity and stiffness proxies}
\label{sec:sensitivity}

A flow can also be difficult to resolve when its velocity changes strongly with position, even if \rev{individual trajectories neither accelerate nor turn sharply. Whereas $\crit_{\mathrm{acc}}$ and $\crit_{\mathrm{curv}}$ describe the motion along a single trajectory, sensitivity concerns how neighbouring trajectories move relative to one another.} \rev{Using} the spatial Jacobian $J_{v_\theta}(z,t)$ \rev{of $v_\theta$ with respect to $z$, as introduced in} \eqref{eq:material_acc}, a natural local sensitivity score is
\begin{equation}
    \crit_{\mathrm{sens}}(z,t)
    :=
    \|J_{v_\theta}(z,t)\|_{\mathrm{op}}
    \qquad\text{or}\qquad
    \|J_{v_\theta}(z,t)\|_{\mathrm F},
    \label{eq:c_sens}
\end{equation}
where $\|\cdot\|_{\mathrm{op}}$ is the operator norm, measuring the largest local amplification of a perturbation, and $\|\cdot\|_{\mathrm F}$ is the Frobenius norm, measuring aggregate local sensitivity across directions. \rev{Writing $J:=J_{v_\theta}(z,t)$, the two satisfy $\|J\|_{\mathrm{op}}\leq\|J\|_{\mathrm F}\leq\sqrt d\,\|J\|_{\mathrm{op}}$, so the Frobenius norm tends to grow with the dimension and should be normalized accordingly before scores are combined later in \eqref{eq:combined_criticality}.}

\paragraph{\rev{Why the Jacobian matters.}}
\rev{Consider two trajectories of the learned ODE \eqref{eq:inference_ode} that are close at time $t$, and let $\Delta_s$ denote their separation at time $s\geq t$. To first order\footnote{\rev{Let $Z_s$ and $\widetilde Z_s=Z_s+\Delta_s$ be two solutions of \eqref{eq:inference_ode}. Subtracting their equations of motion gives $\dot\Delta_s=v_\theta(Z_s+\Delta_s,s)-v_\theta(Z_s,s)$. A first-order Taylor expansion of $v_\theta$ in its spatial argument about $Z_s$ gives $v_\theta(Z_s+\Delta_s,s)=v_\theta(Z_s,s)+J_{v_\theta}(Z_s,s)\,\Delta_s+O(\|\Delta_s\|_2^2)$, so that $\dot\Delta_s=J_{v_\theta}(Z_s,s)\,\Delta_s+O(\|\Delta_s\|_2^2)$. For nearby trajectories the quadratic remainder is negligible, and the separation evolves according to this linear equation, known as the variational equation of the ODE.}} , $\dot\Delta_s=J_{v_\theta}(Z_s,s)\,\Delta_s$, and Gr\"onwall's inequality\footnote{\rev{Gr\"onwall's inequality states that if a nonnegative function $u$ satisfies $\dot u(s)\leq L(s)\,u(s)$ for $s\geq t$, then $u(t+h)\leq u(t)\exp\bigl(\int_t^{t+h}L(s)\,\dd s\bigr)$: a quantity whose relative growth rate is at most $L$ can grow at most exponentially at that rate. This follows because $\frac{\dd}{\dd s}\bigl[u(s)\exp(-\int_t^s L)\bigr]=\bigl(\dot u(s)-L(s)u(s)\bigr)\exp(-\int_t^s L)\leq0$. Here we take $u(s)=\|\Delta_s\|_2$ and $L(s)=\|J_{v_\theta}(Z_s,s)\|_{\mathrm{op}}$. Wherever $\Delta_s\neq0$, the chain rule, the Cauchy--Schwarz inequality, and the definition of the operator norm give $\frac{\dd}{\dd s}\|\Delta_s\|_2=\Delta_s^\top\dot\Delta_s/\|\Delta_s\|_2\leq\|\dot\Delta_s\|_2=\|J_{v_\theta}(Z_s,s)\,\Delta_s\|_2\leq\|J_{v_\theta}(Z_s,s)\|_{\mathrm{op}}\|\Delta_s\|_2$, which is the required condition. The bound applies to the linearized dynamics; for the exact dynamics, the same argument holds with $\|J_{v_\theta}\|_{\mathrm{op}}$ replaced by a local Lipschitz constant of $v_\theta$ in its spatial argument.}} gives
\begin{equation*}
    \|\Delta_{t+h}\|_2
    \leq
    \exp\!\Bigl(\int_t^{t+h}\|J_{v_\theta}(Z_s,s)\|_{\mathrm{op}}\,\dd s\Bigr)\,
    \|\Delta_t\|_2 .
\end{equation*}
The Jacobian norm therefore bounds how quickly small state errors, whether they arise from approximation of the velocity field or from numerical integration, can grow. A large value indicates that nearby states can experience substantially different velocities, so that local inaccuracies in $v_\theta$ have disproportionate consequences for the generated samples. This separation of neighbouring trajectories is illustrated in Figure~\ref{fig:criticality_geometry}a.}

\paragraph{\rev{Sensitivity versus stiffness.}}
\rev{A large Jacobian norm can, however, arise for different reasons, which the norm alone does not distinguish. If the symmetric part of the Jacobian has a large positive eigenvalue, perturbations along the corresponding directions grow, so that nearby trajectories separate locally and errors are genuinely amplified; this is \emph{sensitivity}. It is measured more sharply by the logarithmic norm $\mu(J):=\lambda_{\max}\bigl((J+J^\top)/2\bigr)$, which satisfies $\mu(J)\leq\|J\|_{\mathrm{op}}$ and, to first order, gives $\|\Delta_{t+h}\|_2\leq e^{h\mu}\|\Delta_t\|_2$ whenever $\mu(J_{v_\theta}(Z_s,s))\leq\mu$ for $s\in[t,t+h]$. If instead the Jacobian has eigenvalues with large negative real parts, the corresponding components of a perturbation decay rapidly, so that the exact flow damps rather than amplifies them, yet explicit solvers become unstable unless the step is small. For the linear test equation $\dot z=\lambda z$ with real $\lambda<0$, for example, each Euler step multiplies the solution by $1+h\lambda$, whose magnitude does not exceed one only if $h\leq2/|\lambda|$. When such rapidly decaying components coexist with much slower dynamics, the step size is dictated by stability rather than accuracy; this is \emph{stiffness} in the classical numerical sense. A large norm may also reflect rapid rotation, corresponding to eigenvalues with large imaginary parts, which neither amplifies nor damps perturbations in the exact flow but likewise restricts the steps of explicit solvers. Since $\|J\|_{\mathrm{op}}$ bounds both $\mu(J)$ and the modulus of every eigenvalue of $J$, a large operator norm is necessary but not sufficient for each of these phenomena. The score \eqref{eq:c_sens} should therefore be regarded as a conservative proxy, which may flag regions that are not in fact problematic, rather than as a formal diagnosis of sensitivity or stiffness. Where a finer distinction is required, the logarithmic norm and estimates of the extreme eigenvalues of $J_{v_\theta}$ can separate the cases. These conclusions are local: for a non-normal Jacobian, perturbations may grow transiently even when all eigenvalues have negative real parts, which is one reason the logarithmic norm, rather than the eigenvalues, governs short-time growth.}

\paragraph{\rev{Computation.}}
\rev{In high-dimensional state spaces the $d\times d$ Jacobian is too costly to form explicitly, but both norms can be estimated from \textit{Jacobian-vector products} computed by \textit{automatic differentiation}, without forming $J$. The squared Frobenius norm satisfies $\|J\|_{\mathrm F}^2=\tr(J^\top J)=\E_u\|Ju\|_2^2$ for any random vector $u$ with $\E[uu^\top]=I$, such as a standard Gaussian or Rademacher vector, so averaging $\|Ju\|_2^2$ over a few random draws gives an unbiased estimate of $\|J\|_{\mathrm F}^2$; its square root is a slightly biased but consistent estimate of $\|J\|_{\mathrm F}$. The operator norm can be approximated by a few iterations of the power method applied to $J^\top J$, each requiring one Jacobian-vector and one vector-Jacobian product; since the resulting Rayleigh quotient never exceeds the largest eigenvalue $\|J\|_{\mathrm{op}}^2$, a truncated run yields a lower bound that improves with further iterations. The logarithmic norm can be estimated in the same way, by applying the power method or the Lanczos algorithm to the symmetric part $(J+J^\top)/2$, whose products with a vector are again available from one product of each type. Where automatic differentiation is inconvenient, finite differences $\|v_\theta(z+h u,t)-v_\theta(z,t)\|_2/h\approx\|J_{v_\theta}(z,t)\,u\|_2$ provide a further approximation: averaging their squares over random directions $u$ with $\E[uu^\top]=I$ estimates $\|J_{v_\theta}\|_{\mathrm F}^2$, while their maximum over unit directions $u$ bounds $\|J_{v_\theta}\|_{\mathrm{op}}$ from below. Each option costs a small number of additional forward or backward passes per query point, which must be weighed against the benefit of adaptive allocation, as discussed in Section~\ref{sec:limitations}.}

\subsection{Local truncation error: train where the solver struggles}

At inference \rev{time}, samples are produced by numerically integrating the learned ODE \eqref{eq:inference_ode}. This suggests allocating training effort according to the local difficulty experienced by the numerical solver itself.

For a state $z_t$ and step size $h>0$\rev{, with $t+h\leq1$}, let
$
k_1=v_\theta(z_t,t)
$
and
$
k_2=v_\theta(z_t+h k_1,t+h).
$
The first-order Euler update and second-order Heun update are, respectively,
\begin{equation}
    z^{\mathrm E}_{t+h}
    =
    z_t+h k_1,
    \qquad
    z^{\mathrm H}_{t+h}
    =
    z_t+\frac{h}{2}(k_1+k_2).
    \label{eq:euler_heun}
\end{equation}
\rev{The} discrepancy \rev{between them} provides a \textit{local truncation-error} (LTE) indicator,
\begin{equation}
    \crit_{\mathrm{LTE}}(z_t,t;h)
    :=
    \|z^{\mathrm H}_{t+h}-z^{\mathrm E}_{t+h}\|_2.
    \label{eq:c_lte}
\end{equation}
\rev{To see what this measures, note that $z^{\mathrm H}_{t+h}-z^{\mathrm E}_{t+h}=\tfrac h2(k_2-k_1)$, and that a first-order Taylor expansion\footnote{\rev{Write $v=v_\theta(z_t,t)$ and assume that $v_\theta$ is twice continuously differentiable. By definition, $k_2=v_\theta(z_t+\Delta z,\,t+\Delta t)$ with spatial increment $\Delta z=hk_1=hv$ and temporal increment $\Delta t=h$. A first-order Taylor expansion of $v_\theta$ in both of its arguments about $(z_t,t)$ gives
\[
    v_\theta(z_t+\Delta z,\,t+\Delta t)
    =
    v+J_{v_\theta}(z_t,t)\,\Delta z+\partial_tv_\theta(z_t,t)\,\Delta t+O\bigl(\|\Delta z\|_2^2+\Delta t^2\bigr),
\]
where the Jacobian accounts for the change in position and the partial time derivative for the change in time. Substituting $\Delta z=hv$ and $\Delta t=h$, both of size $O(h)$, so that the remainder is $O(h^2)$, gives $k_2=v+h\,J_{v_\theta}v+h\,\partial_tv_\theta+O(h^2)$. Subtracting $k_1=v$ leaves $k_2-k_1=h(\partial_tv_\theta+J_{v_\theta}v_\theta)(z_t,t)+O(h^2)$, and the bracket is precisely the material acceleration \eqref{eq:material_acc}. Intuitively, $k_2$ samples the field one step ahead along the Euler direction, so $k_2-k_1$ is the change in velocity experienced by a particle over that step, which is $h$ times its acceleration to first order.}} of $k_2$ about $(z_t,t)$ gives $k_2-k_1=h\bigl(\partial_tv_\theta+J_{v_\theta}v_\theta\bigr)(z_t,t)+O(h^2)=h\,a_\theta(z_t,t)+O(h^2)$, where $a_\theta$ is the material acceleration in \eqref{eq:material_acc}. Hence
\begin{equation*}
    z^{\mathrm H}_{t+h}-z^{\mathrm E}_{t+h}
    =
    \tfrac12h^2\,a_\theta(z_t,t)+O(h^3).
\end{equation*}
The exact solution of \eqref{eq:inference_ode} through $z_t$ deviates from the Euler step by the same leading term\footnote{\rev{Let $Z_s$ be the exact solution of \eqref{eq:inference_ode} with $Z_t=z_t$. Under the same smoothness assumption, $Z_s$ is three times continuously differentiable in $s$, and a second-order Taylor expansion in time gives $Z_{t+h}=z_t+h\dot Z_t+\tfrac12h^2\ddot Z_t+O(h^3)$. The ODE gives $\dot Z_t=v_\theta(z_t,t)=k_1$. Differentiating $\dot Z_s=v_\theta(Z_s,s)$ once more by the chain rule, exactly as in the definition of material acceleration, gives $\ddot Z_t=\partial_tv_\theta(z_t,t)+J_{v_\theta}(z_t,t)\dot Z_t=a_\theta(z_t,t)$. Hence $Z_{t+h}=z_t+hk_1+\tfrac12h^2a_\theta(z_t,t)+O(h^3)$, and subtracting the Euler update $z^{\mathrm E}_{t+h}=z_t+hk_1$ gives $Z_{t+h}-z^{\mathrm E}_{t+h}=\tfrac12h^2a_\theta(z_t,t)+O(h^3)$: Euler retains only the first-order term of the expansion and misses the curvature term. By contrast, the Heun update can be written as $z^{\mathrm H}_{t+h}=z^{\mathrm E}_{t+h}+\tfrac h2(k_2-k_1)=z_t+hk_1+\tfrac12h^2a_\theta(z_t,t)+O(h^3)$, by the preceding footnote, which agrees with $Z_{t+h}$ up to $O(h^3)$.}} $\tfrac12h^2a_\theta(z_t,t)$, whereas the Heun step deviates from it only by $O(h^3)$. The indicator \eqref{eq:c_lte} therefore estimates, to leading order, the local error of the lower-order Euler step, not that of the Heun step.} Embedded solver differences are classical indicators of local numerical error \citep{dormand1980family,hairer1993solving}\rev{, and are used in exactly this way to control the step size of adaptive solvers. Two consequences follow for their use as criticality scores. First, as $h\to0$, $\crit_{\mathrm{LTE}}\approx\tfrac12h^2\crit_{\mathrm{acc}}$, so the indicator adds information beyond the acceleration score chiefly at the larger step sizes of few-step generation, where the higher-order terms are no longer negligible. Secondly, because the indicator scales with $h^2$, the same step size should be used at all locations being compared; a natural choice is the step size of the intended inference solver.}

A large $\crit_{\mathrm{LTE}}$ indicates that a coarse step does not resolve the local dynamics well\rev{, as illustrated in Figure~\ref{fig:criticality_geometry}a}, motivating denser training-time collocation in the same region. \rev{Denser collocation does not itself reduce the truncation error, which is determined by the field and the solver. Its rationale is rather that regions in which the field changes substantially over a single step are also those in which it is likely to be hardest to learn, and in which errors in the learned field compound with discretization error during generation; concentrating evaluations there reduces the noise with which these regions are learned under a finite training budget, although, under importance correction, it does not increase their weight in the objective (Section~\ref{sec:role_of_q}). Moreover, the pair-conditioned score evaluates the indicator at the interpolation state $z_t=\gamma(t;x_0,x_1)$; such states are representative of those visited by the inference solver only insofar as the learned flow reproduces the marginals $\rho_t$, that is, insofar as $v_\theta$ approximates $\vstar$.} This \rev{links} where the velocity field is learned carefully \rev{to} where it is difficult to integrate accurately at inference\rev{--a link that} may be particularly useful when the goal is generation with \rev{few} function evaluations.

\subsection{Residual and gradient magnitude}

The preceding scores infer difficulty from transport statistics, geometry, or numerical sensitivity. The most direct measures instead ask where the current FM objective or its parameter update is large. Using the per-sample residual $\ell_\theta(t;x_0,x_1)$ from \eqref{eq:ell_def}, define
\begin{equation}
    \crit_{\mathrm{loss}}(x_0,x_1,t)
    :=
    \ell_\theta(t;x_0,x_1),
    \qquad
    \crit_{\mathrm{grad}}(x_0,x_1,t)
    :=
    \|\nabla_\theta\ell_\theta(t;x_0,x_1)\|_2.
    \label{eq:loss_grad_scores}
\end{equation}
The loss score $\crit_{\mathrm{loss}}$ emphasizes locations where the current velocity prediction is inaccurate, while the gradient score $\crit_{\mathrm{grad}}$ emphasizes locations \rev{whose per-sample gradient, and hence contribution to the parameter update, is large. Since $\nabla_\theta\ell_\theta=2\,(\partial_\theta v_\theta)^\top(v_\theta-U_t)$, where $\partial_\theta v_\theta$ is the Jacobian of the network output with respect to its parameters, evaluated at $(\gamma(t;x_0,x_1),t)$, the gradient score combines the size of the residual with the sensitivity of the output to the parameters: it vanishes wherever the prediction is exact, and can be small even where the residual is large if the output there is insensitive to $\theta$. Unlike the scores above, both depend on the conditional velocity of the particular pair, and not only on its location $(\gamma(t;x_0,x_1),t)$.}

These two quantities, $\crit_{\mathrm{loss}}$ and $\crit_{\mathrm{grad}}$, cannot \rev{in general} be known exactly before evaluating the model at a candidate collocation time $t$. In practice, they can be approximated using values cached from previous iterations, a learned critic such as $c_\psi$\rev{, which predicts the conditional mean of $\ell_\theta$ at $(z,t)$ rather than the residual of the particular pair}, or \rev{coarse probes on} a small candidate set evaluated before \rev{the final collocation points are selected. In the last case, the probed values must be extended to a density on the whole of $[0,1]$, for example by piecewise-constant interpolation between candidate times, so that the support condition \eqref{eq:support_condition} holds and the importance weight is computed from the density actually sampled; drawing $T$ from the candidate set alone would instead require a discrete version of the importance correction.} Their importance is not \rev{merely} heuristic: as shown \rev{in Section~\ref{sec:optimal_q}}, loss and gradient magnitude arise naturally from variance-optimal importance sampling. \rev{In particular, inserting $\crit_{\mathrm{loss}}$ into \eqref{eq:q_generic} with $\alpha=1$ gives $q_\phi\propto\refdens\,(\eps+\ell_\theta)$, which tends to the oracle loss-optimal proposal \eqref{eq:q_loss_optimal} as $\eps\to0$, and the same holds for $\crit_{\mathrm{grad}}$ and the oracle gradient-optimal proposal \eqref{eq:q_grad_optimal}. For these two scores, $\alpha=1$ is therefore the natural exponent when the aim is variance reduction.}

\paragraph{Summary of criticality signals.}
The scores above capture complementary notions of local transport difficulty. The dispersion score $\crit_{\mathrm{var}}$ measures statistical ambiguity in the conditional velocity target; $\crit_{\mathrm{acc}}$\rev{, or its finite-difference proxy $\crit_{\Delta v}$,} and $\crit_{\mathrm{curv}}$ characterize variation in the learned marginal flow; $\crit_{\mathrm{sens}}$ captures local sensitivity; $\crit_{\mathrm{LTE}}$ measures numerical integration difficulty; and $\crit_{\mathrm{loss}}$ and $\crit_{\mathrm{grad}}$ directly characterize current optimization difficulty. As summarized in Table~\ref{tab:criticality_scores}, these signals require different amounts and types of information \rev{and serve different purposes.}

\rev{The scores can be used in three ways. \emph{Individually}, a single score is inserted into the proposal \eqref{eq:q_generic}, through its pair-conditioned version $\crit(\gamma(t;x_0,x_1),t)$ in the case of the space-time scores; the exponent $\alpha$ controls how strongly collocation concentrates on high-criticality times, and $\eps$ how much probability is retained elsewhere. The choice of score should follow the purpose of adaptation: $\crit_{\mathrm{loss}}$, $\crit_{\mathrm{grad}}$, and, as their proxy, $\crit_{\mathrm{var}}$ target the variance of the training estimator (Section~\ref{sec:optimal_q}), whereas $\crit_{\mathrm{acc}}$, $\crit_{\mathrm{curv}}$, $\crit_{\mathrm{sens}}$, and $\crit_{\mathrm{LTE}}$ \rev{concentrate evaluations where inference is hardest, so that the learned field is estimated more precisely there under a finite training budget; they are most relevant to few-step generation. Under importance correction, neither group changes the weight that a region receives in the objective (Section~\ref{sec:role_of_q}).}
\emph{In combination}, several scores are first placed on comparable, non-negative scales and then added with non-negative weights, as in the composite scores \eqref{eq:combined_criticality} and \eqref{eq:augmented_criticality} of Section~\ref{sec:algorithm}; the weights may also change during training, for example to emphasize loss-based signals early, when model error dominates the residual, and dispersion- or solver-based signals later. \emph{With a safeguard}, the resulting adaptive proposal is mixed with the reference density through \eqref{eq:mixture_q}, which bounds the importance weights whichever score is used. In every case, the proposal determines the importance weight $w(t,x_0,x_1)$ in \eqref{eq:importance_weight_intro}, and the proposal and its weight together yield the corrected objective \eqref{eq:importance_loss}. The choice and combination of scores therefore affect only where computation is spent, and hence the variance of the training estimator, but not the population objective, which remains the reference FM objective whenever the support condition \eqref{eq:support_condition} holds.} \rev{Appendix~\ref{app:criticality} collects the scores in one place, together with three auxiliary signals.}

\begin{table}[t]
\centering
\caption{Comparison of candidate criticality signals for adaptive collocation. Each score captures a different notion of local transport difficulty and can be inserted into the proposal $q_\phi$ in \eqref{eq:q_generic}\rev{, either individually or as part of the composite scores \eqref{eq:combined_criticality} and \eqref{eq:augmented_criticality}. Under importance correction, every score changes only where evaluations are concentrated, and hence the precision of the corresponding estimates under a finite budget, not the objective (Theorem~\ref{thm:importance})}.}
\label{tab:criticality_scores}
\small
\begin{tabular}{@{}>{\raggedright\arraybackslash}p{0.03\linewidth}>{\raggedright\arraybackslash}p{0.36\linewidth}>{\raggedright\arraybackslash}p{0.37\linewidth}>{\raggedright\arraybackslash}p{0.16\linewidth}@{}}
\toprule
\textbf{Score} & \textbf{What it measures} & \textbf{Information required} & \rev{\textbf{Main use}} \\
\midrule
$\crit_{\mathrm{var}}$
& Conditional directional disagreement
& Local statistics of $U_t$ or an estimated critic
& \rev{Estimator variance}
\\

$\crit_{\mathrm{acc}}$
& Rate of change of the learned velocity along a trajectory
& \rev{One Jacobian-vector product of $v_\theta$ in the space-time direction $(v_\theta,1)$}
& \rev{Precision where the field varies fast}
\\

\rev{$\crit_{\Delta v}$}
& \rev{Finite-difference proxy for $\crit_{\mathrm{acc}}$}
& \rev{Two evaluations of $v_\theta$ and a short ODE step}
& \rev{Precision where the field varies fast}
\\

$\crit_{\mathrm{curv}}$
& Turning of the learned marginal trajectory
& $v_\theta$ and material acceleration $a_\theta$
& \rev{Precision where the flow turns}
\\

$\crit_{\mathrm{sens}}$
& Local sensitivity of velocity to state perturbations
& Jacobian-vector \rev{and vector-Jacobian} products of $v_\theta$
& \rev{Precision where errors amplify}
\\

$\crit_{\mathrm{LTE}}$
& Local numerical integration difficulty
& \rev{Two evaluations of $v_\theta$ (Euler and Heun stages)}
& \rev{Precision where the solver errs}
\\

$\crit_{\mathrm{loss}}$
& Current FM prediction error
& Per-sample residual $\ell_\theta$\rev{, probed, cached, or predicted}
& \rev{Estimator variance}
\\

$\crit_{\mathrm{grad}}$
& Magnitude of the \rev{per-sample parameter gradient}
& \rev{Per-sample gradient} $\nabla_\theta\ell_\theta$\rev{, one backward pass per candidate}
& \rev{Gradient variance}
\\
\bottomrule
\end{tabular}
\end{table}

\section{Adaptive Sampling Can Help Reduce Estimator Variance}
\label{sec:optimal_q}

The criticality scores in Section~\ref{sec:criticality} are useful \rev{chiefly} insofar as they help allocate finite training computation more efficiently. We now show that non-uniform collocation has a direct importance-sampling justification\rev{: for} a fixed source-target pair, there \rev{exist} oracle time proposals that minimize the variance of the importance-weighted loss or gradient estimator. These oracle proposals also provide reference allocations against which the statistical, geometric, and numerical criticality scores developed in Section~\ref{sec:criticality} can be interpreted.

Fix a source-target pair $\pathx:=(x_0,x_1)$, where $\pathx$ is shorthand for the pair, and write
$
\ell_{\theta,\pathx}(t):=\ell_\theta(t;x_0,x_1)
$
for the per-sample squared velocity residual defined in \eqref{eq:ell_def}. The contribution of this pair to the reference FM objective\rev{, at the current parameters $\theta$,} is
\begin{equation}
    I_{\theta,\pathx}
    :=
    \int_0^1
    \refdens(t)
    \ell_{\theta,\pathx}(t)
    \dd t.
    \label{eq:pair_loss_integral}
\end{equation}
Here $I_{\theta,\pathx}$ is the reference-time average of the FM residual along the fixed path $\pathx$.

If the collocation time is instead drawn from $T\sim q(\cdot\mid\pathx)$, the corresponding importance-weighted estimator is
$
\widehat I_{\theta,\pathx}
=
\refdens(T)\ell_{\theta,\pathx}(T)/q(T\mid\pathx).
$
\rev{This estimator} is unbiased for $I_{\theta,\pathx}$ \rev{provided} $q(t\mid\pathx)>0$ wherever $\refdens(t)\ell_{\theta,\pathx}(t)>0$\rev{, and is} the pairwise version of the importance correction in \eqref{eq:importance_loss}.

\begin{proposition}[Oracle loss-optimal proposal]
\label{prop:loss_optimal_q}
Suppose $I_{\theta,\pathx}>0$. Among proposal densities $q(\cdot\mid\pathx)$ whose support contains the support of $\refdens(t)\ell_{\theta,\pathx}(t)$, the second moment
$
\E_{T\sim q}[\widehat I_{\theta,\pathx}^{\,2}\mid\pathx]
$
and hence the variance of the unbiased estimator $\widehat I_{\theta,\pathx}$ are minimized by
\begin{equation}
    q^\star_{\mathrm{loss}}(t\mid\pathx)
    =
    \frac{
        \refdens(t)\ell_{\theta,\pathx}(t)
    }{
        \int_0^1
        \refdens(s)\ell_{\theta,\pathx}(s)
        \dd s
    }.
    \label{eq:q_loss_optimal}
\end{equation}
\end{proposition}
\noindent\textit{Proof.} See Appendix~\ref{app:proof_loss_optimal_q}.

The oracle proposal $q^\star_{\mathrm{loss}}$ places collocation probability in direct proportion to the contribution of each time point to the pairwise FM loss. Under \eqref{eq:q_loss_optimal}, the importance-weighted estimator is constant wherever the integrand is positive and therefore has zero conditional variance. \rev{This} proposal \rev{cannot be computed} before evaluating the loss, but it provides a principled target: a useful criticality score should identify locations where $\ell_{\theta,\pathx}(t)$ tends to be large. This directly motivates the loss-based criticality score $\crit_{\mathrm{loss}}$ in \eqref{eq:loss_grad_scores}. \rev{Two caveats apply. First, the oracle depends on the current parameters and must be re-targeted as $\theta$ changes. Secondly, $q^\star_{\mathrm{loss}}$ vanishes wherever $\ell_{\theta,\pathx}=0$, and so need not satisfy the support condition \eqref{eq:support_condition}: it estimates the pairwise loss, and its gradient, without bias at the current $\theta$, since $g_{\theta,\pathx}$ defined below vanishes wherever $\ell_{\theta,\pathx}$ does, but a proposal that is to be reused as $\theta$ changes should retain $\eps>0$ in \eqref{eq:q_generic} or in the safe mixture \eqref{eq:mixture_q}.}

For stochastic optimization, accurately estimating the gradient is often more relevant than estimating the scalar loss. Define
$
g_{\theta,\pathx}(t):=\nabla_\theta\ell_{\theta,\pathx}(t),
$
where $g_{\theta,\pathx}(t)$ is the parameter gradient contributed by collocation time $t$ along the fixed pair $\pathx$. Under proposal sampling, the corresponding importance-weighted gradient estimator is
$
\widehat g_{\theta,\pathx}
=
\refdens(T)g_{\theta,\pathx}(T)/q(T\mid\pathx).
$
For a fixed pair $\pathx$, \rev{and provided $q(t\mid\pathx)>0$ wherever $\refdens(t)\|g_{\theta,\pathx}(t)\|_2>0$,} importance correction ensures that its conditional mean is independent of the proposal $q$:
$
\E_{T\sim q}[\widehat g_{\theta,\pathx}\mid\pathx]
=
\int_0^1
\refdens(t)g_{\theta,\pathx}(t)\dd t.
$
Consequently,
$
\tr\Cov_{T\sim q}(\widehat g_{\theta,\pathx}\mid\pathx)
=
\E_{T\sim q}[\|\widehat g_{\theta,\pathx}\|_2^2\mid\pathx]
-
\|\E_{T\sim q}[\widehat g_{\theta,\pathx}\mid\pathx]\|_2^2.
$
Since the second term is independent of $q$, minimizing the conditional second moment $\E_{T\sim q}[\|\widehat g_{\theta,\pathx}\|_2^2\mid\pathx]$ is equivalent to minimizing the total conditional variance of the stochastic gradient arising from collocation-time sampling. \rev{Moreover, by the law of total variance\footnote{\rev{For a random vector $Y$ and a random variable $X$, the law of total variance states that
\[
    \tr\Cov(Y)=\E_X\bigl[\tr\Cov(Y\mid X)\bigr]+\tr\Cov_X\bigl(\E[Y\mid X]\bigr):
\]
the total spread of $Y$ is the average spread within each value of $X$, plus the spread of the conditional means across values of $X$. To see this, write $\mu=\E[Y]$ and $m(X)=\E[Y\mid X]$, so that $Y-\mu=\bigl(Y-m(X)\bigr)+\bigl(m(X)-\mu\bigr)$. Expanding $\tr\Cov(Y)=\E\|Y-\mu\|_2^2$ gives
\[
    \E\|Y-m(X)\|_2^2+\E\|m(X)-\mu\|_2^2+2\,\E\bigl[\bigl(Y-m(X)\bigr)^\top\bigl(m(X)-\mu\bigr)\bigr].
\]
The first term equals $\E_X[\tr\Cov(Y\mid X)]$, by the definition of the conditional covariance. The second equals $\tr\Cov_X(m(X))$, because $\E[m(X)]=\mu$ by the tower property. The cross term vanishes: conditionally on $X$, the factor $m(X)-\mu$ is fixed, while $\E[Y-m(X)\mid X]=0$. Here $Y=\widehat g_{\theta,\pathx}$ and $X=\pathx\sim\pi$: the random time $T\sim q(\cdot\mid\pathx)$ supplies the within-pair variation, and the conditional mean $m(\pathx)=\int_0^1\refdens(t)g_{\theta,\pathx}(t)\,\dd t$ does not depend on $q$.}}, the variance of the gradient estimator over both pairs and times is $\E_\pi[\tr\Cov_{T\sim q}(\widehat g_{\theta,\pathx}\mid\pathx)]$ plus the variance across pairs of $\E_{T\sim q}[\widehat g_{\theta,\pathx}\mid\pathx]$; the second term does not depend on $q$, and since the proposal is chosen separately for each pair, minimizing each conditional second moment also minimizes the overall variance.}

\begin{proposition}[Oracle gradient-optimal proposal]
\label{prop:grad_optimal_q}
Among proposal densities $q(\cdot\mid\pathx)$ whose support contains the support of
$
\refdens(t)\|g_{\theta,\pathx}(t)\|_2,
$
the conditional second moment
\begin{equation}
    \E_{T\sim q}\!\left[
        \left\|
            \widehat g_{\theta,\pathx}
        \right\|_2^2
        \,\middle|\,
        \pathx
    \right]
    \label{eq:gradient_second_moment}
\end{equation}
is minimized by
\begin{equation}
    q^\star_{\mathrm{grad}}(t\mid\pathx)
    =
    \frac{
        \refdens(t)\|g_{\theta,\pathx}(t)\|_2
    }{
        \int_0^1
        \refdens(s)\|g_{\theta,\pathx}(s)\|_2
        \dd s
    },
    \label{eq:q_grad_optimal}
\end{equation}
provided the denominator is nonzero.
\end{proposition}
\noindent\textit{Proof.} See Appendix~\ref{app:proof_grad_optimal_q}.

Proposition~\ref{prop:grad_optimal_q} shows that the variance-efficient allocation for stochastic optimization is proportional to the norm of the local parameter gradient rather than to the loss itself. \rev{Unlike the scalar case, however, the minimum variance is generally nonzero. Under $q^\star_{\mathrm{grad}}$, the weighted gradient has constant norm $\|\widehat g_{\theta,\pathx}\|_2=A_{\theta,\pathx}$, with $A_{\theta,\pathx}$ the normalizing constant in \eqref{eq:q_grad_optimal}, so the minimal total variance is $A_{\theta,\pathx}^2-\bigl\|\int_0^1\refdens(t)g_{\theta,\pathx}(t)\,\dd t\bigr\|_2^2$. By the triangle inequality for integrals, this is non-negative and vanishes only if $g_{\theta,\pathx}(t)$ keeps a fixed direction wherever it is nonzero: a scalar proposal can equalize the magnitude of the weighted gradient, but cannot compensate for changes in its direction over time.} This motivates the gradient-based criticality score $\crit_{\mathrm{grad}}$ in \eqref{eq:loss_grad_scores}.

The oracle results above do not restrict adaptive collocation to the loss- and gradient-based scores. Rather, they provide ideal allocations against which any proposal induced by a criticality score can be compared. This relationship can be made explicit.

\begin{proposition}[Variance under a general adaptive proposal]
\label{prop:proxy_variance}
For a fixed pair $\pathx$ with $I_{\theta,\pathx}>0$ where $I_{\theta,\pathx}$ is the reference FM objective as defined in \eqref{eq:pair_loss_integral}, let $q^\star_{\mathrm{loss}}(\cdot\mid\pathx)$ be the oracle proposal in \eqref{eq:q_loss_optimal}. For any admissible proposal $q(\cdot\mid\pathx)$\rev{, that is, one whose support contains that of $\refdens(t)\ell_{\theta,\pathx}(t)$},
\begin{equation}
    \Var_{T\sim q}\!\left(
        \widehat I_{\theta,\pathx}
        \,\middle|\,
        \pathx
    \right)
    =
    I_{\theta,\pathx}^2
    \chi^2\!\left(
        q^\star_{\mathrm{loss}}(\cdot\mid\pathx)
        \,\middle\|\,
        q(\cdot\mid\pathx)
    \right),
    \label{eq:variance_chi2}
\end{equation}
where
$
\chi^2(p\|q)
:=
\int_0^1 (p(t)-q(t))^2/q(t)\,\dd t
$
is the chi-squared divergence\rev{, with the integral taken over the support of $q$}. Consequently, $q$ has lower conditional loss-estimation variance than the reference density $\refdens$ \rev{if and only if}
\begin{equation}
    \chi^2\!\left(
        q^\star_{\mathrm{loss}}
        \,\middle\|\,
        q
    \right)
    <
    \chi^2\!\left(
        q^\star_{\mathrm{loss}}
        \,\middle\|\,
        \refdens
    \right),
    \label{eq:variance_improvement_condition}
\end{equation}
with the dependence on $\pathx$ suppressed for readability.
\end{proposition}
\noindent\textit{Proof.} See Appendix~\ref{app:proof_proxy_variance}.

Proposition~\ref{prop:proxy_variance} \rev{thus gives} a precise interpretation \rev{of what a} practical criticality score \rev{must achieve: it} need not reproduce the oracle loss itself\rev{; it suffices} for the induced proposal to move the sampling distribution closer to $q^\star_{\mathrm{loss}}$\rev{, in the $\chi^2$ sense,} than the reference schedule does. Thus statistical or geometric quantities can reduce loss-estimation variance when they are informative about where the FM residual tends to be large.

An analogous characterization holds for stochastic-gradient estimation. Define
\begin{equation}
    A_{\theta,\pathx}
    :=
    \int_0^1
    \refdens(t)
    \|g_{\theta,\pathx}(t)\|_2
    \dd t,
    \label{eq:gradient_norm_integral}
\end{equation}
where $A_{\theta,\pathx}$ is the reference-time integral of the local gradient norm. For any admissible proposal $q$\rev{, and provided $A_{\theta,\pathx}>0$},
\begin{equation}
    \E_{T\sim q}\!\left[
        \|\widehat g_{\theta,\pathx}\|_2^2
        \,\middle|\,
        \pathx
    \right]
    =
    A_{\theta,\pathx}^2
    \left[
        1
        +
        \chi^2\!\left(
            q^\star_{\mathrm{grad}}(\cdot\mid\pathx)
            \,\middle\|\,
            q(\cdot\mid\pathx)
        \right)
    \right].
    \label{eq:gradient_chi2}
\end{equation}
A derivation is given in Appendix~\ref{app:derivation_gradient_chi2}.
Hence proposals that better approximate $q^\star_{\mathrm{grad}}$ \rev{in the $\chi^2$ sense} have smaller gradient second moment and, equivalently, smaller total gradient-estimation variance.

\rev{\begin{remark}[From gradient variance to training cost]
\label{rem:sgd_cost}
Since importance correction leaves the objective unchanged, the benefit of a better proposal is one of efficiency. For stochastic gradient descent on $\mathcal L_{\mathrm{FM}}$ with minibatches of $B$ importance-weighted per-sample gradients, Proposition~\ref{prop:sgd_cost} in Appendix~\ref{app:sgd_cost} shows that, under standard smoothness assumptions, the number of iterations sufficient to reach an $\epsilon$-stationary point is of order $\Lambda D_0/\epsilon+\Lambda D_0\,\sigma^2/(B\epsilon^2)$, where $\Lambda$ is the smoothness constant, $D_0$ the initial optimality gap, and $\sigma^2$ a bound on the total variance of a single weighted per-sample gradient. In the noise-dominated regime, where the second term dominates, the cost is therefore proportional to $\sigma^2$. This variance consists of an across-pair part, which no proposal can reduce, and a within-pair part, which decreases as the proposal approaches $q^\star_{\mathrm{grad}}$ in the $\chi^2$ sense. Consequently, the attainable saving is limited by the share of the within-pair part; if constructing the proposal raises the cost of an iteration by a factor $1+c_q$, adaptive collocation pays off in this regime only if $(1+c_q)\,\sigma^2(q)<\sigma^2(\refdens)$; and the bound concerns stationarity of the training objective rather than sample quality (Section~\ref{sec:limitations}).
\end{remark}}

The statistical, geometric, and numerical scores from Section~\ref{sec:criticality} can therefore be viewed as practical proxies for the unavailable oracle allocations. The dispersion score $\crit_{\mathrm{var}}$ \eqref{eq:c_var} identifies regions in which conditional velocity targets are statistically difficult to estimate; $\crit_{\mathrm{acc}}$ \eqref{eq:c_acc} and $\crit_{\mathrm{curv}}$ \eqref{eq:c_curv} identify regions where the learned marginal dynamics change rapidly; $\crit_{\mathrm{sens}}$ \eqref{eq:c_sens} identifies locally sensitive regions; and $\crit_{\mathrm{LTE}}$ \eqref{eq:c_lte} identifies regions that are difficult for the numerical solver to resolve. \rev{The dispersion score is a particularly natural proxy: by the argument of Theorem~\ref{thm:risk_decomp}, the expected residual at $(z,t)$ equals $\|v_\theta(z,t)-\vstar(z,t)\|_2^2+\tr\SigU(z,t)$, so $\crit_{\mathrm{var}}$ approximates the conditional mean of $\crit_{\mathrm{loss}}$ \eqref{eq:loss_grad_scores} wherever the model error is small relative to the irreducible dispersion. This mean is taken over all pairs passing through $(z,t)$: for an individual pair, the residual is smaller or larger according to how close its own velocity lies to $\vstar(z,t)$, so $\crit_{\mathrm{var}}$ \eqref{eq:c_var} approximates the oracle only on average over pairs.} None of these scores is guaranteed by itself to \rev{reduce} Monte Carlo variance. Rather, when the proposal induced by such a score correlates with the local loss or gradient magnitude \rev{strongly enough to move} $q_\phi$ closer to the relevant oracle proposal \rev{in the $\chi^2$ sense}, adaptive collocation can reduce estimator variance relative to the reference schedule.

\rev{Variance reduction is, however,} not the only role of the non-oracle criticality scores. For example, $\crit_{\mathrm{LTE}}$ \eqref{eq:c_lte} directly targets inference-time numerical integration difficulty, while $\crit_{\mathrm{curv}}$ \eqref{eq:c_curv} and $\crit_{\mathrm{sens}}$ \eqref{eq:c_sens} target geometric resolution of the learned velocity field. Their value may therefore extend beyond their ability to approximate $q^\star_{\mathrm{loss}}$ or $q^\star_{\mathrm{grad}}$.

Overall, the proposed mechanism follows this chain:
\begin{equation*}
    \begin{gathered}
    \text{transport statistics, geometry, or numerical difficulty}
    \;\rightarrow\;
    \text{criticality score } \crit
    \\
    \rightarrow\;
    q_\phi(t\mid x_0,x_1)
    \;\rightarrow\;
    \text{importance-corrected FM estimation}.
    \end{gathered}
\end{equation*}
The selected and estimated score determines the adaptive proposal through \eqref{eq:q_generic}, which in turn determines the importance weight $w(t,x_0,x_1)$ in \eqref{eq:importance_weight_intro}. When the resulting proposal better approximates the relevant oracle allocation, estimator variance can decrease, while the importance-corrected objective in \eqref{eq:importance_loss} \rev{continues to target} the same reference FM objective \rev{$\mathcal{L}_{\mathrm{FM}}(\theta)$ in \eqref{eq:fm_objective_intro}, by Theorem~\ref{thm:importance}}.
The safe mixture proposal in \eqref{eq:mixture_q} additionally \rev{guarantees} full reference support and \rev{bounded} importance weights.
\rev{In the present notation, since $q_{\eta,\phi}\geq(1-\eta)\refdens$, any oracle density $q^\star$ satisfies $1+\chi^2(q^\star\|q_{\eta,\phi})=\int_0^1 q^{\star2}/q_{\eta,\phi}\,\dd t\leq(1-\eta)^{-1}\bigl[1+\chi^2(q^\star\|\refdens)\bigr]$, so that, by \eqref{eq:variance_chi2} and \eqref{eq:gradient_chi2}, mixing can inflate the second moment of either estimator by at most the factor $1/(1-\eta)$ relative to reference sampling, in agreement with Proposition~\ref{prop:bounded_weights}(iii); a derivation, which also extends this bound to the gradient estimator, is given in Appendix~\ref{app:mixture_chi2}}.

\section{Adaptive Quadrature: A Deterministic Analogue}
\label{sec:quadrature}

The previous section \rev{treated} adaptive collocation as an \textit{importance-sampling} problem\rev{; the} same computational principle \rev{also} admits a deterministic interpretation. For the fixed source-target pair $\pathx=(x_0,x_1)$, the pairwise reference loss $I_{\theta,\pathx}$ in \eqref{eq:pair_loss_integral} is a one-dimensional integral over time. Rather than drawing a stochastic collocation time $T$, we may approximate this integral using pair-specific quadrature nodes:
\begin{equation}
    I_{\theta,\pathx}
    \approx
    \sum_{j=1}^{M_\pathx}
    \omega^{\mathrm Q}_{\pathx,j}
    \refdens(t_{\pathx,j})
    \ell_{\theta,\pathx}(t_{\pathx,j}),
    \label{eq:adaptive_quad}
\end{equation}
where $M_\pathx$ is the number of quadrature nodes allocated to the pair $\pathx=(x_0,x_1)$, $t_{\pathx,j}\in[0,1]$ is the $j$th node, and $\omega^{\mathrm Q}_{\pathx,j}$ is its quadrature weight. The superscript $\mathrm Q$ distinguishes these deterministic quadrature weights from the importance weight $w(t,x_0,x_1)$ in \eqref{eq:importance_weight_intro} and \eqref{eq:importance_corrected_intro}.

Equation~\eqref{eq:adaptive_quad} gives a deterministic analogue of adaptive stochastic collocation. Both approaches allocate more evaluations to regions that are difficult to resolve while targeting the same pairwise reference integral $I_{\theta,\pathx}=\int_0^1\refdens(t)\,\ell_{\theta,\pathx}(t)\,\dd t$ in \eqref{eq:pair_loss_integral}. \rev{They differ in that importance sampling estimates the integral $I_{\theta,\pathx}$ \textit{without bias}, through the weight $w$, whereas quadrature approximates it \textit{deterministically}, up to a numerical integration error. The two also respond to different features of the integrand $f_{\theta,\pathx}:=\refdens\,\ell_{\theta,\pathx}$. By Proposition~\ref{prop:loss_optimal_q}, the variance-optimal proposal places samples in proportion to the \emph{size} of $f_{\theta,\pathx}$, whereas the error of a quadrature rule is governed by its \emph{lack of smoothness}:
for the trapezoidal rule, for example, the error on a subinterval of length $\Delta$ is $-\tfrac{1}{12}\Delta^3 f_{\theta,\pathx}''(\tau)$ for some $\tau$ in that subinterval\footnote{\rev{This is the classical error formula for the trapezoidal rule \citep{davis1984methods,suli2003introduction}. Let $[a,b]$ be the subinterval, $\Delta=b-a$, and assume $f:=f_{\theta,\pathx}$ is twice continuously differentiable on $[a,b]$, which holds when $\refdens$, $v_\theta$, and $\gamma$ are sufficiently smooth in $t$. The trapezoidal rule $\tfrac{\Delta}{2}\bigl(f(a)+f(b)\bigr)$ is the exact integral of the linear interpolant $p$ of $f$ at $a$ and $b$. By the error formula for polynomial interpolation, for each $t\in[a,b]$ there is $\bar t\in(a,b)$, depending on $t$, with
\[
    f(t)-p(t)=\tfrac12 f''(\bar t)\,(t-a)(t-b).
\]
The factor $(t-a)(t-b)$ is nonpositive throughout $[a,b]$, and $t\mapsto f''(\bar t)=2\bigl(f(t)-p(t)\bigr)/\bigl((t-a)(t-b)\bigr)$ is continuous on $(a,b)$ and bounded by $\max_{[a,b]}|f''|$, so the mean-value theorem for integrals with a weight of constant sign gives some $\tau\in[a,b]$ with
\[
    \int_a^b f(t)\,\dd t-\frac{\Delta}{2}\bigl(f(a)+f(b)\bigr)
    =
    \frac{f''(\tau)}{2}\int_a^b(t-a)(t-b)\,\dd t
    =
    \frac{f''(\tau)}{2}\Bigl(-\frac{\Delta^3}{6}\Bigr)
    =
    -\frac{\Delta^3}{12}f''(\tau),
\]
where the error is defined as the exact integral minus the rule. The error is therefore controlled by the curvature of $f$ in $t$ and vanishes for linear $f$, however large $f$ itself may be. Summing over the subintervals of a composite rule gives a total error bounded by $\tfrac{1}{12}\sum_j\Delta_j^3\max_{I_j}|f''|$, which is reduced most efficiently by refining where $|f''|$ is large; higher-order rules such as Simpson's behave analogously, with higher derivatives and powers of $\Delta$.}}.
A region in which the residual is large but nearly constant in $t$ therefore attracts many stochastic samples but few quadrature nodes, while a region in which the residual is small but varies rapidly does the reverse.} This \rev{establishes} a direct connection between \revg{adaptive collocation in} FM training, adaptive numerical integration \citep{piessens1983quadpack}, and adaptive mesh refinement \citep{berger1984adaptive}.

\paragraph{Adaptive quadrature.}
Starting from a coarse temporal mesh, one may estimate the local quadrature error and introduce additional nodes in intervals that are insufficiently resolved. The node set $\{t_{\pathx,j}\}_{j=1}^{M_\pathx}$ and corresponding weights $\{\omega^{\mathrm Q}_{\pathx,j}\}_{j=1}^{M_\pathx}$ are chosen so that \eqref{eq:adaptive_quad} approximates the original integral $I_{\theta,\pathx}$ as accurately as \rev{the evaluation budget allows}. \rev{Writing $Q_{\theta,\pathx}$ for the right-hand side of \eqref{eq:adaptive_quad}, training then minimizes $\E_{\pathx\sim\pi}[Q_{\theta,\pathx}]$, which differs from the reference objective \eqref{eq:fm_objective_intro} by the average quadrature error and therefore coincides with it only up to that error, which vanishes as the mesh is refined. Unlike the importance-corrected estimator, the resulting stochastic gradients are biased for any finite mesh, although the bias can be made small. As with the proposal $q_\phi$, nodes and weights constructed from the velocity model $v_\theta$ at its current parameters $\theta$, for example through criticality scores or error indicators evaluated with $v_\theta$, are held fixed during the parameter update, that is, gradients with respect to $\theta$ are not propagated through them, so that the gradient of $Q_{\theta,\pathx}$ is the same quadrature rule applied to $g_{\theta,\pathx}=\nabla_\theta\ell_{\theta,\pathx}$. One further caution applies: if similar nodes recur across pairs and iterations, $v_\theta$ is trained only at those times and may be inaccurate between them, an error that the deterministic rule itself cannot detect. Randomized variants avoid this while retaining the adaptive mesh. In stratified sampling, for example, \rev{at least} one time is drawn within each subinterval of the mesh, either from the reference density restricted to that subinterval, with its residual weighted by the subinterval's reference mass, or uniformly, with its residual weighted by the subinterval length times $\refdens$ at the drawn time; either choice gives an unbiased estimate of $I_{\theta,\pathx}$ (Appendix~\ref{app:amr}). Choosing the number of draws per subinterval in the spirit of the Neyman allocation of Proposition~\ref{prop:allocation} places this construction between the stochastic and deterministic views.}

The criticality scores in Section~\ref{sec:criticality} can also guide this refinement. For example, intervals containing large directional dispersion $\crit_{\mathrm{var}}$, material acceleration $\crit_{\mathrm{acc}}$, curvature $\crit_{\mathrm{curv}}$, sensitivity $\crit_{\mathrm{sens}}$, or local truncation error $\crit_{\mathrm{LTE}}$ may be selected for additional probing. \rev{Because these scores measure transport difficulty rather than the roughness of the integrand, such refinement need not reduce the quadrature error most efficiently; rather, it concentrates evaluations where the learned field matters most.} However, \rev{if the aim is to approximate the same FM objective, the quadrature weights must still account for the reference measure $\refdens(t)\dd t$: in \eqref{eq:adaptive_quad}, $\refdens$ enters through the integrand, and the weights $\omega^{\mathrm Q}_{\pathx,j}$ must be those of a valid rule on the refined, non-uniform mesh, for example, for the composite trapezoidal rule, half the total length of the subintervals adjacent to each node}. Simply placing more nodes in critical regions and averaging their losses uniformly would generally change the effective objective.

\paragraph{Adaptive objective weighting.}
This distinction separates adaptive quadrature from \rev{a deliberate change of} the learning objective. For example, one could replace the reference density $\refdens(t)$ by a pair-dependent density $\widetilde r(t\mid x_0,x_1)$ and optimize
\begin{equation}
    \widetilde{\mathcal L}(\theta)
    =
    \E_{(X_0,X_1)\sim\pi}
    \left[
        \int_0^1
        \widetilde r(t\mid X_0,X_1)
        \ell_\theta(t;X_0,X_1)
        \dd t
    \right],
    \label{eq:adaptive_reweighted_objective}
\end{equation}
where $\widetilde r(t\mid x_0,x_1)\geq0$ integrates to one over $[0,1]$. Unless $\widetilde r=\refdens$, \eqref{eq:adaptive_reweighted_objective} defines a \textit{different} population objective that intentionally gives greater importance to selected temporal regions. \rev{If $\widetilde r$ depends on $t$ only, the population minimizer nevertheless remains $\vstar$, and only the trade-off between errors at different times under finite model capacity is affected; a pair-dependent $\widetilde r$, by contrast, generally changes the minimizer itself (Proposition~\ref{prop:weighted_minimizer}).} Such reweighting may itself be useful, but it should be distinguished from both importance-corrected stochastic collocation in \eqref{eq:importance_loss} and adaptive quadrature in \eqref{eq:adaptive_quad}, which aim to redistribute computation while retaining the reference FM objective.
\rev{In particular, choosing $\widetilde r=q_\phi$, that is, omitting the importance correction, generally biases the learned velocity field when the proposal depends on the source-target pair; see Appendix~\ref{app:why_ic}.}

\paragraph{Candidate quadrature rules.}
Several classical quadrature schemes provide natural implementations of this deterministic view, including \rev{Gauss--Legendre} quadrature, \rev{Gauss--Kronrod} refinement, \rev{Clenshaw--Curtis} quadrature, adaptive Simpson rules, and embedded error-estimation schemes. A generic procedure begins with a coarse set of temporal nodes, estimates the contribution of each interval to the integration error, and recursively refines intervals whose error exceeds a prescribed tolerance. In our setting, numerical error indicators may additionally be combined with the criticality signals in Section~\ref{sec:criticality}, yielding a pair-specific temporal mesh that concentrates deterministic evaluations where the learned transport is statistically, geometrically, or numerically difficult. A simple criticality-guided midpoint-refinement procedure is given in Appendix~\ref{app:amr}.

\section{\texorpdfstring{\revg{A Practical Adaptive-Collocation Training Loop}}{A Practical Adaptive-Collocation Training Loop}}
\label{sec:algorithm}

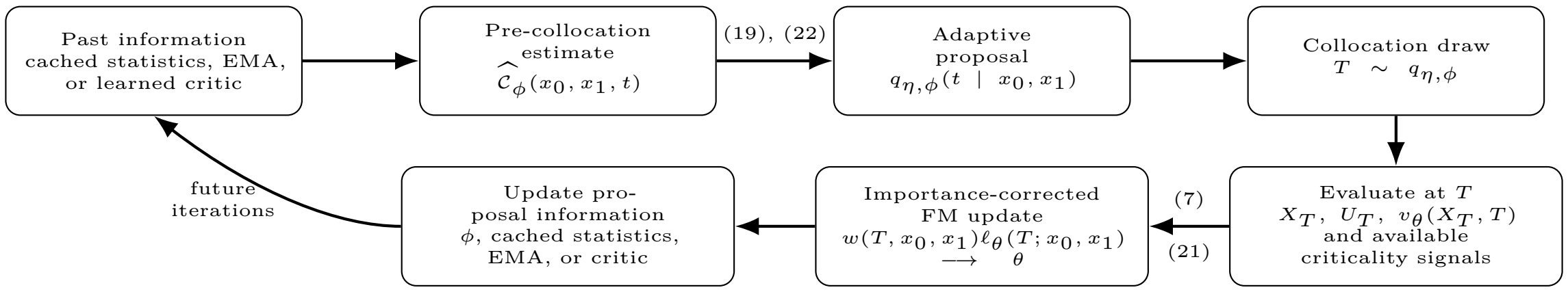
\begin{figure*}[t]
\centering
\begin{tikzpicture}[
    >=Latex,
    font=\tiny,
    box/.style={
        draw,
        rounded corners,
        align=center,
        inner sep=3pt,
        minimum height=1.05cm,
        text width=2.65cm
    },
    widebox/.style={
        draw,
        rounded corners,
        align=center,
        inner sep=3pt,
        minimum height=1.15cm,
        text width=3.00cm
    }
]

\node[box] (history) at (0,0)
{
Past information\\
cached statistics, EMA,\\
or learned critic
};

\node[box] (criticality) at (4.0,0)
{
Pre-collocation\\
estimate\\
$\widehat{\crit}_\phi(x_0,x_1,t)$
};

\node[box] (proposal) at (8.0,0)
{
Adaptive\\
proposal\\
$q_{\eta,\phi}(t\mid x_0,x_1)$
};

\node[box] (sample) at (12.0,0)
{
Collocation draw\\
$T\sim q_{\eta,\phi}$
};

\node[widebox] (critupdate) at (4.0,-1.6)
{
Update proposal information\\
$\phi$, cached statistics,\\
EMA, or critic
};

\node[widebox] (modelupdate) at (8.0,-1.6)
{
Importance-corrected\\
FM update\\
$w(T,x_0,x_1)\ell_\theta(T;x_0,x_1)$\\
$\longrightarrow\ \theta$
};

\node[widebox] (evaluate) at (12.0,-1.6)
{
Evaluate at $T$\\
$X_T,\ U_T,\ v_\theta(X_T,T)$\\
and available\\
criticality signals
};

\draw[->, thick]
    (history.east) -- (criticality.west);

\draw[->, thick]
    (criticality.east) --
    node[above, yshift=1pt]
    {\eqref{eq:q_generic}, \eqref{eq:mixture_q}}
    (proposal.west);

\draw[->, thick]
    (proposal.east) -- (sample.west);

\draw[->, thick]
    (sample.south) -- (evaluate.north);

\draw[->, thick]
    (evaluate.west) --
    node[above, yshift=1pt]
    {\eqref{eq:importance_weight_intro}}
    node[below, yshift=-1pt]
    {\eqref{eq:importance_loss}}
    (modelupdate.east);

\draw[->, thick]
    (modelupdate.west) -- (critupdate.east);

\draw[->, thick]
    (critupdate.west)
    .. controls (1.8,-1.6) and (1.0,-1.3) ..
    node[left,pos=0.52,align=center]
    {future\\iterations}
    (history.south);

\end{tikzpicture}

\caption{
Online feedback loop for \revg{adaptive-collocation} FM training.
Information accumulated from previous iterations produces the
pre-collocation criticality estimate $\widehat{\crit}_\phi$, which
determines the pair-conditioned proposal $q_{\eta,\phi}$ and hence
the sampled time $T$. Evaluating the model at $T$ produces the
importance-corrected FM update for $\theta$ and new statistical,
geometric, numerical, loss, or gradient information that can update
the proposal state for subsequent iterations.
}
\label{fig:adaptive_training_loop}
\end{figure*}

The preceding sections \rev{described} how pair-conditioned collocation can be constructed from local criticality, why importance correction preserves the reference FM objective, and when adaptive sampling can reduce estimation variance. We now translate these ingredients into a practical online training procedure. The key observation is that the proposal does not require an exact global map of transport difficulty. For each sampled source-target pair, it \rev{suffices} to maintain or obtain a coarse estimate of how criticality varies along the corresponding path, use this estimate to construct a pair-conditioned proposal, and then evaluate the FM objective at times drawn from that proposal. \rev{The resulting practical, importance-corrected adaptive-collocation algorithm is presented in Algorithm~\ref{alg:gacfm}, and the associated online feedback loop is illustrated in Figure~\ref{fig:adaptive_training_loop}.}

\begin{algorithm}[t]
\caption{Importance-corrected \revg{adaptive collocation for} flow matching}
\label{alg:gacfm}
\begin{algorithmic}[1]
\Require Coupling $\pi$, path $\gamma$, reference density $\refdens$, velocity model $v_\theta$, criticality estimator $\widehat\crit_\phi$, \rev{stabilizer $\eps>0$, exponent $\alpha\geq0$,} mixture strength $0\leq\eta<1$
\State Initialize $\theta$ and the proposal statistics or critic so that $q_{\eta,\phi}\approx\refdens$
\For{each training iteration}
    \State Draw a minibatch of source-target pairs \rev{$\{(x_0^{(b)},x_1^{(b)})\}_{b=1}^B\sim\pi$}
    \For{\rev{each pair $(x_0,x_1)$ in the minibatch}}
        \State Query or estimate $\widehat\crit_\phi(x_0,x_1,t)$ on a coarse candidate set of times
        \State \rev{Extend these values to all $t\in[0,1]$, for example piecewise constantly between candidate times, and} form the adaptive component
        $
        \widetilde q_\phi(t\mid x_0,x_1)
        \propto
        \refdens(t)
        [\eps+\widehat\crit_\phi(x_0,x_1,t)]^\alpha
        $\rev{, normalized over $[0,1]$}
        \State Form the safe proposal
        $
        q_{\eta,\phi}(t\mid x_0,x_1)
        =
        (1-\eta)\refdens(t)
        +
        \eta\widetilde q_\phi(t\mid x_0,x_1)
        $
        \State Draw $T\sim q_{\eta,\phi}(\cdot\mid x_0,x_1)$
        \State Compute $X_T=\gamma(T;x_0,x_1)$ and $U_T=\rev{\partial_t\gamma(t;x_0,x_1)|_{t=T}}$
        \State Compute
        $
        w(T,x_0,x_1)
        =
        \refdens(T)/q_{\eta,\phi}(T\mid x_0,x_1)
        $
        \rev{from the full mixture density, even if $T$ was drawn by first choosing a component}
    \EndFor
    \State Update $\theta$ using \rev{the minibatch average $B^{-1}\sum_{b=1}^B w(T^{(b)},x_0^{(b)},x_1^{(b)})\,\ell_\theta(T^{(b)};x_0^{(b)},x_1^{(b)})$}
    without differentiating through $q_{\eta,\phi}$ or $w$
    \State Update $\phi$ or the stored local statistics using the newly observed criticality information
\EndFor
\end{algorithmic}
\end{algorithm}

The proposal used at the current iteration is constructed from information available \emph{before} the final collocation time $T$ is selected, such as cached statistics, exponential moving averages (EMA), a learned critic, or inexpensive candidate probes. \footnote{\rev{As a concrete example, take $\refdens$ uniform and partition $[0,1]$ into $J$ equal bins with midpoints $t_1,\ldots,t_J$, for instance $J=16$. A small network $c_\psi(z,t)$, much cheaper than $v_\theta$, is trained to predict the residual $\ell_\theta$ at a space-time point, as in the model-based alternative of Section~\ref{sec:criticality}. For each pair $(x_0,x_1)$ in the minibatch, the critic, with its current parameters $\psi$, is evaluated at the $J$ points $(\gamma(t_j;x_0,x_1),t_j)$, giving $c_j\geq0$ at the cost of $J$ cheap forward passes and no evaluation of $v_\theta$. Treating each $c_j$ as constant on its bin gives the piecewise-constant adaptive density
\[
    \widetilde q_\phi(t\mid x_0,x_1)
    =
    \frac{J\,(\eps+c_{j(t)})^\alpha}{\sum_{i=1}^J(\eps+c_i)^\alpha},
\]
where $j(t)$ is the bin containing $t$. A time is drawn by selecting bin $j$ with probability $(1-\eta)/J+\eta\,(\eps+c_j)^\alpha/\sum_{i=1}^J(\eps+c_i)^\alpha$ and a uniform point within it; since both mixture components are constant on each bin, this samples exactly from $q_{\eta,\phi}$ with $\refdens\equiv1$, and the weight is $w=1/q_{\eta,\phi}(T\mid x_0,x_1)$. After $v_\theta$ is evaluated at $T$, the observed triple $(X_T,T,\ell_\theta(T;x_0,x_1))$ is used for one regression step on $\psi$. Because $c_\psi$ takes the location $\gamma(t;x_0,x_1)$ as input, different pairs receive different proposals. By contrast, an EMA of residuals kept separately for each time bin, without dependence on location, would yield the same proposal for every pair: an adaptive but global schedule, which is not pair-conditioned and needs no importance correction to preserve the population minimizer (Appendix~\ref{app:why_ic}).}}
Once $T$ has been drawn and the model evaluated, additional information becomes available, including the realized residual $\ell_\theta(T;x_0,x_1)$, its parameter gradient\rev{,} if computed\rev{,} and geometric or numerical quantities evaluated at the selected location\rev{; these observations update both the velocity model and the criticality estimator used by future proposals.} \rev{Three details matter for correctness. First, the candidate values of $\widehat\crit_\phi$ define the proposal only at the candidate times and, as in Section~\ref{sec:criticality}, must be extended to a density on the whole of $[0,1]$. For a piecewise-constant extension whose $j$th piece has reference mass $R_j$, the normalizing constant of $\widetilde q_\phi$ is the finite sum $\sum_j[\eps+\widehat\crit_j]^\alpha R_j$, and $T$ is drawn by selecting a piece with probability proportional to its term and then sampling from $\refdens$ restricted to it. Secondly, the weight must be computed from the full mixture density $q_{\eta,\phi}(T\mid x_0,x_1)$ even when $T$ is drawn by first choosing a mixture component; using the density of the chosen component alone would bias the estimator. Thirdly, the minibatch loss is the plain average of the weighted residuals; normalizing by the sum of the weights instead, as in self-normalized importance sampling, would introduce a bias of order $1/B$.}

Figure~\ref{fig:adaptive_training_loop} makes explicit that training consists of two coupled feedback processes. The first learns the velocity field $v_\theta$ from importance-corrected FM evaluations\rev{; the} second learns \rev{where} those evaluations should be placed. \rev{The proposal $q_{\eta,\phi}$ decides where computation is spent, while the importance weight $w(T,x_0,x_1)$ keeps every model update targeted at the reference FM objective in \eqref{eq:importance_loss}.}

This feedback structure also allows the proposal to evolve more slowly than the velocity model. \rev{Indeed}, recomputing a detailed criticality map after every parameter update could \rev{negate} much of the computational benefit of adaptive sampling. \rev{Instead, the sources of information listed above can be accumulated and refreshed periodically, so that the proposal lags behind $v_\theta$ while still following the broader evolution of the learned transport geometry, and} proposal construction \rev{becomes} a relatively inexpensive auxiliary process rather than a second optimization problem of comparable cost. \rev{Because the importance weight is always computed with the proposal actually used for sampling, and that proposal is fixed before $T$ is drawn, such lag does not compromise unbiasedness: conditionally on the past, each weighted gradient remains an unbiased estimate of the gradient of the reference objective at the current $\theta$. The information gathered for future proposals is, however, collected under $q_{\eta,\phi}$ rather than $\refdens$. Averages of observed criticality within a coarse time bin are therefore tilted towards the times that the proposal favours, and regions that the proposal rarely visits are refreshed rarely, so that an underestimated region may remain underestimated. Weighting the stored observations by $w$ corrects the first effect, asymptotically, and the reference component $(1-\eta)\refdens$ of the safe mixture limits the second, since every region retains a sampling probability of at least $1-\eta$ times its reference mass. Like a stale proposal, errors of this kind affect only the efficiency of the allocation, not the objective being optimized.}

The same online viewpoint \rev{also removes the need} to commit to a single notion of local difficulty. \rev{When several of the complementary signals of Section~\ref{sec:criticality} can be estimated before the final collocation time is selected, they may be combined.} Let
$
\widetilde\crit_{\mathrm{var}},
\widetilde\crit_{\mathrm{acc}},
\widetilde\crit_{\mathrm{curv}},
\widetilde\crit_{\mathrm{sens}},
$
and
$
\widetilde\crit_{\mathrm{LTE}}
$
denote normalized versions of the corresponding criticality signals. A basic composite score is
\begin{equation}
    \crit_{\mathrm{base}}
    =
    \lambda_{\mathrm{var}}\widetilde\crit_{\mathrm{var}}
    +
    \lambda_{\mathrm{acc}}\widetilde\crit_{\mathrm{acc}}
    +
    \lambda_{\mathrm{curv}}\widetilde\crit_{\mathrm{curv}}
    +
    \lambda_{\mathrm{sens}}\widetilde\crit_{\mathrm{sens}}
    +
    \lambda_{\mathrm{LTE}}\widetilde\crit_{\mathrm{LTE}},
    \label{eq:combined_criticality}
\end{equation}
where $\lambda_k\geq0$ controls the contribution of the $k$th signal.
The tildes indicate that the components should first be placed on comparable numerical scales\rev{, using a normalization that preserves non-negativity (for example, division by a running mean or maximum rather than standardization)}, since quantities such as $\tr\SigU$, $\|a_\theta\|_2$, Jacobian norms, and solver error generally have different units and magnitudes. \rev{The normalization also fixes the meaning of $\eps$ in \eqref{eq:q_generic}: since $(\eps+c\,\crit)^\alpha=c^\alpha(\eps/c+\crit)^\alpha$ and the factor $c^\alpha$ cancels upon normalization, rescaling the score by $c>0$ is equivalent to replacing $\eps$ by $\eps/c$. The stabilizing constant should therefore be chosen relative to the normalized scale, and the normalizing constants should be computed from information available before $T$ is drawn, such as past observations or the current candidate probes. The components themselves need not be computed exactly; each may be estimated in any of the ways described above.}

\rev{The loss- and gradient-based scores are, in general, known exactly only after the model has been evaluated at a candidate time (Section~\ref{sec:criticality}). Their pre-collocation estimates $\widehat\crit_{\mathrm{loss}}$ and $\widehat\crit_{\mathrm{grad}}$, obtained from earlier evaluations through the feedback path in Figure~\ref{fig:adaptive_training_loop}, can be placed on scales compatible with the components of $\crit_{\mathrm{base}}$ and added to give the augmented score}
\begin{equation}
    \crit
    =
    \crit_{\mathrm{base}}
    +
    \lambda_{\mathrm{loss}}\widehat\crit_{\mathrm{loss}}
    +
    \lambda_{\mathrm{grad}}\widehat\crit_{\mathrm{grad}}.
    \label{eq:augmented_criticality}
\end{equation}
\rev{Alternatively, exact} values of $\crit_{\mathrm{loss}}$ and $\crit_{\mathrm{grad}}$ can be obtained before the final draw by explicitly evaluating a small candidate set, at the cost of additional forward or backward computations\rev{, and extended to $[0,1]$ as described above. Inserted into \eqref{eq:q_generic}, the composite scores \eqref{eq:combined_criticality} and \eqref{eq:augmented_criticality} provide a single interface through which statistical, geometric, numerical, and optimization-aware information determine the temporal allocation; setting all but one weight to zero recovers a single-score proposal.}

\section{\texorpdfstring{\rev{Related Work}}{Related Work}}
\label{sec:related}

\paragraph{Flow matching, rectified flow, and transport design.}
Flow matching (FM) trains continuous-time generative models by regressing a velocity field \rev{onto} conditional vector fields defined along prescribed probability paths \citep{lipman2023flowmatching}. Rectified flow emphasizes straight source-target interpolations and repeated rectification to obtain transport trajectories that are easier to integrate \citep{liu2023rectified}, while optimal-transport conditional flow matching modifies the source-target coupling to simplify the induced transport \citep{tong2023otcfm}. These approaches primarily act on the coupling $\pi$ or path $\gamma$ in \eqref{eq:three_designs}. Our focus is complementary: for a chosen coupling and path family, we adapt the distribution $q_\phi(t\mid x_0,x_1)$ of training evaluations along each path.

\paragraph{General and geometry-aware probability paths.}
Stochastic interpolants \rev{accommodate} broad \rev{classes of} deterministic and stochastic bridges between source and target distributions \citep{albergo2023stochastic}, while Riemannian flow matching extends path construction to non-Euclidean geometries and manifolds with boundaries \citep{chen2024geometry}. These developments demonstrate that FM need not rely on straight Euclidean interpolation. Our adaptive-collocation framework is compatible with such path families but addresses a separate design question: once $\gamma$ is specified, where along that path should the FM objective be evaluated most carefully? We discuss constrained and geometry-aware paths as extensions in Section~\ref{sec:discussion}.

\paragraph{Non-uniform and adaptive time sampling.}
Several recent works have recognized that different time regions need not receive equal computational attention. Improved rectified flow uses a global U-shaped timestep distribution \citep{lee2024improvingrf}, while curriculum sampling \rev{evolves} a global timestep schedule over the course of training \citep{sun2026curriculum}. Curvature-adaptive consistency FM uses learned adaptive allocation in a consistency-distillation setting \citep{tian2026cacfm}, and CAT-Flow uses curvature information to adapt ODE integration at inference \citep{li2026catflow}. \rev{By} contrast, our central object is a \emph{pair-conditioned} proposal $q_\phi(t\mid x_0,x_1)$ driven by the local statistical, geometric, or numerical difficulty of an individual transport path during ordinary FM training. \rev{This distinction matters: a global schedule leaves the population minimizer unchanged, whereas a pair-conditioned proposal does not, which is why importance correction becomes essential in our setting (Appendix~\ref{app:why_ic}).} When the goal is only to redistribute computation, the importance correction in \eqref{eq:importance_loss} preserves the reference FM objective.

\paragraph{Conditional-velocity variance and variance reduction.}
Stable Velocity studies the variance of conditional FM targets and identifies temporal regimes with different levels of average conditional-velocity variance \citep{yang2026stable}. Temporal Pair Consistency reduces FM estimator variance by coupling nearby temporal evaluations while preserving the underlying objective \citep{maduabuchi2026tpc}, whereas Risk-Entropic FM retains higher-order conditional information to modify how ambiguous or rare transport branches contribute to learning \citep{ramezani2025risk}. Our use of second-order information is different: the local covariance $\SigU(z,t)$ in \eqref{eq:mean_cov_recall} is primarily a \emph{collocation signal} indicating where estimation of the mean velocity $\vstar(z,t)$ may require more local information. More generally, Section~\ref{sec:optimal_q} interprets loss, gradient, statistical, geometric, and numerical signals through variance-optimal importance sampling, while preserving the \rev{reference} FM objective through importance correction.

\paragraph{Importance sampling and stochastic optimization.}
Our variance analysis \rev{rests on} the classical principle of importance sampling, in which samples are drawn non-uniformly and appropriately reweighted to reduce Monte Carlo estimation variance \citep{kahn1953reducing}. Related ideas have been developed for stochastic optimization, where non-uniform sampling can reduce gradient variance or improve convergence by allocating more probability to influential training examples or gradient contributions \citep{needell2014sgd,zhao2015importance,katharopoulos2018samples}. The oracle proposals $q^\star_{\mathrm{loss}}$ and $q^\star_{\mathrm{grad}}$ in \eqref{eq:q_loss_optimal} and \eqref{eq:q_grad_optimal} instantiate this principle specifically for collocation-time sampling in FM: the optimal allocation is determined by the magnitude of the pairwise loss integrand or gradient contribution along the transport path. Our contribution is not importance sampling itself, but its pair-conditioned use for transport-time allocation, together with statistical, geometry-, and solver-based criticality signals that act as practical proxies for these unavailable oracle quantities.

\paragraph{Local statistical estimation.}
The directional-dispersion signal $\SigU(z,t)$ conditions on a continuous space-time state and therefore requires local estimation in practice. Our kernel estimator in \eqref{eq:kernel_mean}\rev{--}\eqref{eq:kernel_cov} uses the classical \rev{Nadaraya--Watson} principle of locally weighted regression \citep{nadaraya1964estimating,watson1964smooth} \rev{(see Appendix~\ref{app:kernel_estimators} for the derivation)}. This estimator is an implementation mechanism rather than a restriction of the framework: local covariance statistics may instead be obtained from cached observations, low-rank estimates, or a learned critic.

\paragraph{Adaptive numerical analysis.}
Adaptive ODE solvers use local error estimates to reduce step sizes where trajectories are difficult to resolve \citep{dormand1980family,hairer1993solving}; adaptive quadrature concentrates integration nodes where an integrand is poorly approximated \citep{piessens1983quadpack}; and adaptive mesh refinement concentrates spatial resolution where discretization error is large \citep{berger1984adaptive}. Our framework transfers the same computational principle to \emph{training-time placement along a learned transport}: criticality determines where model evaluations are concentrated. Section~\ref{sec:quadrature} makes this connection explicit by giving a deterministic quadrature analogue of the stochastic proposal $q_\phi$.

\paragraph{Physics-inspired probabilistic computation.}
Previous work has interpreted probabilistic computation through electrostatic particle systems, smoothed particle hydrodynamics, and material-point mechanics \citep{huang2024electrostatics,huang2024sph,huang2024mpm}. These methods motivate a particle and continuum view of probability transport involving density, velocity, acceleration, and collective motion. Our method does not rely \rev{algorithmically} on these physical models; rather, the mechanics interpretation in Section~\rev{\ref{sec:mechanics}} provides a complementary language for understanding the velocity $\vstar$, directional dispersion $\SigU$, material acceleration $a_\theta$, and adaptive temporal resolution underlying \revg{adaptive} collocation.

\section{Discussion}
\label{sec:discussion}

The proposed framework treats collocation as a computational design variable distinct from the source-target coupling and transport path. This separation is useful because the different notions of difficulty developed in Section~\ref{sec:criticality} do not all describe the same phenomenon. Some characterize uncertainty in the training target, others characterize the geometry of the learned marginal flow, and still others measure numerical difficulty at inference \rev{time}.
In the following, we first \rev{summarize the roles of the proposal $q_\phi$ and the significance of the framework for current FM practice, then} clarify how these viewpoints relate \rev{to one another, discuss extensions towards joint transport design and a mechanics interpretation, and summarize limitations and open questions}.

\subsection{\texorpdfstring{\rev{The role of proposal $q_\phi(t\mid x_0,x_1)$ and its significance}}{The role of the proposal and its significance}}
\label{sec:role_of_q}

\rev{It is useful to state precisely what the proposal $q_\phi(t\mid x_0,x_1)$ does, and does not, change. By Theorem~\ref{thm:importance}, importance correction leaves the population objective, and hence its minimizer $\vstar$, unchanged for any admissible proposal. The proposal is therefore a computational design variable, distinct from the coupling $\pi$ and the path $\gamma$ (the first contribution listed in Section~\ref{sec:intro}): it determines where along each path the finite budget of model evaluations is spent, and thereby how precisely each part of the objective is estimated, but not the objective or its population minimizer. In finite, non-convex training it may still influence which parameters are reached, through the noise of the stochastic gradients, but it does not change what they are trained towards. Within this scope, it plays three roles.}

\rev{\emph{Training efficiency under a fixed budget.} The primary role of $q_\phi$ is to reduce the variance of the loss and gradient estimators for a given number of evaluations. The oracle proposals of Propositions~\ref{prop:loss_optimal_q} and~\ref{prop:grad_optimal_q}, the $\chi^2$ characterization of Proposition~\ref{prop:proxy_variance}, and the allocation rule of Proposition~\ref{prop:allocation} quantify the attainable gain, which is largest when transport difficulty is unevenly distributed along and across paths, while the safe mixture of Proposition~\ref{prop:bounded_weights} and Corollary~\ref{cor:mixture_chi2} bounds the variance cost when the proposal is poorly chosen (contribution~2). Lower-variance gradients can permit faster or more stable optimization, or comparable accuracy with fewer evaluations.}

\rev{\emph{Inference-aware training.} Through scores such as $\crit_{\mathrm{LTE}}$, $\crit_{\mathrm{curv}}$, and $\crit_{\mathrm{sens}}$, the proposal can direct training evaluations towards the regions in which a coarse inference solver is most error-prone (contribution~3). Because the objective is unchanged, the effect is on the precision with which these regions are learned under a finite budget, not on the weight they receive in the objective: the importance weights down-weight each additional evaluation, so the expected gradient is the same as under reference sampling, while the noise in the contribution of these regions is reduced. The benefit is therefore greatest when estimation and optimization error, rather than model capacity, limit accuracy in those regions, as early in training or under small budgets. Where these regions should instead receive greater weight in the objective itself, the reference density $\refdens$ can be replaced by a time-only density that emphasizes them; by Proposition~\ref{prop:weighted_minimizer}(i), this leaves the population minimizer $\vstar$ unchanged, and the pair-conditioned proposal then allocates computation relative to the new reference. In either case, the influence on inference is indirect: $q_\phi$ is a training-time object and does not itself choose the evaluation times of the inference solver. Indeed, a pair-conditioned proposal cannot be applied at inference, where the target endpoint $x_1$ is unknown. The space-time scores $\crit(z,t)$, however, can be evaluated along generated trajectories, so the criticality information accumulated during training could also inform non-uniform inference step schedules, in the spirit of curvature-adaptive solvers \citep{li2026catflow}; we leave this extension to future work.}

\rev{\emph{Diagnosis of the transport design.} Because the criticality map is estimated throughout training, it also reveals where the transport itself is difficult. As discussed in Section~\ref{sec:two_meanings}, persistently high dispersion that additional collocation does not resolve indicates that the coupling or path, rather than the allocation, should be revised (contribution~3).}

\rev{These roles determine the significance of the framework for current FM practice. Adaptive collocation is a drop-in modification of standard training: it replaces the global time sampler by $q_\phi$ and multiplies each residual by the weight $w$, at the additional cost of estimating criticality (Section~\ref{sec:limitations}), and is otherwise compatible with any coupling, including optimal-transport couplings, any path family, including stochastic interpolants and Riemannian paths, and any network architecture. Since $\alpha=0$ in \eqref{eq:q_generic}, or $\eta=0$ in \eqref{eq:mixture_q}, recovers standard FM exactly, the framework strictly generalizes current practice: it never alters the objective being optimized, and Proposition~\ref{prop:bounded_weights} limits its worst-case cost in variance. Its expected benefit is greatest in the settings identified in Section~\ref{sec:intro}: complex or multimodal targets, simple couplings with frequent path crossings, few-step generation, and training budgets that are small relative to the complexity of the transport.

The separation also clarifies what adaptive collocation cannot do: to emphasize particular regions in the learned field itself, rather than in the estimation of a fixed objective, one must deliberately change the objective. The least intrusive way is to change the time-only reference density $\refdens$, which by Proposition~\ref{prop:weighted_minimizer}(i) leaves $\vstar$ unchanged and affects only the trade-off between times under finite capacity; omitting the importance correction for a pair-conditioned proposal, or adopting a pair-dependent reweighted objective \eqref{eq:adaptive_reweighted_objective}, instead changes the population minimizer itself, with the consequences described in Appendix~\ref{app:why_ic}.} \rev{Appendix~\ref{app:positioning} gives a fuller account of what the framework does and does not improve, the conditions under which savings can be expected, and how a fair evaluation should be designed.}

\subsection{Statistical difficulty \textit{vs.} geometric and numerical difficulty}

The conditional covariance $\SigU(z,t)$ and the geometry-based criticality signals play complementary roles. The covariance $\SigU(z,t)$ in \eqref{eq:mean_cov_recall} describes disagreement among the conditional velocities $U_t$ associated with the training path ensemble. A large $\tr\SigU(z,t)$ does not change the population FM target, which remains the conditional mean $\vstar(z,t)$, but it increases the amount of local information required to estimate that mean accurately. As shown in \eqref{eq:sample_mean_cov}, additional observations reduce the sampling uncertainty of the empirical mean, \rev{whereas} the underlying conditional dispersion $\SigU(z,t)$ itself remains a property of the chosen coupling and path family.

By contrast, the acceleration, curvature, sensitivity, and LTE scores are defined from the current learned velocity field $v_\theta$ and therefore characterize the geometry or numerical difficulty of the evolving inference dynamics. Consequently, the statistical score $\crit_{\mathrm{var}}$ and the geometric or numerical scores $\crit_{\mathrm{acc}}$, $\crit_{\mathrm{curv}}$, $\crit_{\mathrm{sens}}$, and $\crit_{\mathrm{LTE}}$ need not rank space-time regions in the same way. \rev{Even at the population level, Proposition~\ref{prop:disp_acc_relation} shows that acceleration is governed by the spatial divergence of $\rho_t\SigU$ rather than by $\tr\SigU$ itself.} This is not a contradiction\rev{:} the former asks where the regression target is locally difficult to estimate, whereas the latter ask where the learned flow is rapidly varying, sensitive, strongly curved, or difficult to integrate accurately. 
\color{black}

\rev{This is why the composite scores \eqref{eq:combined_criticality} and \eqref{eq:augmented_criticality} can be useful: their components encode different reasons for allocating computation, and their relative weights may depend on the training stage and on the intended inference regime (Sections~\ref{sec:criticality} and~\ref{sec:algorithm}). A variance-based signal may be most useful when the dominant problem is noisy estimation of the conditional mean, whereas LTE or curvature may be more informative when generation quality is limited by coarse numerical integration.}

\subsection{From adaptive collocation to joint transport design}
\label{sec:levels}

The distinction above suggests a \rev{range} of adaptive mechanisms\rev{, from changing only where the transport is evaluated to changing the transport itself}. The present work \rev{develops primarily the} adaptation of the collocation rule \rev{with} the transport construction \rev{held} fixed, but the same viewpoint points towards joint adaptation of coupling, path geometry, and computational resolution.

The simplest case is \emph{adaptive stochastic collocation}\rev{, in which} the coupling $\pi$ and path $\gamma$ remain fixed \rev{and} the global reference schedule is replaced by the pair-conditioned proposal $q_\phi(t\mid x_0,x_1)$ in \eqref{eq:q_generic}. This is the central setting studied in the paper: different source-target pairs may receive different temporal allocations even when they use the same underlying path family\rev{, as illustrated in Figure~\ref{fig:overview}}.

\rev{The same allocation can also be implemented with less randomness. In the quadrature formulation of Section~\ref{sec:quadrature}, each pair $\pathx=(x_0,x_1)$ receives nodes $\{t_{\pathx,j}\}_{j=1}^{M_\pathx}$ with quadrature weights; in the stratified variant of Appendix~\ref{app:amr}, a refined mesh defines strata within which times are drawn at random, which keeps the estimate unbiased. These implementations share the aim of concentrating finite evaluations where the pairwise reference integral is hard to estimate, but respond to different features of its integrand: its size for importance sampling, its roughness for quadrature, and its spread within each stratum for stratified sampling.}

A broader extension is to adapt the transport itself. One may parameterize the path as $\gamma_\beta(t;x_0,x_1)$ and optimize its geometry jointly with the collocation proposal $q_\phi$. More generally, the coupling $\pi$, path $\gamma_\beta$, and proposal $q_\phi$ correspond to three interacting questions already \rev{identified} in \eqref{eq:three_designs}: \textit{which source-target pairs should be connected},\textit{ which trajectories should connect them}, and \textit{where along those trajectories \rev{computation should be concentrated}}. Persistent criticality that cannot be resolved efficiently by changing $q_\phi$ alone may provide a signal that $\pi$ or $\gamma_\beta$ should also be modified. Several illustrative path families and a schematic joint path-collocation formulation are collected in Appendix~\ref{app:paths}.

This extension is particularly relevant when the path is subject to geometric or physical constraints. Suppose an admissible trajectory satisfies
\begin{equation}
    c(\gamma(t),t)=0.
    \label{eq:path_constraint}
\end{equation}
Differentiating along the path gives
\begin{equation}
    J_c(\gamma(t),t)\dot\gamma(t)
    +
    \partial_t c(\gamma(t),t)
    =
    0,
    \label{eq:tangent_constraint}
\end{equation}
where $J_c$ denotes the Jacobian of the constraint with respect to its spatial argument. For a static constraint manifold $c(z)=0$, this reduces to
$
J_c(z)\dot\gamma(t)=0,
$
so the path velocity lies in the tangent space of the manifold. Equality constraints may represent manifolds or conservation relations, while inequality constraints can encode admissible regions or obstacle avoidance. Such path restrictions can be implemented through projected dynamics, constrained splines, barrier constructions, or Riemannian and geodesic paths \citep{chen2024geometry}.

Adaptive collocation does not itself alter these constraints. If $\gamma(\cdot;x_0,x_1)$ is already admissible, modifying $q_\phi(t\mid x_0,x_1)$ changes only where that trajectory is evaluated. \rev{Path design thus} determines the admissible motion, while collocation determines where that motion should be learned most carefully. Flow matching already supports broad classes of conditional paths \citep{lipman2023flowmatching,albergo2023stochastic,chen2024geometry}, so nonlinear or constrained path construction is not itself a contribution of the present work. Rather, it provides a natural setting in which adaptive path and mesh design could eventually be studied jointly.

\subsection{A mechanics interpretation}
\label{sec:mechanics}

The distinction between transport geometry and computational resolution also admits a useful mechanics interpretation. Earlier work has related probabilistic inference to electrostatic particle systems, smoothed particle hydrodynamics, and material-point mechanics \citep{huang2024electrostatics,huang2024sph,huang2024mpm}. Although these approaches use different algorithms, they motivate a common viewpoint in which probability mass is represented by particles whose collective motion realizes inference or transport. FM is \rev{naturally suited to} this interpretation because the learned model $v_\theta(z,t)$ already defines a velocity field. \rev{Table~\ref{tab:mechanics} summarizes the correspondences developed in this subsection, from particle positions and densities to the role of the proposal $q_\phi$; they are conceptual analogies rather than claims that the learned dynamics obey physical laws.}

\begin{table}[t]
\centering
\footnotesize
\caption{A mechanics interpretation of flow matching. The correspondences are conceptual rather than claims that the learned generative dynamics obey literal physical laws.}
\label{tab:mechanics}
\begin{tabular}{>{\raggedright\arraybackslash}p{0.14\linewidth}>{\raggedright\arraybackslash}p{0.32\linewidth}>{\raggedright\arraybackslash}p{0.46\linewidth}}
\toprule
\textbf{FM quantity} & \textbf{Mechanics analogue} & \textbf{Interpretation} \\
\midrule
$Z_t$
& particle position
& generated sample moving through state space
\\
$p_t(z)$
& mass or particle density
& marginal density of transported samples\rev{, equal to $\rho_t$ when $v_\theta=\vstar$}
\\
$U_t$
& microscopic velocity
& velocity associated with one conditional path
\\
$\vstar(z,t)$
& Eulerian velocity field
& mean local transport direction
\\
$\SigU(z,t)$
& \rev{velocity-dispersion tensor; $\rho_t\SigU$ acts as a kinetic pressure tensor}
& disagreement among conditional directions
\\
$a_\theta(z,t)$
& material acceleration
& change in learned velocity along motion
\\
$F_\theta=a_\theta$
& effective force under unit mass
& kinematic analogy for rapidly changing motion
\\
$q_\phi(t\mid x_0,x_1)$
& adaptive sensor or mesh placement
& where along a trajectory additional resolution is allocated
\\
\bottomrule
\end{tabular}
\end{table}

Let $p_t(z)$ denote the marginal density of the generated state $Z_t$ evolving according to the inference ODE \eqref{eq:inference_ode}. Its evolution satisfies the continuity equation\footnote{\rev{The continuity equation originates in continuum mechanics, where it expresses conservation of mass in a moving fluid; its differential form goes back to Euler's formulation of fluid dynamics in the 1750s, and the same conservation principle underlies particle-based treatments of probability transport such as smoothed particle hydrodynamics \citep{huang2024sph}. It follows from a balance argument. For any fixed region $\Omega$ with outward unit normal $n$, the mass inside can change only through the flux across its boundary,
\[
    \frac{\dd}{\dd t}\int_\Omega p_t(z)\,\dd z
    =
    -\oint_{\partial\Omega}p_t(z)\,v_\theta(z,t)^\top n\,\dd S ,
\]
and the divergence theorem turns the right-hand side into $-\int_\Omega\nabla\!\cdot(p_tv_\theta)\,\dd z$. Since $\Omega$ is arbitrary, the integrands agree pointwise, which gives \eqref{eq:continuity}; the proof of Proposition~\ref{prop:disp_acc_relation} derives the same equation in weak form, with test functions in place of regions. Expanding the divergence gives the equivalent Lagrangian form $\frac{\dd}{\dd t}\log p_t(Z_t)=-\nabla\!\cdot v_\theta(Z_t,t)$ along each trajectory: density falls where the flow expands and rises where it contracts, which is why the continuum is called compressible, and which is the instantaneous change-of-variables formula of continuous normalizing flows. The continuity equation is the zero-diffusion case of the Fokker--Planck equation. If particles instead follow the stochastic dynamics $\dd Z_t=v(Z_t,t)\,\dd t+\sigma\,\dd W_t$, with $W_t$ a Brownian motion, their density obeys $\partial_tp_t+\nabla\!\cdot(p_tv)=\tfrac{\sigma^2}{2}\Delta p_t$, and setting $\sigma=0$ recovers \eqref{eq:continuity}. It is relevant here because it is the mechanism by which flow matching works: a velocity field transports $p_0$ to $p_1$ exactly when its continuity equation carries $p_0$ through the prescribed marginals to $p_1$. The conditional-mean field $\vstar$ has this property for the interpolation densities $\rho_t$, which is why regressing onto it suffices, and why biasing it, as in Appendix~\ref{app:why_ic}, changes the generated distribution.}}
\begin{equation}
    \partial_t p_t(z)
    +
    \nabla\!\cdot
    \left(
        p_t(z)v_\theta(z,t)
    \right)
    =
    0,
    \label{eq:continuity}
\end{equation}
which is \rev{precisely the mass-conservation equation of} a compressible continuum transported by the velocity field $v_\theta$. \rev{The interpolation density $\rho_t$ satisfies the same equation with $\vstar$ in place of $v_\theta$, as shown in the proof of Proposition~\ref{prop:disp_acc_relation}.}

Within this analogy, the pair $(\vstar,\SigU)$ resembles the separation between mean motion and microscopic velocity dispersion in kinetic descriptions. The mean $\vstar(z,t)$ determines the local average transport direction, while $\SigU(z,t)$ records heterogeneity among the conditional directions that produce it. Its trace $\tr\SigU(z,t)$ therefore provides a scalar measure of directional agitation or ambiguity. \rev{Proposition~\ref{prop:disp_acc_relation} makes this analogy precise: \eqref{eq:disp_acc_relation} has the form of the momentum balance of a continuum in which $\rho_t\SigU$ plays the role of a kinetic pressure tensor, so that, for straight conditional paths, the mean flow is accelerated only by spatial variations in density-weighted dispersion.}

The material acceleration $a_\theta(z,t)$ in \eqref{eq:material_acc} provides a complementary macroscopic quantity. Under a unit-mass convention, one may write $F_\theta(z,t)=a_\theta(z,t)$ as an effective-force analogy. Large $\|a_\theta(z,t)\|_2$ then indicates regions in which the learned motion changes rapidly, consistent with using $\crit_{\mathrm{acc}}$ in \eqref{eq:c_acc} to refine temporal resolution.

This kinematic viewpoint complements electrostatics-inspired inference, \rev{in which} scalar potentials and their gradients are related to log-densities and score-like driving fields \citep{huang2024electrostatics}. Rather than deriving motion primarily from a density potential, the present framework studies the velocity $v_\theta$, acceleration $a_\theta$, and directional dispersion $\SigU$ of the transport itself. \revg{Adaptive} collocation then resembles adaptive resolution in a particle or continuum simulation: computational effort is concentrated where the evolving motion is most difficult to estimate or resolve\rev{, which is the role of $q_\phi$ in the last row of Table~\ref{tab:mechanics}}.

\subsection{Limitations and open questions}
\label{sec:limitations}

The generality of the framework \rev{brings} several practical and theoretical challenges. First, estimating the local conditional covariance $\SigU(z,t)$ in high-dimensional state spaces may be difficult because useful neighbourhoods can become sparse. Kernel estimators such as \eqref{eq:kernel_cov} may therefore require dimensionality reduction, low-rank approximations, or replacement by learned critics, each of which introduces additional approximation error.

Second, \revg{criticality estimation} is not computationally free. Evaluating Jacobians, material acceleration, curvature, gradient norms, or embedded LTE estimates may require additional model evaluations or automatic differentiation. The benefit of concentrating training evaluations must therefore be \rev{weighed} against the cost of constructing the proposal itself. The lagged and periodically refreshed proposal described in Section~\ref{sec:algorithm} is one way to control this overhead.

Third, importance correction does not guarantee variance reduction for an arbitrary proposal. As shown in Section~\ref{sec:optimal_q}, \rev{any} improvement depends on how closely the practical proposal approximates the relevant oracle allocation\rev{, and an} overly concentrated or poorly estimated proposal may instead increase estimator variance. The mixture construction in \eqref{eq:mixture_q} limits this risk by maintaining reference support and bounding the importance weights\rev{, so that the second moment of either estimator grows by at most the factor $1/(1-\eta)$ (Proposition~\ref{prop:bounded_weights}, Corollary~\ref{cor:mixture_chi2})}.

Fourth, the proposal is generally nonstationary because both the velocity field $v_\theta$ and the resulting criticality map evolve throughout training. How frequently the proposal should be updated, how quickly it should react to changes in $v_\theta$, and whether different criticality signals should dominate at different stages of optimization remain open questions. \rev{Each weighted gradient is conditionally unbiased and, under the safe mixture, has a second moment within a factor $1/(1-\eta)$ of its reference value, so the variance bound required by Proposition~\ref{prop:sgd_cost} holds whenever the reference second moment is bounded. That proposition therefore bounds the cost of reaching a stationary point for any proposal fixed before each draw, including one that adapts between iterations; a sharper analysis that exploits the coupling between the proposal and the model, for instance to show that adaptation provably accelerates convergence, remains open.}

\rev{Fifth, the theory concerns the precision of loss and gradient estimates. It does not by itself relate variance reduction, or the inference-oriented scores, to the quality of the generated samples, which also depends on optimization dynamics, model capacity, and the inference solver.}

Finally, criticality does not uniquely prescribe the appropriate intervention. Large directional dispersion may justify additional samples when the difficulty is primarily statistical, but persistent structural disagreement may instead suggest changing the coupling $\pi$ or path $\gamma$. Developing principled criteria for deciding when to refine collocation and when to redesign the transport is therefore an important direction for future work.

\rev{This} paper develops the methodology and theoretical framework \rev{and makes no} empirical performance claims\rev{; the conditions under which its efficiency gains should be expected, and how they should be measured, are summarized in Appendix~\ref{app:positioning}.} A subsequent experimental study should separately evaluate estimator variance, optimization efficiency, wall-clock cost, generation quality, NFE-quality trade-offs, sensitivity to the mixture parameter $\eta$, proposal-update frequency, and the relative usefulness of variance-, geometry-, loss-, gradient-, and solver-based criticality signals across different data modalities.

\section{Conclusion}

\rev{In this work, we set out to answer a question that flow matching usually leaves implicit: when a network is trained to follow paths from source samples to target samples, where along each path should its training effort be spent? We built a framework in which every source-target pair receives its own distribution of training times, concentrated where that pair's path is hard to learn, for example where many paths cross in conflicting directions, where the learned flow bends or accelerates sharply, or where a coarse ODE solver would go astray. Each training evaluation is reweighted, so that the network is still trained towards exactly the same velocity field as in standard flow matching. Around this idea we developed the supporting theory: why the reweighting is needed, what the ideal schedules look like, when a practical schedule reduces the noise of training, how mixing with the standard schedule keeps the method safe, and how less noisy gradients reduce the number of training steps that a standard bound guarantees to suffice. We also described a deterministic counterpart based on adaptive numerical integration, and an online algorithm that refines the schedule as training proceeds.}

\rev{Treating the placement of training evaluations as a design variable alongside the coupling $\pi$ and the path $\gamma$ leads to a clear division of labour: the coupling and path determine the target $\vstar$, whereas an importance-corrected, pair-conditioned proposal $q_\phi(t\mid x_0,x_1)$ changes only how precisely that target is estimated under a finite budget. Of the irreducible, approximation, and finite-budget parts of the error, adaptive collocation acts on the last alone (Appendix~\ref{app:positioning}); its benefit is one of efficiency, not of a different solution. The correction is essential precisely because the proposal depends on the pair: a time-only schedule leaves the population minimizer unchanged, whereas a pair-dependent one does not (Appendix~\ref{app:why_ic}).}

\rev{A second lesson concerns the conditional covariance $\SigU$. It does not enter the population minimizer, which depends only on the conditional mean $\vstar$, yet it shapes the learning problem in two ways: it sets the irreducible part of the risk and the number of local observations needed to estimate $\vstar$, and, for straight conditional paths, the divergence of its density-weighted form determines the acceleration of the mean flow (Proposition~\ref{prop:disp_acc_relation}). Large dispersion is therefore both a reason to collocate more densely and a possible symptom of an ill-suited coupling or path, which additional collocation cannot remedy. The criticality map that guides allocation thus also serves to diagnose the transport design.}

\rev{The analysis also indicates when a benefit should be expected. For a given pair, a practical criticality score reduces estimator variance if and only if it moves the proposal closer to the oracle than the reference schedule does, in the $\chi^2$ sense; and, in the noise-dominated regime, the resulting saving in training cost is limited by the within-pair share of the gradient variance and must outweigh the overhead of constructing the proposal. Gains should therefore be largest when difficulty is concentrated in narrow temporal windows and differs between pairs, as for multimodal targets under simple couplings or in few-step generation, and negligible when difficulty is spread evenly. Since $\alpha=0$ in \eqref{eq:q_generic} or $\eta=0$ in \eqref{eq:mixture_q} recovers standard flow matching, and the safe mixture bounds the worst-case increase in variance (Proposition~\ref{prop:bounded_weights}), the framework can be adopted without altering the objective, although not without computational overhead.}

\rev{Several questions remain open. The framework is theoretical, and its predicted savings must be measured at matched computation, including the cost of estimating criticality, across data modalities. Estimating dispersion in high dimensions, scheduling the updates of a nonstationary proposal, relating estimator variance to sample quality, and designing the coupling, path, and collocation jointly are natural next steps. The principle underlying the framework is nonetheless simple: \emph{choose the transport, and separately choose where it should be learned most carefully}.}

\bibliographystyle{plainnat}
\bibliography{references}

\appendix

\color{black}
\section{Table of Notation}
\label{app:notation}

This appendix collects the main symbols used in the paper, grouped by topic, together with the place where each is defined. Symbols used only within a single proof or footnote, and standard operators such as $\E$, $\Cov$, $\Var$, and $\tr$, are omitted. Throughout, $\|\cdot\|_2$ is the Euclidean norm, $\|\cdot\|_{\mathrm{op}}$ and $\|\cdot\|_{\mathrm F}$ are the operator and Frobenius norms, and $I$ is the identity matrix.

\newcommand{\notationtable}[2]{%
\par\medskip\noindent
\begin{minipage}{\linewidth}
\textbf{#1}\par\smallskip
{\small
\begin{tabular}{@{}>{\raggedright\arraybackslash}p{0.23\linewidth}>{\raggedright\arraybackslash}p{0.53\linewidth}>{\raggedright\arraybackslash}p{0.18\linewidth}@{}}
\toprule
\textbf{Symbol} & \textbf{Meaning} & \textbf{Defined in} \\
\midrule
#2
\bottomrule
\end{tabular}}
\end{minipage}
\par\medskip}

\notationtable{Transport set-up.}{
$d$ & Dimension of the state space $\R^d$ & Section~\ref{sec:intro} \\
$p_0$, $p_1$ & Source and target distributions & Section~\ref{sec:intro} \\
$\pi$, $\Pi(p_0,p_1)$ & Source-target coupling; set of couplings with marginals $p_0$, $p_1$ & Section~\ref{sec:prelim} \\
$(X_0,X_1)$, $(x_0,x_1)$ & Random and fixed source-target pairs & Section~\ref{sec:intro} \\
$\pathx=(x_0,x_1)$ & Shorthand for a fixed pair & Section~\ref{sec:optimal_q} \\
$\gamma(t;x_0,x_1)$ & Prescribed conditional path & \eqref{eq:endpoint_conditions} \\
$t\in[0,1]$, $T$ & Time; random collocation time & Section~\ref{sec:method} \\
$X_t$ & Intermediate (interpolation) state $\gamma(t;X_0,X_1)$ & \eqref{eq:linear_path} \\
$U_t$ & Conditional velocity $\partial_t\gamma(t;X_0,X_1)$ & \eqref{eq:linear_path} \\
$z$ & Generic point of the state space & Section~\ref{sec:intro} \\
$\rho_t$ & Density of the interpolation state $X_t$ & Section~\ref{sec:prelim} \\
$Z_t$, $p_t$ & State generated by the learned ODE, and its density & \eqref{eq:inference_ode}, \eqref{eq:continuity} \\
}

\notationtable{Model and objectives.}{
$v_\theta$, $\theta$ & Learned velocity field and its trainable parameters & Section~\ref{sec:intro} \\
$\mathcal L_{\mathrm{FM}}$ & Reference flow-matching objective & \eqref{eq:fm_objective_intro} \\
$\mathcal L_{\mathrm{IC}}$ & Importance-corrected objective & \eqref{eq:importance_corrected_intro} \\
$\ell_\theta(t;x_0,x_1)$, $\ell_{\theta,\pathx}(t)$ & Per-sample squared velocity residual & \eqref{eq:ell_def} \\
$\widetilde r$, $\widetilde{\mathcal L}$ & Pair-dependent weighting density and the reweighted objective & \eqref{eq:adaptive_reweighted_objective} \\
$\widetilde{\mathcal L}_q$ & Objective targeted when the importance correction is omitted & \eqref{eq:uncorrected_objective} \\
$\lambda(t;x_0,x_1)$, $\mathcal L_\lambda$, $v_\lambda$ & Weighting function, weighted objective, and its minimizer & Proposition~\ref{prop:weighted_minimizer} \\
}

\notationtable{Conditional moments and flow geometry.}{
$\vstar(z,t)$ & Conditional mean velocity $\E[U_t\mid X_t=z]$ & \eqref{eq:conditional_mean_intro} \\
$\SigU(z,t)$, $\tr\SigU$ & Conditional velocity covariance; total directional dispersion & \eqref{eq:conditional_cov_intro} \\
$\zeta_t$ & Residual $U_t-\vstar(X_t,t)$ & \eqref{eq:heteroscedastic} \\
$J_{v_\theta}$, $J$ & Spatial Jacobian of $v_\theta$; shorthand $J=J_{v_\theta}(z,t)$ in Section~\ref{sec:sensitivity} & \eqref{eq:material_acc} \\
$a_\theta$, $\astar$ & Material acceleration of $v_\theta$ and of $\vstar$ & \eqref{eq:material_acc}, \eqref{eq:disp_acc_relation} \\
$P_v^\perp$, $\delta$ & Regularized orthogonal projector; regularization constant & \eqref{eq:orthogonal_projection} \\
$e_v$, $a_\parallel$, $a_\perp$ & Unit direction of motion; acceleration along and across it & Section~\ref{sec:criticality} \\
$\kappa$, $R$ & Trajectory curvature; radius of the osculating circle & Section~\ref{sec:criticality} \\
$\Delta_s$ & Separation of two nearby trajectories at time $s$ & Section~\ref{sec:sensitivity} \\
$\mu(J)$ & Logarithmic norm $\lambda_{\max}\bigl((J+J^\top)/2\bigr)$ & Section~\ref{sec:sensitivity} \\
$h$ & Step size of an ODE step or finite difference & \eqref{eq:c_deltav}, \eqref{eq:euler_heun} \\
$k_1$, $k_2$; $z^{\mathrm E}_{t+h}$, $z^{\mathrm H}_{t+h}$ & Solver stages; Euler and Heun updates & \eqref{eq:euler_heun} \\
}

\notationtable{Proposals and importance sampling.}{
$\refdens(t)$ & Reference time density & \eqref{eq:fm_objective_intro} \\
$q$ & Generic time proposal & \eqref{eq:three_designs} \\
$q_\phi(t\mid x_0,x_1)$, $\phi$ & Pair-conditioned proposal and its parameters or design choices & \eqref{eq:q_criticality}, \eqref{eq:q_generic} \\
$\crit$, $\eps$, $\alpha$ & Criticality score; stabilizing constant; concentration exponent & \eqref{eq:q_criticality} \\
$\widetilde q_\phi$ & Adaptive component of the safe mixture & \eqref{eq:mixture_q} \\
$q_{\eta,\phi}$, $\eta$ & Safe mixture proposal and its mixture weight & \eqref{eq:mixture_q} \\
$w(t,x_0,x_1)$ & Importance weight $\refdens/q$ & \eqref{eq:importance_weight_intro} \\
$q^\star_{\mathrm{loss}}$, $q^\star_{\mathrm{grad}}$ & Oracle loss- and gradient-optimal proposals & \eqref{eq:q_loss_optimal}, \eqref{eq:q_grad_optimal} \\
$\chi^2(p\|q)$ & Chi-squared divergence & Proposition~\ref{prop:proxy_variance} \\
}

\notationtable{Criticality scores.}{
$\crit_{\mathrm{var}}$ & Directional dispersion $\tr\SigU$ & \eqref{eq:c_var} \\
$\crit_{\mathrm{acc}}$, $\crit_{\Delta v}$ & Material-acceleration score and its finite-difference proxy & \eqref{eq:c_acc}, \eqref{eq:c_deltav} \\
$\crit_{\mathrm{curv}}$ & Regularized curvature score & \eqref{eq:c_curv} \\
$\crit_{\mathrm{sens}}$ & Jacobian-norm sensitivity score & \eqref{eq:c_sens} \\
$\crit_{\mathrm{LTE}}$ & Euler--Heun local truncation-error indicator & \eqref{eq:c_lte} \\
$\crit_{\mathrm{loss}}$, $\crit_{\mathrm{grad}}$ & Residual and per-sample gradient-norm scores & \eqref{eq:loss_grad_scores} \\
$\widetilde\crit_{\cdot}$, $\crit_{\mathrm{base}}$, $\lambda_k$ & Normalized scores, composite score, and its weights & \eqref{eq:combined_criticality} \\
$\widehat\crit_\phi$, $\widehat\crit_{\mathrm{loss}}$, $\widehat\crit_{\mathrm{grad}}$ & Pre-collocation estimates of the scores & Section~\ref{sec:algorithm} \\
$c_\psi$, $\psi$ & Learned critic of the residual and its parameters & Section~\ref{sec:criticality} \\
$d_\pi(x_0,x_1)$ & Pair-level difficulty score & Appendix~\ref{app:criticality} \\
$\pi_{\mathrm{train}}$ & Training distribution of pairs & Appendix~\ref{app:criticality} \\
$\crit_{\mathrm{cons}}$ & Constraint defect of the learned field & Appendix~\ref{app:criticality} \\
}

\notationtable{Local estimation and allocation.}{
$M$, $\widehat v_M$ & Number of local velocity samples; their empirical mean & \eqref{eq:sample_mean_cov} \\
$\omega_i(z,t)$ & Space-time kernel weight of the $i$th sample & \eqref{eq:kernel_weights} \\
$K_{\mathrm s}$, $K_{\mathrm t}$; $h_{\mathrm s}$, $h_{\mathrm t}$ & Spatial and temporal kernels; their bandwidths & \eqref{eq:kernel_weights} \\
$\widehat v$, $\widehat\Sigma_U$ & Kernel estimates of $\vstar$ and $\SigU$ & \eqref{eq:kernel_mean}, \eqref{eq:kernel_cov} \\
$\mathcal B_j$, $J$ & Space-time regions and their number & Proposition~\ref{prop:allocation} \\
$a_j$, $s_j^2$, $n_j$ & Reference importance, average dispersion, and sample count of $\mathcal B_j$ & Proposition~\ref{prop:allocation} \\
$N$, $\mathcal E$ & Total sample budget; proxy estimation error & \eqref{eq:allocation_problem} \\
}

\notationtable{Pairwise estimators and quadrature.}{
$I_{\theta,\pathx}$, $\widehat I_{\theta,\pathx}$ & Pairwise reference loss and its importance-weighted estimator & \eqref{eq:pair_loss_integral} \\
$g_{\theta,\pathx}$, $\widehat g_{\theta,\pathx}$ & Per-time parameter gradient and its importance-weighted estimator & Section~\ref{sec:optimal_q} \\
$A_{\theta,\pathx}$ & Reference integral of the gradient norm & \eqref{eq:gradient_norm_integral} \\
$m_{\theta,\pathx}$ & Pairwise mean gradient $\int_0^1\refdens\,g_{\theta,\pathx}\,\dd t$ & Appendix~\ref{app:mixture_chi2} \\
$f_{\theta,\pathx}$ & Integrand $\refdens\,\ell_{\theta,\pathx}$ & Section~\ref{sec:quadrature} \\
$M_\pathx$, $t_{\pathx,j}$, $\omega^{\mathrm Q}_{\pathx,j}$ & Number of quadrature nodes, nodes, and quadrature weights & \eqref{eq:adaptive_quad} \\
$Q_{\theta,\pathx}$ & Quadrature approximation of $I_{\theta,\pathx}$ & Section~\ref{sec:quadrature} \\
$J$, $I_j$ & Number of mesh subintervals (or bins); subintervals $[t_{j-1},t_j]$ & Appendix~\ref{app:amr}, Section~\ref{sec:algorithm} \\
$e_j$, $\mathrm{tol}$ & Refinement indicator and tolerance & Appendix~\ref{app:amr} \\
$R_j$, $\sigma_j^2$ & Reference mass and within-stratum residual variance of $I_j$ & Appendix~\ref{app:amr} \\
$\widehat I^{\,\mathrm{strat}}_{\theta,\pathx}$ & Stratified estimator of $I_{\theta,\pathx}$ & Appendix~\ref{app:amr} \\
}

\notationtable{Optimization and training cost.}{
$B$, $b$ & Minibatch size and minibatch index & Algorithm~\ref{alg:gacfm} \\
$k$, $K$ & Iteration index; number of training iterations & Proposition~\ref{prop:sgd_cost} \\
$\hat k$ & Iteration index drawn uniformly from $\{0,\ldots,K-1\}$ & Proposition~\ref{prop:sgd_cost} \\
$\varrho$, $\widehat G_k$, $\mathcal F_k$ & Step size; minibatch gradient; information before iteration $k$ & Appendix~\ref{app:sgd_cost} \\
$Y_{\theta,q}$, $v_q(\theta)$ & Single weighted per-sample gradient and its total variance & Appendix~\ref{app:sgd_cost} \\
$\sigma^2$, $\sigma^2_{\mathrm{pair}}$ & Variance bound; across-pair part of the variance & Proposition~\ref{prop:sgd_cost} \\
$\Lambda$, $D_0$, $\epsilon$ & Smoothness constant; initial optimality gap; target stationarity level & Proposition~\ref{prop:sgd_cost} \\
$c_q$ & Relative per-iteration overhead of constructing the proposal & Remark~\ref{rem:sgd_cost} \\
$\theta^\circ$, $\theta_K$ & Best parameters in the model class; parameters after $K$ steps & Appendix~\ref{app:positioning} \\
}

\notationtable{Path design and mechanics.}{
$c(z,t)$, $J_c$ & Path constraint and its spatial Jacobian & \eqref{eq:path_constraint}, \eqref{eq:tangent_constraint} \\
$\gamma_\beta$, $\beta$ & Parameterized path and its parameters & Section~\ref{sec:levels} \\
$\mathcal A$, $G$ & Admissible path class; Riemannian metric tensor & Appendix~\ref{app:paths} \\
$\mathcal J_{\mathrm{transport}}$, $\mathcal J_{\mathrm{compute}}$ & Transport-quality and computational-difficulty terms & Appendix~\ref{app:paths} \\
$\dot\gamma_0$, $\dot\gamma_1$; $H_{ij}$ & Endpoint velocities and cubic Hermite basis functions & Appendix~\ref{app:paths} \\
$\lambda_{\mathrm{sm}}$, $\lambda_{\mathrm{joint}}$ & Acceleration penalty; weight of the computational term & Appendix~\ref{app:paths} \\
$F_\theta$ & Effective force $a_\theta$ under a unit-mass convention & Section~\ref{sec:mechanics} \\
}
\color{black}

\color{black}
\section{An Illustration of Directional Dispersion}
\label{app:dispersion_illustration}

This appendix section clarifies the meaning of the conditional covariance $\SigU(z,t)$, as defined in \eqref{eq:mean_cov_recall}, and of the pair-conditioned score $\crit_{\mathrm{var}}(x_0,x_1,t)=\tr\SigU(\gamma(t;x_0,x_1),t)$ in Section~\ref{sec:criticality}. A natural source of confusion is that, for a fixed pair on a straight path, the conditional velocity $U_t=x_1-x_0$ is deterministic and constant, yet the pair-conditioned score generally varies with $t$. The resolution is that $\SigU$ is a property of a space-time point rather than of any individual path.

\paragraph{Interpretation.}
In $\SigU(z,t)=\Cov(U_t\mid X_t=z)$, the randomness is over \emph{all} source-target pairs $(X_0,X_1)\sim\pi$ whose paths are located at $z$ at time $t$. Each such pair contributes its own velocity, and $\SigU(z,t)$ measures how strongly these velocities disagree. The pair-conditioned score is then obtained in two steps: the given pair first determines where its path is at time $t$, namely $z=\gamma(t;x_0,x_1)$, and the population quantity $\tr\SigU(z,t)$ is then evaluated at that location. The score therefore asks how strongly the paths that share the location of the given path at time $t$ disagree in direction; the velocity of the given pair is merely one of those being compared. Much as a vehicle travelling at constant velocity may nonetheless pass through a busy junction, a path with constant velocity may traverse regions of high directional disagreement, and it is this disagreement, rather than any change in the path's own motion, that the score records.

\begin{figure}[t]
\centering
\begin{tikzpicture}[>=Latex,scale=1.1]
    \begin{scope}
        \draw[->,gray] (-1.4,0) -- (1.5,0);
        \draw[->,gray] (0,-1.4) -- (0,1.5);
        \draw[->,thick] (-1,0) -- (1,0);
        \draw[->,thick,dashed] (0,-1) -- (0,1);
        \fill (-1,0) circle (1.5pt) node[above left] {\scriptsize A};
        \fill (0,-1) circle (1.5pt) node[below left] {\scriptsize B};
        \draw (0,0) circle (3pt);
        \node[above right] at (0.05,0.05) {\scriptsize $t=\tfrac12$};
        \node at (0,-1.85) {\small original pairing: paths cross};
    \end{scope}
    \begin{scope}[xshift=5cm]
        \draw[->,gray] (-1.4,0) -- (1.5,0);
        \draw[->,gray] (0,-1.4) -- (0,1.5);
        \draw[->,thick] (-1,0) -- (0,1);
        \draw[->,thick,dashed] (0,-1) -- (1,0);
        \fill (-1,0) circle (1.5pt) node[above left] {\scriptsize A$'$};
        \fill (0,-1) circle (1.5pt) node[below left] {\scriptsize B$'$};
        \node at (0,-1.85) {\small optimal-transport pairing: no crossing};
    \end{scope}
\end{tikzpicture}
\caption{The two-path example of Appendix~\ref{app:dispersion_illustration}. Left: under the original pairing, the straight paths meet at the origin at $t=\tfrac12$, where $\tr\SigU=2$; elsewhere $\SigU=0$. Right: re-pairing the same endpoints by optimal transport removes the crossing, and $\SigU\equiv0$.}
\label{fig:dispersion_example}
\end{figure}
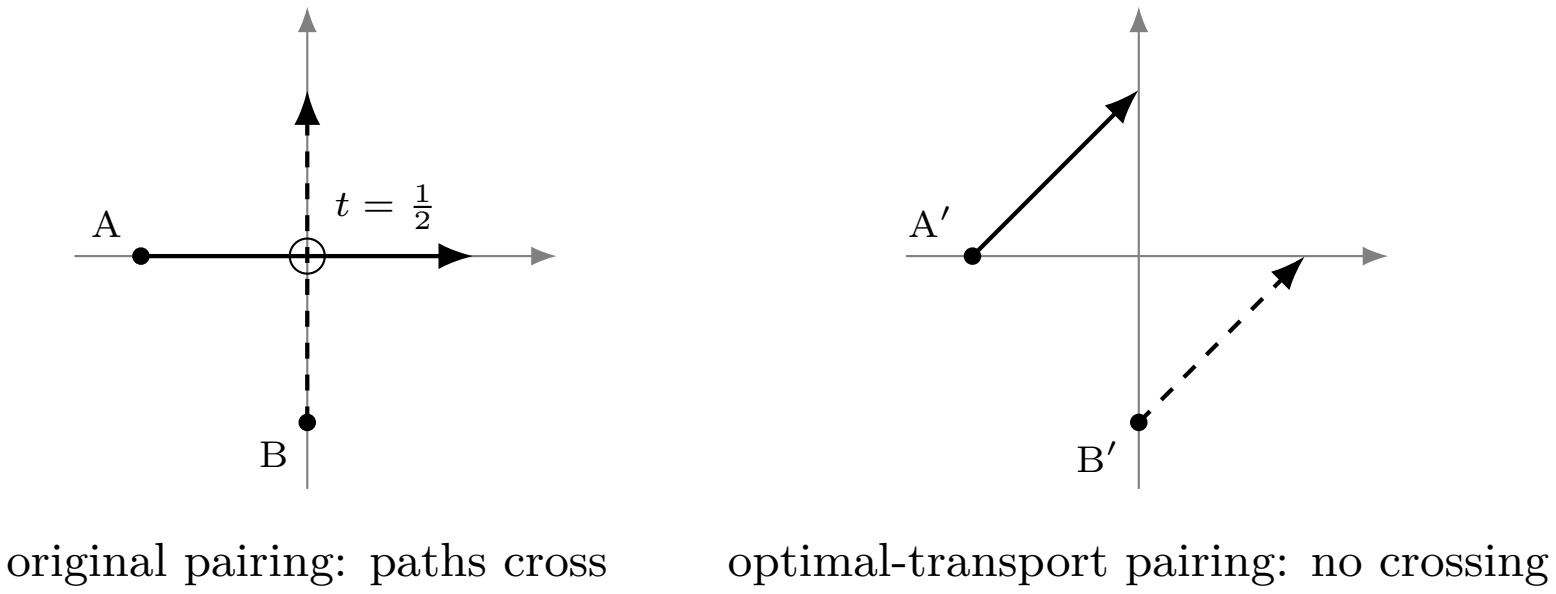

\paragraph{A two-path example.}
Let $\pi$ place equal mass on two source-target pairs in $\R^2$,
\[
    \text{A: } (-1,0)\mapsto(1,0),\quad U^{\mathrm A}=(2,0),
    \qquad
    \text{B: } (0,-1)\mapsto(0,1),\quad U^{\mathrm B}=(0,2),
\]
connected by the straight paths in \eqref{eq:linear_path}, so that $X_t^{\mathrm A}=(2t-1,0)$ and $X_t^{\mathrm B}=(0,2t-1)$. Because $\pi$ is discrete, conditioning on $X_t=z$ is elementary. The two paths meet only at the origin, at $t=1/2$ (\cref{fig:dispersion_example}, left).
\begin{itemize}[leftmargin=1.5em]
    \item For $t\neq1/2$, the two paths occupy distinct points, so each location is visited by a single path. Conditioning on $X_t=X_t^{\mathrm A}$ identifies pair A, whence $\vstar=U^{\mathrm A}$ and $\SigU=0$.
    \item At $t=1/2$, both paths are at the origin, so $\vstar(0,\tfrac12)=\tfrac12(U^{\mathrm A}+U^{\mathrm B})=(1,1)^\top$ and,
    since $U^{\mathrm A}-\vstar=(1,-1)^\top$ and $U^{\mathrm B}-\vstar=-(1,-1)^\top$,
    \[
        \SigU(0,\tfrac12)
        =
        \tfrac12\sum_{k\in\{\mathrm A,\mathrm B\}}(U^k-\vstar)(U^k-\vstar)^\top
        =
        \begin{pmatrix}1&-1\\-1&1\end{pmatrix},
        \qquad
        \tr\SigU(0,\tfrac12)=2.
    \]
\end{itemize}
Along pair A, therefore,
\[
    \crit_{\mathrm{var}}(x_0^{\mathrm A},x_1^{\mathrm A},t)
    =
    \begin{cases}
        2, & t=\tfrac12,\\
        0, & t\neq\tfrac12,
    \end{cases}
\]
even though the velocity of pair A never changes. Several features of the general theory are visible in this example. First, the population target $\vstar(0,\tfrac12)=(1,1)$ coincides with neither conditional velocity, and its speed $\sqrt2$ is smaller than that of either path; this is the transport ambiguity discussed in Section~\ref{sec:two_meanings}. Secondly, $\SigU(0,\tfrac12)$ has rank one, with its single nonzero eigenvalue along $(1,-1)/\sqrt2$, orthogonal to $\vstar$: the disagreement lies entirely in direction rather than in speed. Thirdly, by Theorem~\ref{thm:risk_decomp}, no velocity field can achieve a conditional FM loss below $\tr\SigU(0,\tfrac12)=2$ at $t=\tfrac12$, whereas the irreducible loss vanishes at all other times; at the population minimizer $v=\vstar$, the residual of each pair, $\|\vstar-U^k\|_2^2$, equals $2$ at $t=\tfrac12$ and $0$ otherwise, so the loss score evaluated at $\vstar$ and the dispersion score single out the same instant. In this idealized discrete example the dispersion is concentrated at a single instant; for continuous couplings, in which many paths cross within a neighbourhood, it becomes a bump of positive width, around which the proposal \eqref{eq:q_criticality} concentrates collocation.

Finally, the example illustrates the role of the coupling. Pairing the same sources and targets instead as $(-1,0)\mapsto(0,1)$ and $(0,-1)\mapsto(1,0)$ halves the total squared transport cost, from $8$ to $4$, and yields the paths $(t-1,t)$ and $(t,t-1)$, which never meet (\cref{fig:dispersion_example}, right). Under this optimal-transport coupling, $\SigU\equiv0$ for all $t$: the dispersion in the original example was a property of the coupling rather than of the transport problem itself.

\color{black}

\color{black}
\section{Why Importance Correction Is Needed}
\label{app:why_ic}

Theorem~\ref{thm:importance} shows that importance correction preserves the reference FM objective. This appendix section explains what happens without it, why the issue is specific to pair-conditioned proposals, and what the correction costs.

\paragraph{Without the correction, the objective changes.}
If collocation times are drawn as $T\sim q_\phi(\cdot\mid x_0,x_1)$ and the residuals $\ell_\theta$ are simply averaged, the resulting stochastic gradients are unbiased not for $\mathcal L_{\mathrm{FM}}$ but for
\begin{equation}
    \widetilde{\mathcal L}_q(\theta)
    =
    \E_{(X_0,X_1)\sim\pi}
    \int_0^1
    q_\phi(t\mid X_0,X_1)\,
    \ell_\theta(t;X_0,X_1)
    \,\dd t,
    \label{eq:uncorrected_objective}
\end{equation}
which is the reweighted objective \eqref{eq:adaptive_reweighted_objective} with $\widetilde r=q_\phi$. Omitting the correction therefore does not yield a noisier estimate of the same objective; it yields an unbiased estimate of a different one. The following result identifies how this changes the learned velocity field.

\begin{proposition}[Population minimizer under pair-dependent weights]
\label{prop:weighted_minimizer}
Let $\lambda(t;x_0,x_1)\geq0$ be a measurable weighting function, and consider
\[
    \mathcal L_\lambda(v)
    =
    \E_{(X_0,X_1)\sim\pi}
    \int_0^1
    \lambda(t;X_0,X_1)\,
    \|v(X_t,t)-U_t\|_2^2
    \,\dd t
\]
over measurable vector fields $v$ for which $\mathcal L_\lambda(v)<\infty$. At every $(z,t)$ with $\rho_t(z)>0$ and $\E[\lambda(t;X_0,X_1)\mid X_t=z]>0$, the minimizer is the $\lambda$-weighted conditional mean
\begin{equation}
    v_\lambda(z,t)
    =
    \frac{\E[\lambda(t;X_0,X_1)\,U_t\mid X_t=z]}
         {\E[\lambda(t;X_0,X_1)\mid X_t=z]}.
    \label{eq:weighted_minimizer}
\end{equation}
In particular:
(i) if $\lambda$ depends on $t$ only, then $v_\lambda=\vstar$;
(ii) for the importance-corrected weight $\lambda=q_\phi\,w=\refdens$, $v_\lambda=\vstar$;
(iii) for the uncorrected weight $\lambda=q_\phi$, $v_\lambda$ differs from $\vstar$ in general.
\end{proposition}

\begin{proof}
By Fubini's theorem and conditioning on $X_t$,
\[
    \mathcal L_\lambda(v)
    =
    \int_0^1\!\!\int_{\R^d}
    \rho_t(z)\,
    \E\!\left[
        \lambda(t;X_0,X_1)\,\|v(z,t)-U_t\|_2^2
        \,\middle|\,
        X_t=z
    \right]
    \dd z\,\dd t .
\]
The integrand depends on $v$ only through the single value $v(z,t)$, so the objective is minimized pointwise. For fixed $(z,t)$, the function $u\mapsto\E[\lambda\|u-U_t\|_2^2\mid X_t=z]$ is a strictly convex quadratic, since $\E[\lambda\mid X_t=z]>0$, with gradient $2\bigl(u\,\E[\lambda\mid X_t=z]-\E[\lambda U_t\mid X_t=z]\bigr)$. Setting this to zero gives \eqref{eq:weighted_minimizer}. If $\lambda$ depends on $t$ only, it is constant given $X_t=z$ and cancels from the ratio, which proves (i); (ii) is the special case $\lambda=\refdens$; and (iii) holds because $q_\phi(t\mid X_0,X_1)$ generally varies across the pairs that pass through $(z,t)$.
\end{proof}

\paragraph{Consequence for the generated distribution.}
Flow matching works because $\vstar$ is the field whose flow reproduces the interpolation marginals: as shown in the proof of Proposition~\ref{prop:disp_acc_relation}, $\rho_t$ satisfies the continuity equation with velocity $\vstar$, so that, under standard uniqueness conditions for this equation, the inference ODE \eqref{eq:inference_ode} driven by $\vstar$ transports $p_0$ through $\rho_t$ to $\rho_1=p_1$. Replacing $\vstar$ by $v_{q}$, which generally differs from it on a set of positive $\rho_t$-measure, breaks this property: pairs favoured by the proposal pull the field towards their own directions, and the distribution transported to $t=1$ generally differs from $p_1$. This bias is present at the population level, and hence persists even with unlimited data and model capacity.

\paragraph{An illustration.}
Return to the two-path example of Appendix~\ref{app:dispersion_illustration}, and suppose that at $t=\tfrac12$ the proposal of pair A assigns twice the density assigned by the proposal of pair B, $q_\phi(\tfrac12\mid\mathrm A)=2\,q_\phi(\tfrac12\mid\mathrm B)$. By \eqref{eq:weighted_minimizer}, the uncorrected minimizer at the origin is
\[
    v_q(0,\tfrac12)
    =
    \frac{2\,U^{\mathrm A}+U^{\mathrm B}}{3}
    =
    \bigl(\tfrac43,\tfrac23\bigr)^\top
    \neq
    (1,1)^\top
    =
    \vstar(0,\tfrac12),
\]
so the learned flow at the crossing is tilted towards the target of pair A. With the correction, the effective weight of each pair becomes $q_\phi\cdot\refdens/q_\phi=\refdens(\tfrac12)$, which is common to both pairs and cancels, recovering $\vstar$. In this discrete example the crossing occurs at a single instant; in continuous settings, paths overlap over regions of positive measure, and the tilt persists and alters the transported distribution.

\paragraph{Why global schedules do not require correction.}
If the proposal depends on $t$ only, case~(i) of Proposition~\ref{prop:weighted_minimizer} applies: the weight is common to every pair passing through $(z,t)$, cancels, and leaves the population minimizer at $\vstar$. Non-uniform global schedules, such as logit-normal or U-shaped timestep distributions \citep{lee2024improvingrf}, therefore change only how errors at different times are traded off under finite model capacity, not the population target; this is why they are commonly used without reweighting. Pair-conditioning removes this protection. Precisely because $q_\phi(t\mid x_0,x_1)$ adapts to the individual pair, which is the defining feature of \revg{pair-conditioned adaptive} collocation, importance correction becomes essential rather than optional.

\paragraph{Further consequences of omitting the correction.}
Two further difficulties arise. First, the objective becomes a moving target: $q_\phi$ is constructed from the current model, so $\widetilde{\mathcal L}_q$ changes whenever the proposal is updated, and training pursues an objective that it is itself reshaping, which may reinforce its own concentration on particular regions. Secondly, the theory of Sections~\ref{sec:method} and~\ref{sec:optimal_q} no longer applies: Theorem~\ref{thm:importance}, the oracle proposals of Propositions~\ref{prop:loss_optimal_q} and~\ref{prop:grad_optimal_q}, and the $\chi^2$ characterization of Proposition~\ref{prop:proxy_variance} all concern the more efficient estimation of a fixed integral. Without the correction there is no fixed integral, and collocation ceases to be a computational choice and becomes a modelling choice.

\paragraph{The cost of the correction.}
The importance weights $\refdens/q_\phi$ add variance: the estimator remains unbiased but may be noisier, particularly where $q_\phi$ is small relative to $\refdens$. The safe mixture in \eqref{eq:mixture_q} addresses this trade-off, bounding the weights by $1/(1-\eta)$ (Proposition~\ref{prop:bounded_weights}) while preserving unbiasedness. The choice is therefore between two options:
\begin{itemize}[leftmargin=1.5em]
    \item \emph{With the correction}: the same population objective with a different allocation of computation, at the cost of some weight variance, which can be controlled through $\eta$.
    \item \emph{Without the correction}: no weight variance, but a different and generally biased population target. This may occasionally be desirable when emphasis on particular regions is intended, but it then constitutes a deliberate change of objective, as discussed in Section~\ref{sec:quadrature}, and should be presented as such.
\end{itemize}
\color{black}

\color{black}
\section{Variance Inflation under the Safe Mixture}
\label{app:mixture_chi2}

This appendix section derives the $\chi^2$ bound stated at the end of Section~\ref{sec:optimal_q}, shows that it reproduces Proposition~\ref{prop:bounded_weights}(iii), and extends that result to the gradient estimator. Throughout, the source-target pair $\pathx$ is fixed and suppressed from the notation where convenient, and $I_{\theta,\pathx}>0$ and $A_{\theta,\pathx}>0$, so that the oracle proposals \eqref{eq:q_loss_optimal} and \eqref{eq:q_grad_optimal} are defined.

\begin{corollary}[$\chi^2$ bound under the safe mixture]
\label{cor:mixture_chi2}
Let $0\leq\eta<1$, let $q_{\eta,\phi}$ be the mixture proposal \eqref{eq:mixture_q}, and let $q^\star$ denote either the oracle loss-optimal proposal $q^\star_{\mathrm{loss}}(\cdot\mid\pathx)$ in \eqref{eq:q_loss_optimal} or the oracle gradient-optimal proposal $q^\star_{\mathrm{grad}}(\cdot\mid\pathx)$ in \eqref{eq:q_grad_optimal}.
Then
\begin{equation}
    1+\chi^2(q^\star\|q_{\eta,\phi})
    \leq
    \frac{1}{1-\eta}\bigl[1+\chi^2(q^\star\|\refdens)\bigr].
    \label{eq:mixture_chi2_bound}
\end{equation}
Consequently,
\begin{align}
    \E_{T\sim q_{\eta,\phi}}\bigl[\widehat I_{\theta,\pathx}^{\,2}\mid\pathx\bigr]
    &\leq
    \frac{1}{1-\eta}\,
    \E_{T\sim\refdens}\bigl[\ell_{\theta,\pathx}(T)^2\mid\pathx\bigr],
    \label{eq:mixture_loss_moment}
    \\
    \E_{T\sim q_{\eta,\phi}}\bigl[\|\widehat g_{\theta,\pathx}\|_2^2\mid\pathx\bigr]
    &\leq
    \frac{1}{1-\eta}\,
    \E_{T\sim\refdens}\bigl[\|g_{\theta,\pathx}(T)\|_2^2\mid\pathx\bigr].
    \label{eq:mixture_grad_moment}
\end{align}
\end{corollary}

\begin{proof}
The argument rests on three facts.

\emph{Step 1: the $\chi^2$ identity.} For densities $p$ and $q$ on $[0,1]$ with $q>0$ wherever $p>0$, expanding the square in the definition of the $\chi^2$ divergence and using $\int_0^1p\,\dd t=\int_0^1q\,\dd t=1$ gives
\begin{equation*}
    \chi^2(p\|q)
    =
    \int_0^1\Bigl(\frac{p^2}{q}-2p+q\Bigr)\dd t
    =
    \int_0^1\frac{p^2}{q}\,\dd t-1 .
\end{equation*}

\emph{Step 2: the lower bound on the mixture.} As in the proof of Proposition~\ref{prop:bounded_weights}, the adaptive component $\widetilde q_\phi$ is nonnegative, so
\begin{equation*}
    q_{\eta,\phi}
    =
    (1-\eta)\refdens+\eta\,\widetilde q_\phi
    \geq
    (1-\eta)\refdens .
\end{equation*}
This is the same inequality that yields the weight bound \eqref{eq:weight_bound}, since, wherever $\refdens>0$, it is equivalent to $\refdens/q_{\eta,\phi}\leq1/(1-\eta)$.

\emph{Step 3: the oracle support.} Both oracle densities \eqref{eq:q_loss_optimal} and \eqref{eq:q_grad_optimal} contain the factor $\refdens$, so $q^\star=0$ wherever $\refdens=0$.

\emph{The bound \eqref{eq:mixture_chi2_bound}.} By Steps~2 and~3,
\begin{equation*}
    \frac{q^\star(t)^2}{q_{\eta,\phi}(t)}
    \leq
    \frac{q^\star(t)^2}{(1-\eta)\refdens(t)}
    \qquad\text{wherever }\refdens(t)>0,
\end{equation*}
while the left-hand side vanishes wherever $\refdens(t)=0$. Integrating over $[0,1]$ and applying Step~1 on both sides gives
\begin{equation*}
    1+\chi^2(q^\star\|q_{\eta,\phi})
    =
    \int_0^1\frac{q^{\star2}}{q_{\eta,\phi}}\,\dd t
    \leq
    \frac{1}{1-\eta}\int_0^1\frac{q^{\star2}}{\refdens}\,\dd t
    =
    \frac{1}{1-\eta}\bigl[1+\chi^2(q^\star\|\refdens)\bigr],
\end{equation*}
which is \eqref{eq:mixture_chi2_bound}.

\emph{The loss estimator.} By the proof of Proposition~\ref{prop:proxy_variance}, for any admissible proposal $q$,
\begin{equation*}
    \E_{T\sim q}\bigl[\widehat I_{\theta,\pathx}^{\,2}\mid\pathx\bigr]
    =
    I_{\theta,\pathx}^2\bigl[1+\chi^2(q^\star_{\mathrm{loss}}\|q)\bigr].
\end{equation*}
Taking $q^\star=q^\star_{\mathrm{loss}}$ in \eqref{eq:mixture_chi2_bound}, multiplying by $I_{\theta,\pathx}^2$, and applying this identity with $q=q_{\eta,\phi}$ and $q=\refdens$ gives
\begin{equation*}
    \E_{T\sim q_{\eta,\phi}}\bigl[\widehat I_{\theta,\pathx}^{\,2}\mid\pathx\bigr]
    \leq
    \frac{1}{1-\eta}\,
    \E_{T\sim\refdens}\bigl[\widehat I_{\theta,\pathx}^{\,2}\mid\pathx\bigr]
    =
    \frac{1}{1-\eta}\,
    \E_{T\sim\refdens}\bigl[\ell_{\theta,\pathx}(T)^2\mid\pathx\bigr],
\end{equation*}
where the last equality holds because the importance weight equals one under reference sampling. This is \eqref{eq:mixture_loss_moment}.

\emph{The gradient estimator.} By \eqref{eq:gradient_chi2}, for any admissible proposal $q$,
\begin{equation*}
    \E_{T\sim q}\bigl[\|\widehat g_{\theta,\pathx}\|_2^2\mid\pathx\bigr]
    =
    A_{\theta,\pathx}^2\bigl[1+\chi^2(q^\star_{\mathrm{grad}}\|q)\bigr].
\end{equation*}
Taking $q^\star=q^\star_{\mathrm{grad}}$ in \eqref{eq:mixture_chi2_bound}, multiplying by $A_{\theta,\pathx}^2$, and arguing as above gives \eqref{eq:mixture_grad_moment}.
\end{proof}

\paragraph{Relation to Proposition~\ref{prop:bounded_weights}.}
Inequality \eqref{eq:mixture_loss_moment} is exactly Proposition~\ref{prop:bounded_weights}(iii). There it was obtained directly from the weight bound \eqref{eq:weight_bound}; here it follows from the $\chi^2$ characterization of Section~\ref{sec:optimal_q}. Both routes rest on the single inequality $q_{\eta,\phi}\geq(1-\eta)\refdens$ of Step~2. Inequality \eqref{eq:mixture_grad_moment} extends part~(iii) to the gradient estimator, which is the more relevant quantity for stochastic optimization.

\paragraph{Variance.}
For any proposal $q(\cdot\mid\pathx)$ satisfying the relevant support condition, the importance weight cancels the proposal density in the conditional mean of each estimator:
\begin{align*}
    \E_{T\sim q}\bigl[\widehat I_{\theta,\pathx}\mid\pathx\bigr]
    &=
    \int_0^1 q(t\mid\pathx)\,
    \frac{\refdens(t)\,\ell_{\theta,\pathx}(t)}{q(t\mid\pathx)}\,\dd t
    =
    \int_0^1 \refdens(t)\,\ell_{\theta,\pathx}(t)\,\dd t
    =
    I_{\theta,\pathx},
    \\
    \E_{T\sim q}\bigl[\widehat g_{\theta,\pathx}\mid\pathx\bigr]
    &=
    \int_0^1 q(t\mid\pathx)\,
    \frac{\refdens(t)\,g_{\theta,\pathx}(t)}{q(t\mid\pathx)}\,\dd t
    =
    \int_0^1 \refdens(t)\,g_{\theta,\pathx}(t)\,\dd t
    =:
    m_{\theta,\pathx},
\end{align*}
where the integrals may be restricted to the set on which $q(t\mid\pathx)>0$, which by the support condition contains every $t$ at which the integrand is nonzero. Neither $I_{\theta,\pathx}$, defined in \eqref{eq:pair_loss_integral}, nor $m_{\theta,\pathx}$ involves $q$: the proposal changes how the estimator is distributed, but not its mean. Both $q_{\eta,\phi}$, by Proposition~\ref{prop:bounded_weights}(i), and $\refdens$ itself satisfy the support condition, and under $\refdens$ the weight equals one, so the two sampling schemes share the means $I_{\theta,\pathx}$ and $m_{\theta,\pathx}$. Since a variance is a second moment minus a squared mean, subtracting $I_{\theta,\pathx}^2$ from both sides of \eqref{eq:mixture_loss_moment} and using $1/(1-\eta)-1=\eta/(1-\eta)$ gives
\begin{equation*}
    \Var_{T\sim q_{\eta,\phi}}\bigl(\widehat I_{\theta,\pathx}\mid\pathx\bigr)
    \leq
    \Var_{T\sim\refdens}\bigl(\ell_{\theta,\pathx}(T)\mid\pathx\bigr)
    +
    \frac{\eta}{1-\eta}\,
    \E_{T\sim\refdens}\bigl[\ell_{\theta,\pathx}(T)^2\mid\pathx\bigr],
\end{equation*}
and, likewise, subtracting $\|m_{\theta,\pathx}\|_2^2$ from both sides of \eqref{eq:mixture_grad_moment} gives
\begin{equation*}
    \tr\Cov_{T\sim q_{\eta,\phi}}\bigl(\widehat g_{\theta,\pathx}\mid\pathx\bigr)
    \leq
    \tr\Cov_{T\sim\refdens}\bigl(g_{\theta,\pathx}(T)\mid\pathx\bigr)
    +
    \frac{\eta}{1-\eta}\,
    \E_{T\sim\refdens}\bigl[\|g_{\theta,\pathx}(T)\|_2^2\mid\pathx\bigr].
\end{equation*}
Mixing can therefore increase the conditional variance, or the total conditional variance in the gradient case, relative to reference sampling by at most $\eta/(1-\eta)$ times the reference second moment, and this increase vanishes as $\eta\to0$.
\color{black}

\color{black}
\section{Derivation of the Kernel Estimators}
\label{app:kernel_estimators}

This appendix section derives the kernel estimators \eqref{eq:kernel_mean} and \eqref{eq:kernel_cov} from the definitions of $\vstar$ and $\SigU$ in \eqref{eq:mean_cov_recall}. Both follow from a single principle: the conditional distribution of $U_t$ given $X_t=z$ is replaced by a weighted empirical distribution of nearby observed velocities, and its first two moments are read off. Throughout, $K_{\mathrm s}$ and $K_{\mathrm t}$ are nonnegative kernels that integrate to one and are rescaled so that their mass concentrates in neighbourhoods of size $h_{\mathrm s}$ and $h_{\mathrm t}$, for example $K_{\mathrm s}(x)=h_{\mathrm s}^{-d}K(x/h_{\mathrm s})$ and $K_{\mathrm t}(s)=h_{\mathrm t}^{-1}K'(s/h_{\mathrm t})$ for fixed kernels $K$ and $K'$. Each transport sample is obtained by drawing a pair $(X_0^{(i)},X_1^{(i)})\sim\pi$ and, independently, a time $t_i\sim\nu$ from a sampling density $\nu$ on $[0,1]$; then $X_{t_i}^{(i)}=\gamma(t_i;X_0^{(i)},X_1^{(i)})$ is the position of the $i$th path at time $t_i$, and $U_{t_i}^{(i)}=\partial_t\gamma(t_i;X_0^{(i)},X_1^{(i)})$ is its velocity. \rev{If $t_i$ is instead drawn from a pair-dependent proposal $q_i(\cdot\mid X_0^{(i)},X_1^{(i)})$, as under adaptive collocation, multiplying each kernel weight by the importance weight $\refdens(t_i)/q_i(t_i\mid X_0^{(i)},X_1^{(i)})$ of \eqref{eq:importance_weight_intro} restores this setting with $\nu=\refdens$, and the derivation below applies unchanged (Section~\ref{sec:criticality}).} We write $f(x,s)$ for the joint density of the position-time pair $(X_{t_i}^{(i)},t_i)$, and abbreviate $X^{(i)}:=X_{t_i}^{(i)}$ and $U^{(i)}:=U_{t_i}^{(i)}$.

\paragraph{Step 1: the difficulty.}
Both target quantities are conditional expectations of the form $\E[g(U_t)\mid X_t=z]$, with $g(u)=u$ for the mean and $g(u)=uu^\top$ for the second moment. In a continuous state space the conditioning event $\{X_t=z\}$ has probability zero, so almost surely no sample satisfies $X^{(i)}=z$ exactly, and the conditional expectation cannot be estimated by averaging over the samples that meet the condition.

\paragraph{Step 2: localization.}
For a function $g$ with finite expectation, let
\begin{equation*}
    m_g(x,s):=\E_{U^{(i)}\mid X^{(i)}=x,\,t_i=s}\bigl[g(U^{(i)})\bigr],
\end{equation*}
the conditional mean of $g(U^{(i)})$ given that the sample is at position $x$ at time $s$; since $t_i$ is drawn independently of the pair, $m_g(z,t)=\E[g(U_t)\mid X_t=z]$ is precisely the quantity of interest. Here and below, a subscript $U^{(i)}\mid X^{(i)},t_i$ indicates an expectation over the conditional distribution of the velocity given the position-time pair; since $U^{(i)}$ is determined by the source-target pair and $t_i$, this randomness stems from the pairs $(X_0^{(i)},X_1^{(i)})\sim\pi$ whose paths are at $X^{(i)}$ at time $t_i$. A subscript $(X^{(i)},t_i)\sim f$ indicates an expectation over the position-time pair, and an unsubscripted $\E$ denotes the expectation over the full sampling distribution, $(X_0^{(i)},X_1^{(i)})\sim\pi$ and $t_i\sim\nu$. Write $\omega^{(i)}:=\omega_i(z,t)=K_{\mathrm s}(X^{(i)}-z)K_{\mathrm t}(t_i-t)$ for the weight in \eqref{eq:kernel_weights}. Since $\omega^{(i)}$ depends on the sample only through $(X^{(i)},t_i)$, conditioning on that pair gives
\begin{align*}
    \E\bigl[\omega^{(i)} g(U^{(i)})\bigr]
    &\overset{\text{(a)}}{=}
    \E_{(X^{(i)},t_i)\sim f}\Bigl[\,
        \E_{U^{(i)}\mid X^{(i)},t_i}\bigl[\omega^{(i)} g(U^{(i)})\bigr]
    \Bigr]
    \\
    &\overset{\text{(b)}}{=}
    \E_{(X^{(i)},t_i)\sim f}\Bigl[\,
        \omega^{(i)}\,
        \E_{U^{(i)}\mid X^{(i)},t_i}\bigl[g(U^{(i)})\bigr]
    \Bigr]
    \\
    &\overset{\text{(c)}}{=}
    \E_{(X^{(i)},t_i)\sim f}\bigl[\omega^{(i)}\, m_g(X^{(i)},t_i)\bigr]
    \\
    &\overset{\text{(d)}}{=}
    \int_0^1\!\!\int_{\R^d}
    K_{\mathrm s}(x-z)\,K_{\mathrm t}(s-t)\,
    m_g(x,s)\,f(x,s)
    \,\dd x\,\dd s .
\end{align*}
Step~(a) is the tower property: the expectation over the full sampling distribution is computed by first averaging over the velocity given the position-time pair, and then over that pair. In step~(b), $\omega^{(i)}$ is fixed once $(X^{(i)},t_i)$ is given, since it is a function of that pair alone, so it can be taken outside the inner expectation. Step~(c) recognizes the remaining inner expectation as $m_g(X^{(i)},t_i)$, by definition. Step~(d) writes the outer expectation as an integral against the joint density $f$ of $(X^{(i)},t_i)$, with $\omega^{(i)}$ evaluated at $(x,s)$. All these expectations are finite when the kernels are bounded and $\E\|g(U^{(i)})\|<\infty$.
As $h_{\mathrm s},h_{\mathrm t}\to0$, the kernel product places unit mass in ever smaller neighbourhoods of $(z,t)$, so the right-hand side converges to $m_g(z,t)f(z,t)$, provided $m_g f$ is continuous at $(z,t)$. Taking $g\equiv1$ gives $\E[\omega^{(i)}]\to f(z,t)$. Hence, whenever $f(z,t)>0$,
\begin{equation}
    \E[g(U_t)\mid X_t=z]
    =
    \lim_{h_{\mathrm s},h_{\mathrm t}\to0}
    \frac{\E\bigl[\omega^{(i)} g(U^{(i)})\bigr]}
         {\E\bigl[\omega^{(i)}\bigr]}.
    \label{eq:kernel_ratio}
\end{equation}
The conditional expectation, defined through an event of probability zero, is thus the limit of a ratio of two ordinary expectations, each of which can be estimated from samples.

\paragraph{Step 3: the sample analogue.}
Fix small bandwidths and replace both expectations in \eqref{eq:kernel_ratio} by sample averages over the $M$ observations. The common factor $1/M$ cancels, giving
\begin{equation*}
    \widehat\E[g(U_t)\mid X_t=z]
    =
    \frac{\sum_{i=1}^M\omega_i(z,t)\,g(U^{(i)})}
         {\sum_{k=1}^M\omega_k(z,t)}
    =
    \sum_{i=1}^M\bar\omega_i\,g(U^{(i)}),
\end{equation*}
with normalized weights
\begin{equation*}
    \bar\omega_i:=\frac{\omega_i(z,t)}{\sum_{k=1}^M\omega_k(z,t)}.
\end{equation*}
This requires $\sum_k\omega_k(z,t)>0$, that is, at least one observation in the neighbourhood of $(z,t)$. The normalized weights $\bar\omega_i$ are nonnegative and sum to one, so they define a probability distribution
\begin{equation*}
    \widehat P_{z,t}
    =
    \sum_{i=1}^M\bar\omega_i\,\delta_{U^{(i)}}
\end{equation*}
on $\R^d$: the weighted empirical distribution of the velocities observed near $(z,t)$, which approximates the conditional distribution of $U_t$ given $X_t=z$. Each estimator below is a moment of $\widehat P_{z,t}$.

\paragraph{Step 4: the mean.}
Taking $g(u)=u$ gives
\begin{equation*}
    \widehat v(z,t)
    =
    \sum_{i=1}^M\bar\omega_i\,U^{(i)}
    =
    \frac{\sum_i\omega_i(z,t)\,U^{(i)}}{\sum_i\omega_i(z,t)},
\end{equation*}
which is \eqref{eq:kernel_mean}. Equivalently, $\widehat v(z,t)$ solves the locally weighted least-squares problem
\begin{equation*}
    \widehat v(z,t)
    =
    \arg\min_{c\in\R^d}
    \sum_{i=1}^M\omega_i(z,t)\,\|U^{(i)}-c\|_2^2,
\end{equation*}
since setting the gradient $-2\sum_i\omega_i(z,t)(U^{(i)}-c)$ to zero yields the same expression. This is the Nadaraya--Watson, or local-constant, regression estimator \citep{nadaraya1964estimating,watson1964smooth}, and it is the empirical counterpart of Theorem~\ref{thm:risk_decomp}, by which $\vstar$ minimizes the squared regression loss.

\paragraph{Step 5: the covariance.}
Expanding the definition of the conditional covariance and using $\E[U_t\mid X_t=z]=\vstar(z,t)$ gives
\begin{align*}
    \SigU(z,t)
    &=
    \E\!\left[(U_t-\vstar)(U_t-\vstar)^\top\,\middle|\,X_t=z\right]
    \\
    &=
    \E[U_tU_t^\top\mid X_t=z]
    -\E[U_t\mid X_t=z]\,\vstar{}^\top
    -\vstar\,\E[U_t\mid X_t=z]^\top
    +\vstar\vstar{}^\top
    \\
    &=
    \E[U_tU_t^\top\mid X_t=z]-\vstar\vstar{}^\top,
\end{align*}
where $\vstar=\vstar(z,t)$. Applying Step~3 entrywise with $g(u)=uu^\top$ estimates the second moment by $\widehat S(z,t):=\sum_i\bar\omega_i\,U^{(i)}U^{(i)\top}$, and replacing $\vstar$ by $\widehat v$ gives the plug-in estimator
\begin{equation}
    \widehat\Sigma_U(z,t)
    =
    \widehat S(z,t)-\widehat v(z,t)\,\widehat v(z,t)^\top .
    \label{eq:kernel_cov_raw}
\end{equation}
This coincides with the centred form \eqref{eq:kernel_cov}. Indeed, expanding the centred sum and abbreviating $\widehat v=\widehat v(z,t)$,
\begin{align*}
    &\sum_{i=1}^M\bar\omega_i\bigl(U^{(i)}-\widehat v\bigr)\bigl(U^{(i)}-\widehat v\bigr)^\top
    \\
    &\qquad=
    \sum_i\bar\omega_i\,U^{(i)}U^{(i)\top}
    -\Bigl(\sum_i\bar\omega_i\,U^{(i)}\Bigr)\widehat v^\top
    -\widehat v\Bigl(\sum_i\bar\omega_i\,U^{(i)}\Bigr)^\top
    +\Bigl(\sum_i\bar\omega_i\Bigr)\widehat v\,\widehat v^\top
    \\
    &\qquad=
    \widehat S
    -\widehat v\,\widehat v^\top
    -\widehat v\,\widehat v^\top
    +\widehat v\,\widehat v^\top
    =
    \widehat S-\widehat v\,\widehat v^\top,
\end{align*}
where the second equality uses $\sum_i\bar\omega_i U^{(i)}=\widehat v$ and $\sum_i\bar\omega_i=1$. Multiplying the numerator and denominator by $\sum_k\omega_k(z,t)$ recovers \eqref{eq:kernel_cov} exactly. Thus $\widehat\Sigma_U(z,t)$ is the covariance matrix of the weighted empirical distribution $\widehat P_{z,t}$, just as $\widehat v(z,t)$ is its mean. The two forms are algebraically equal, but the centred form \eqref{eq:kernel_cov} is preferable numerically, because \eqref{eq:kernel_cov_raw} subtracts two nearly equal matrices when $\|\widehat v\|_2^2$ is large relative to the dispersion.

\paragraph{Step 6: properties.}
Four properties follow directly.
\begin{enumerate}[label=(\alph*),leftmargin=1.8em]
    \item \emph{Positive semidefiniteness.} For any $a\in\R^d$, $a^\top\widehat\Sigma_U(z,t)\,a=\sum_i\bar\omega_i\bigl(a^\top(U^{(i)}-\widehat v)\bigr)^2\geq0$. The estimate is therefore a valid covariance matrix, and its trace is nonnegative, as required of criticality scores in Section~\ref{sec:intro}.
    \item \emph{The scalar score.} By linearity of the trace and $\tr(aa^\top)=\|a\|_2^2$,
    \begin{equation*}
        \tr\widehat\Sigma_U(z,t)
        =
        \sum_{i=1}^M\bar\omega_i\,\|U^{(i)}-\widehat v(z,t)\|_2^2
        =
        \sum_{i=1}^M\bar\omega_i\,\|U^{(i)}\|_2^2-\|\widehat v(z,t)\|_2^2 .
    \end{equation*}
    The score $\crit_{\mathrm{var}}$ can therefore be estimated from weighted squared deviations with $O(d)$ memory per query point, without forming the $d\times d$ matrix, as noted in Section~\ref{sec:criticality}.
    \item \emph{Effective sample size and finite-sample correction.} Suppose that the observations near $(z,t)$ are approximately independent draws from the conditional distribution of $U_t$ given $X_t=z$, and treat the weights as fixed. Then $\Cov(\widehat v)=\sum_i\bar\omega_i^2\,\SigU=\SigU/n_{\mathrm{eff}}$, where $n_{\mathrm{eff}}:=1/\sum_i\bar\omega_i^2$ is the effective local sample size; this is the weighted analogue of \eqref{eq:sample_mean_cov}. A direct calculation then gives $\E[\widehat\Sigma_U]=\SigU-\Cov(\widehat v)=(1-1/n_{\mathrm{eff}})\,\SigU$, so $\widehat\Sigma_U$ slightly underestimates $\SigU$, as the uncorrected sample variance does. Dividing by $1-\sum_i\bar\omega_i^2$ removes this bias, and a small $n_{\mathrm{eff}}$ signals that the local estimate is unreliable.
    \item \emph{Bandwidth trade-off.} Small bandwidths reduce the localization error in \eqref{eq:kernel_ratio} but leave few effective observations, increasing variance. Large bandwidths increase $n_{\mathrm{eff}}$ but pool velocities from regions where $\vstar$ itself differs; by the law of total covariance, $\widehat\Sigma_U$ then also absorbs the spread of $\vstar$ across the neighbourhood, so that variation of the mean field is counted as directional dispersion. In high-dimensional state spaces, neighbourhoods of fixed size contain few observations, which is the difficulty noted in Section~\ref{sec:limitations}.
\end{enumerate}
\color{black}

\color{black}
\section{Catalogue of Criticality Scores}
\label{app:criticality}

This appendix section collects the criticality scores of Section~\ref{sec:criticality} in one place, in the order in which they are introduced there, states for each what it measures and what it requires, and adds three auxiliary signals that are not used in the main text. All scores are non-negative, as \eqref{eq:q_criticality} requires. Space-time scores $\crit(z,t)$ enter the proposal through their pair-conditioned version $\crit(\gamma(t;x_0,x_1),t)$, whereas the loss and gradient scores depend on the pair itself. None of the scores needs to be evaluated exactly: each may be estimated from cached observations, moving averages, a learned critic, or coarse candidate probes. As in Section~\ref{sec:criticality}, the scores serve two purposes. The scores $\crit_{\mathrm{var}}$, $\crit_{\mathrm{loss}}$, and $\crit_{\mathrm{grad}}$ target the variance of the training estimator; a score lowers this variance exactly when the induced proposal is closer than $\refdens$ to the relevant oracle in the $\chi^2$ sense (Proposition~\ref{prop:proxy_variance}), which no score guarantees by itself. The scores $\crit_{\mathrm{acc}}$, $\crit_{\Delta v}$, $\crit_{\mathrm{curv}}$, $\crit_{\mathrm{sens}}$, and $\crit_{\mathrm{LTE}}$ instead concentrate evaluations where inference is hardest, so that the learned field is estimated more precisely there under a finite budget. Under importance correction, neither group changes the weight that a region receives in the objective (Section~\ref{sec:role_of_q}).

\subsection{Directional dispersion}

The score $\crit_{\mathrm{var}}(z,t)=\tr\SigU(z,t)$ in \eqref{eq:c_var} measures how strongly the conditional velocities of all paths passing through $(z,t)$ disagree. It is a property of the coupling $\pi$ and the path $\gamma$, not of the learned field, so it requires no evaluation of $v_\theta$. It must, however, be estimated locally, for example by the kernel estimator \eqref{eq:kernel_cov}, whose trace can be computed with $O(d)$ memory per query point (Appendix~\ref{app:kernel_estimators}), or by a learned critic $c_\psi$ of the residual, whose target is dominated by $\tr\SigU$ once the model error is small (Theorem~\ref{thm:risk_decomp}). A large value may indicate either estimation difficulty or an ill-suited coupling or path (Section~\ref{sec:two_meanings}).

\subsection{Material acceleration and its finite-difference proxy}

The score $\crit_{\mathrm{acc}}(z,t)=\|a_\theta(z,t)\|_2=\|\partial_tv_\theta+J_{v_\theta}v_\theta\|_2$ in \eqref{eq:c_acc} is the rate at which the velocity changes along the trajectory of the learned ODE through $(z,t)$. It requires one Jacobian-vector product of $v_\theta$ in the space-time direction $(v_\theta,1)$. The finite-difference proxy $\crit_{\Delta v}(z_t,t;h)$ in \eqref{eq:c_deltav}, in which $z_{t+h}$ is obtained by advancing the learned ODE from $z_t$, satisfies $\crit_{\Delta v}=\crit_{\mathrm{acc}}(z_t,t)+O(h)$ when $v_\theta$ is twice continuously differentiable, and requires two evaluations of $v_\theta$ and a short ODE step.

\subsection{Curvature}

The score $\crit_{\mathrm{curv}}$ in \eqref{eq:c_curv} retains only the component of $a_\theta$ perpendicular to the velocity. For $\delta=0$ it equals the classical curvature $\|a_\perp\|_2/\|v\|_2^2=1/R$ of the learned trajectory, which depends on the shape of the path but not on the speed at which it is traversed. For $\delta>0$ the projector \eqref{eq:orthogonal_projection} is only approximately orthogonal, and the score remains bounded where the speed is small. It requires $v_\theta$ and $a_\theta$, and hence the same Jacobian-vector product as $\crit_{\mathrm{acc}}$.

\subsection{Local sensitivity}

The score $\crit_{\mathrm{sens}}$ in \eqref{eq:c_sens} bounds the rate at which nearby trajectories of the learned ODE can separate (Section~\ref{sec:sensitivity}). A large Jacobian norm is necessary but not sufficient for such amplification: it may also reflect strong contraction, which damps perturbations in the exact flow but forces small steps on explicit solvers, or rapid rotation. The logarithmic norm $\mu(J_{v_\theta})$ and the extreme eigenvalues of $J_{v_\theta}$ distinguish these cases, so the score is a conservative proxy rather than a diagnosis. Since $\|J\|_{\mathrm{op}}\leq\|J\|_{\mathrm F}\leq\sqrt d\,\|J\|_{\mathrm{op}}$, the Frobenius version grows with the dimension and should be normalized before scores are combined. Both norms can be estimated from Jacobian-vector and vector-Jacobian products, or from finite differences, without forming the $d\times d$ Jacobian.

\subsection{Embedded local truncation error}

The score $\crit_{\mathrm{LTE}}$ in \eqref{eq:c_lte} satisfies $\crit_{\mathrm{LTE}}=\tfrac12h^2\|a_\theta(z_t,t)\|_2+O(h^3)$ and estimates, to leading order, the local error of the Euler step rather than that of the Heun step (Section~\ref{sec:criticality}). More generally, for an embedded pair of one-step methods of orders $p$ and $p+1$, the difference between their updates estimates the local error of the lower-order method, which is of order $h^{p+1}$. Because such indicators scale with a power of $h$, the same step size, preferably that of the intended inference solver, should be used at all locations being compared. The score requires two evaluations of $v_\theta$.

\subsection{Loss and gradient}

The scores $\crit_{\mathrm{loss}}$ and $\crit_{\mathrm{grad}}$ in \eqref{eq:loss_grad_scores} depend on the conditional velocity of the particular pair, and not only on its location. With $\alpha=1$ in \eqref{eq:q_generic}, the induced proposals tend to the oracle proposals \eqref{eq:q_loss_optimal} and \eqref{eq:q_grad_optimal} as $\eps\to0$. Their exact values are available only after the model has been evaluated at a candidate time, at the cost of one forward pass per candidate, and for $\crit_{\mathrm{grad}}$ also one per-sample backward pass. Probed values must be extended to a density on the whole of $[0,1]$, so that the support condition \eqref{eq:support_condition} holds; alternatively, they may be replaced by pre-collocation estimates such as cached values, moving averages, or a learned critic, which predicts the conditional mean of $\ell_\theta$ at $(z,t)$ rather than the residual of the particular pair.

\subsection{Combining scores}

Several scores may be combined through the composite scores \eqref{eq:combined_criticality} and \eqref{eq:augmented_criticality}, after each has been placed on a comparable non-negative scale, for example by division by a running mean or maximum computed from information available before $T$ is drawn. Rescaling a score by $c>0$ is equivalent to replacing $\eps$ by $\eps/c$ in \eqref{eq:q_generic}, so $\eps$ should be chosen relative to the normalized scale. Setting all but one weight to zero recovers a single-score proposal, and the resulting adaptive proposal is mixed with the reference density through \eqref{eq:mixture_q} (Section~\ref{sec:algorithm}).

\subsection{Auxiliary signals not used in the main text}

\paragraph{Density geometry.}
Where the score\footnote{See, for example, the work on classification via
score-based generative modelling \citep{huang2022SBGM}.} $\nabla_z\log\rho_t$ of the interpolation density is available, the quantities $\|\nabla_z\log\rho_t(z)\|_2$ and $\|\nabla_z^2\log\rho_t(z)\|_{\mathrm F}$ indicate where the density changes rapidly or its logarithm is strongly curved. For a standard Gaussian source, the independent coupling, and straight paths, the score follows from the mean velocity, $\nabla_z\log\rho_t(z)=(t\,\vstar(z,t)-z)/(1-t)$ for $t<1$, and can therefore be approximated from $v_\theta$ at no extra cost. These quantities describe the geometry of the density rather than transport difficulty, and they have no direct relation to the oracle allocations of Section~\ref{sec:optimal_q}; they are therefore optional auxiliary signals. The density $\rho_t$ is the relevant one here, because pair-conditioned scores are evaluated at interpolation states; it coincides with the density $p_t$ of generated states only when $v_\theta=\vstar$.

\paragraph{Constraint defect.}
Suppose that every conditional path satisfies an equality constraint \eqref{eq:path_constraint}, as in Section~\ref{sec:levels}. The constraint itself then vanishes at every interpolation state and carries no information there. Every conditional velocity, however, satisfies the tangency condition \eqref{eq:tangent_constraint}, which is linear in the velocity, so taking the conditional expectation given $X_t=z$ shows that $\vstar$ satisfies it as well wherever $\rho_t(z)>0$. The defect
\begin{equation*}
    \crit_{\mathrm{cons}}(z,t)
    :=
    \bigl\|J_c(z,t)\,v_\theta(z,t)+\partial_tc(z,t)\bigr\|_2
\end{equation*}
therefore vanishes at $v_\theta=\vstar$ and measures how far the learned field fails to keep generated trajectories on the constraint set. It requires one Jacobian-vector product of $c$. Like $\crit_{\mathrm{loss}}$, it reflects model error, here in the directions normal to the constraint set, rather than transport difficulty, and it is expected to decrease as training proceeds.

\paragraph{Pair-level difficulty.}
A score that depends only on the pair, such as $d_\pi(x_0,x_1)=\|x_1-x_0\|_2$ or a learned estimate of trajectory complexity, is not a temporal criticality signal. A factor $d_\pi(x_0,x_1)$ multiplying the unnormalized proposal cancels upon normalization over time, and an additive term, as in $[\eps+d_\pi+\crit]^\alpha$, acts only as a pair-dependent $\eps$ that flattens the proposal. Pair-level difficulty belongs instead to the distribution of pairs: one may draw pairs from a training distribution $\pi_{\mathrm{train}}$ that favours difficult pairs, with $\pi_{\mathrm{train}}>0$ wherever $\pi>0$, provided each pair is weighted by $\dd\pi/\dd\pi_{\mathrm{train}}$. Without this weight, the population objective is that of \eqref{eq:fm_objective_intro} with the pair-dependent weight $\lambda=\dd\pi_{\mathrm{train}}/\dd\pi$, whose minimizer generally differs from $\vstar$ by Proposition~\ref{prop:weighted_minimizer}. With it, the two levels combine: each evaluation carries the weight $(\dd\pi/\dd\pi_{\mathrm{train}})\cdot\refdens/q_\phi$, and the reference objective is preserved.
\color{black}

\color{black}
\section{From Gradient Variance to Training Cost}
\label{app:sgd_cost}

This appendix section states and proves the result summarized in Remark~\ref{rem:sgd_cost}. It combines a standard analysis of stochastic gradient descent on smooth non-convex objectives \citep{ghadimi2013stochastic,bottou2018optimization} with the variance characterization of Section~\ref{sec:optimal_q}, and so makes explicit how the choice of proposal affects the cost of training.

\paragraph{Setting.}
Write $\mathcal L:=\mathcal L_{\mathrm{FM}}$ for the reference objective \eqref{eq:fm_objective_intro}. Training uses the iteration
\begin{equation*}
    \theta_{k+1}=\theta_k-\varrho\,\widehat G_k,
    \qquad
    \widehat G_k
    =
    \frac1B\sum_{b=1}^B
    w\bigl(T^{(b)},\pathx^{(b)}\bigr)\,
    \nabla_\theta\ell_{\theta}\bigl(T^{(b)};\pathx^{(b)}\bigr)\Big|_{\theta=\theta_k},
\end{equation*}
with step size $\varrho>0$. Let $\mathcal F_k$ collect everything determined before the $k$th minibatch is drawn, including $\theta_k$ and the proposal $q_k$ used at that iteration. For a fixed $\theta$ and proposal $q$, write
\begin{equation*}
    Y_{\theta,q}:=w(T,\pathx)\,\nabla_\theta\ell_\theta(T;\pathx),
    \qquad
    \pathx\sim\pi,\quad T\mid\pathx\sim q(\cdot\mid\pathx),
\end{equation*}
for a single weighted per-sample gradient, and $v_q(\theta):=\tr\Cov(Y_{\theta,q})$ for its total variance.

\begin{proposition}[Training cost under a given proposal]
\label{prop:sgd_cost}
Assume the following.
\begin{enumerate}[label=(A\arabic*),leftmargin=2.2em]
    \item \emph{Smoothness.} $\mathcal L$ is bounded below and $\Lambda$-smooth: $\|\nabla\mathcal L(\theta)-\nabla\mathcal L(\theta')\|_2\leq\Lambda\|\theta-\theta'\|_2$ for all $\theta,\theta'$, and $\nabla\mathcal L(\theta)=\E[Y_{\theta,\refdens}]$.
    \item \emph{Sampling.} Conditionally on $\mathcal F_k$, the pairs $\pathx^{(1)},\ldots,\pathx^{(B)}$ are independent draws from $\pi$, each time $T^{(b)}$ is drawn independently from $q_k(\cdot\mid\pathx^{(b)})$, and $q_k$ satisfies the support condition of Proposition~\ref{prop:grad_optimal_q}, so that $q_k(t\mid\pathx)>0$ wherever $\refdens(t)\|g_{\theta_k,\pathx}(t)\|_2>0$.
    \item \emph{Bounded variance.} $v_{q_k}(\theta_k)\leq\sigma^2$ for all $k$.
\end{enumerate}
Let $D_0:=\mathcal L(\theta_0)-\inf_\theta\mathcal L(\theta)$ denote the initial optimality gap, and let \rev{$K\geq1$ denote the number of training iterations, so that $\theta_0,\ldots,\theta_{K-1}$ are the iterates produced before the $K$th update. The left-hand side of \eqref{eq:sgd_bound} below is the average of $\E\|\nabla\mathcal L(\theta_k)\|_2^2$ over these iterates; equivalently, it equals $\E\|\nabla\mathcal L(\theta_{\hat k})\|_2^2$ for an iterate $\theta_{\hat k}$ whose index $\hat k$ is drawn uniformly from $\{0,\ldots,K-1\}$, independently of the training run, so a bound on it guarantees that such a randomly selected iterate is approximately stationary.} Then:
\begin{enumerate}[label=(\roman*),leftmargin=1.8em]
    \item for $0<\varrho\leq1/\Lambda$, and every $K\geq1$,
    \begin{equation}
        \frac1K\sum_{k=0}^{K-1}\E\bigl\|\nabla\mathcal L(\theta_k)\bigr\|_2^2
        \leq
        \frac{2D_0}{\varrho K}+\frac{\Lambda\varrho\,\sigma^2}{B};
        \label{eq:sgd_bound}
    \end{equation}
    \item for any $\epsilon>0$, the step size $\varrho=\min\{1/\Lambda,\;B\epsilon/(2\Lambda\sigma^2)\}$ makes the left-hand side of \eqref{eq:sgd_bound} at most $\epsilon$ whenever
    \begin{equation}
        K
        \geq
        \frac{4\Lambda D_0}{\epsilon}
        +
        \frac{8\Lambda D_0\,\sigma^2}{B\,\epsilon^2};
        \label{eq:sgd_iterations}
    \end{equation}
    \item for every $\theta$ and every proposal $q$ satisfying the support condition in (A2),
    \begin{equation}
        v_q(\theta)
        =
        \underbrace{\tr\Cov_{\pathx\sim\pi}\bigl(m_{\theta,\pathx}\bigr)}_{=:\,\sigma^2_{\mathrm{pair}}(\theta)}
        +
        \E_{\pathx\sim\pi}\Bigl[
            A_{\theta,\pathx}^2\bigl(1+\chi^2(q^\star_{\mathrm{grad}}(\cdot\mid\pathx)\,\|\,q(\cdot\mid\pathx))\bigr)
            -\|m_{\theta,\pathx}\|_2^2
        \Bigr],
        \label{eq:variance_split}
    \end{equation}
    where $m_{\theta,\pathx}=\int_0^1\refdens(t)\,g_{\theta,\pathx}(t)\,\dd t$, $A_{\theta,\pathx}$ is defined in \eqref{eq:gradient_norm_integral}, and the bracket is taken to be zero for pairs with $A_{\theta,\pathx}=0$. The first term does not depend on $q$. The second is non-negative, and is minimized, pair by pair, by $q=q^\star_{\mathrm{grad}}$.
\end{enumerate}
\end{proposition}

\begin{proof}
\emph{Step 1: conditional mean and variance of the minibatch gradient.} By (A2) and the conditional-mean identity in Appendix~\ref{app:mixture_chi2}, each summand of $\widehat G_k$ has conditional mean $\E_{\pathx\sim\pi}[m_{\theta_k,\pathx}]$ given $\mathcal F_k$, whatever the proposal $q_k$. Applying the same identity with $q=\refdens$ and (A1) identifies this mean as $\nabla\mathcal L(\theta_k)$. Since the $B$ summands are conditionally independent and identically distributed, each with total variance $v_{q_k}(\theta_k)$,
\begin{equation*}
    \E\bigl[\widehat G_k\mid\mathcal F_k\bigr]=\nabla\mathcal L(\theta_k),
    \qquad
    \E\bigl[\|\widehat G_k-\nabla\mathcal L(\theta_k)\|_2^2\mid\mathcal F_k\bigr]
    =
    \frac{v_{q_k}(\theta_k)}{B}
    \leq
    \frac{\sigma^2}{B},
\end{equation*}
by (A3). Consequently,
\begin{equation*}
    \E\bigl[\|\widehat G_k\|_2^2\mid\mathcal F_k\bigr]
    =
    \|\nabla\mathcal L(\theta_k)\|_2^2
    +
    \E\bigl[\|\widehat G_k-\nabla\mathcal L(\theta_k)\|_2^2\mid\mathcal F_k\bigr]
    \leq
    \|\nabla\mathcal L(\theta_k)\|_2^2+\frac{\sigma^2}{B},
\end{equation*}
where the cross term vanishes because $\widehat G_k-\nabla\mathcal L(\theta_k)$ has conditional mean zero.

\emph{Step 2: one-step descent.} $\Lambda$-smoothness implies the quadratic upper bound $\mathcal L(\theta')\leq\mathcal L(\theta)+\nabla\mathcal L(\theta)^\top(\theta'-\theta)+\tfrac\Lambda2\|\theta'-\theta\|_2^2$. With $\theta=\theta_k$ and $\theta'=\theta_{k+1}=\theta_k-\varrho\widehat G_k$,
\begin{equation*}
    \mathcal L(\theta_{k+1})
    \leq
    \mathcal L(\theta_k)
    -\varrho\,\nabla\mathcal L(\theta_k)^\top\widehat G_k
    +\frac{\Lambda\varrho^2}{2}\|\widehat G_k\|_2^2 .
\end{equation*}
Taking conditional expectations and using Step~1,
\begin{equation*}
    \E\bigl[\mathcal L(\theta_{k+1})\mid\mathcal F_k\bigr]
    \leq
    \mathcal L(\theta_k)
    -\varrho\Bigl(1-\frac{\Lambda\varrho}{2}\Bigr)\|\nabla\mathcal L(\theta_k)\|_2^2
    +\frac{\Lambda\varrho^2\sigma^2}{2B}
    \leq
    \mathcal L(\theta_k)
    -\frac\varrho2\|\nabla\mathcal L(\theta_k)\|_2^2
    +\frac{\Lambda\varrho^2\sigma^2}{2B},
\end{equation*}
where the last inequality uses $1-\Lambda\varrho/2\geq1/2$ for $\varrho\leq1/\Lambda$.

\emph{Step 3: telescoping, proving (i).} Taking total expectations and summing over $k=0,\ldots,K-1$, the intermediate terms cancel:
\begin{equation*}
    \E\bigl[\mathcal L(\theta_K)\bigr]-\mathcal L(\theta_0)
    \leq
    -\frac\varrho2\sum_{k=0}^{K-1}\E\|\nabla\mathcal L(\theta_k)\|_2^2
    +\frac{K\Lambda\varrho^2\sigma^2}{2B}.
\end{equation*}
Since $\E[\mathcal L(\theta_K)]\geq\inf_\theta\mathcal L(\theta)$, the left-hand side is at least $-D_0$. Rearranging and dividing by $\varrho K/2$ gives \eqref{eq:sgd_bound}.

\emph{Step 4: iteration count, proving (ii).} With $\varrho\leq B\epsilon/(2\Lambda\sigma^2)$, the second term of \eqref{eq:sgd_bound} is at most $\epsilon/2$. The first term is at most $\epsilon/2$ whenever $K\geq4D_0/(\varrho\epsilon)$. Since $1/\varrho=\max\{\Lambda,\,2\Lambda\sigma^2/(B\epsilon)\}$, this holds whenever
\begin{equation*}
    K
    \geq
    \max\Bigl\{\frac{4\Lambda D_0}{\epsilon},\,\frac{8\Lambda D_0\,\sigma^2}{B\epsilon^2}\Bigr\},
\end{equation*}
which is implied by \eqref{eq:sgd_iterations}, because a sum of two non-negative numbers is at least their maximum.

\emph{Step 5: variance decomposition, proving (iii).} Apply the law of total variance, in the form stated in the footnote to Section~\ref{sec:optimal_q}, to $Y_{\theta,q}$ with conditioning variable $\pathx$:
\begin{equation*}
    v_q(\theta)
    =
    \tr\Cov_{\pathx\sim\pi}\bigl(\E[Y_{\theta,q}\mid\pathx]\bigr)
    +
    \E_{\pathx\sim\pi}\bigl[\tr\Cov(Y_{\theta,q}\mid\pathx)\bigr].
\end{equation*}
Given $\pathx$, $Y_{\theta,q}$ is the estimator $\widehat g_{\theta,\pathx}$ of Section~\ref{sec:optimal_q}. Its conditional mean is $m_{\theta,\pathx}$, which does not involve $q$, so the first term is $\sigma^2_{\mathrm{pair}}(\theta)$. Its conditional total variance is its second moment minus $\|m_{\theta,\pathx}\|_2^2$, and by \eqref{eq:gradient_chi2} that second moment equals $A_{\theta,\pathx}^2\bigl(1+\chi^2(q^\star_{\mathrm{grad}}\|q)\bigr)$ whenever $A_{\theta,\pathx}>0$. If $A_{\theta,\pathx}=0$, then $g_{\theta,\pathx}$ vanishes $\refdens$-almost everywhere, so $Y_{\theta,q}=0$ given $\pathx$ and its conditional variance is zero. This gives \eqref{eq:variance_split}. Each bracket is a conditional variance, hence non-negative. Since $\chi^2\geq0$, with equality if and only if the two densities coincide almost everywhere, each bracket is minimized by $q(\cdot\mid\pathx)=q^\star_{\mathrm{grad}}(\cdot\mid\pathx)$, in agreement with Proposition~\ref{prop:grad_optimal_q}.
\end{proof}

\paragraph{Consequences.}
Three conclusions follow, and they are the ones summarized in Remark~\ref{rem:sgd_cost}.
\begin{enumerate}[label=(\alph*),leftmargin=1.8em]
    \item \emph{Cost is proportional to variance in the noise-dominated regime.} When the second term of \eqref{eq:sgd_iterations} dominates, which is the case for small $\epsilon$ or small batches, the sufficient number of iterations, and hence of model evaluations, is proportional to $\sigma^2$. Reducing the per-sample variance by some factor therefore reduces this budget by the same factor, whereas the deterministic term $4\Lambda D_0/\epsilon$ is unaffected by the proposal.
    \item \emph{The saving is limited by the within-pair share.} By \eqref{eq:variance_split}, no proposal can reduce $v_q(\theta)$ below
    \begin{equation*}
        \sigma^2_{\mathrm{pair}}(\theta)
        +
        \E_{\pathx\sim\pi}\bigl[A_{\theta,\pathx}^2-\|m_{\theta,\pathx}\|_2^2\bigr],
    \end{equation*}
    the value attained by the oracle $q^\star_{\mathrm{grad}}$. 
    \color{black}
    This is the minimum attainable variance. The maximum relative variance reduction is therefore $1-v_{q^\star}(\theta)/v_r(\theta)$. This reduction is small when variation across pairs dominates, or when the gradient direction changes substantially along each path (Section~\ref{sec:optimal_q}).
    \color{black}
    \item \emph{The overhead must be paid for.} If constructing the proposal raises the cost of an iteration by a factor $1+c_q$, the total cost in the noise-dominated regime is proportional to $(1+c_q)\,\sigma^2(q)$, against $\sigma^2(\refdens)$ for reference sampling, where $\sigma^2(q)$ denotes the variance bound in (A3) under the proposals used. Adaptive collocation then lowers this sufficient budget only if $(1+c_q)\,\sigma^2(q)<\sigma^2(\refdens)$.
\end{enumerate}

\paragraph{Scope.}
The proposition compares sufficient iteration counts derived from upper bounds, so it indicates how variance translates into cost rather than predicting the cost exactly. Assumption~(A1) is standard in the analysis of stochastic gradient methods but holds for neural networks at best locally. Assumption~(A2) allows the proposal to change between iterations, provided it is fixed before each minibatch is drawn, as in Algorithm~\ref{alg:gacfm}. With minibatch couplings, in which the pairs in a minibatch are not independent, the factor $1/B$ in Step~1 is only approximate. Finally, the bound concerns stationarity of the training objective, not the quality of the generated samples (Section~\ref{sec:limitations}).
\color{black}

\color{black}
\section{Adaptive Mesh Refinement and Stratified Sampling Along One Path}
\label{app:amr}

This appendix section gives a simple construction of the pair-specific temporal meshes of Section~\ref{sec:quadrature}, guided by the criticality scores of Appendix~\ref{app:criticality}, and shows how such a mesh can be used either for deterministic quadrature or for unbiased stratified sampling.

\paragraph{Refinement.}
Fix a source-target pair $\pathx=(x_0,x_1)$ and begin with a coarse partition $0=t_0<t_1<\cdots<t_J=1$, with subintervals $I_j=[t_{j-1},t_j]$. For each subinterval, compute a refinement indicator $e_j\geq0$ that measures how poorly $I_j$ is resolved and that decreases as the subinterval shrinks. Examples are:
\begin{itemize}[leftmargin=1.5em]
    \item the change in the learned velocity along the interpolation path, $e_j=\bigl\|v_\theta(\gamma(t_j;\pathx),t_j)-v_\theta(\gamma(t_{j-1};\pathx),t_{j-1})\bigr\|_2$, which is approximately $|I_j|$ times the rate of change of $v_\theta$ along that path;
    \item an embedded local truncation-error estimate computed with step size $|I_j|$;
    \item a local quadrature-error estimate, such as the difference between the trapezoidal rule on $I_j$ and on its two halves;
    \item a criticality score scaled by the subinterval length, such as $|I_j|\max_{t\in I_j}\crit(\gamma(t;\pathx),t)$ for $\crit=\crit_{\mathrm{var}}$, $\crit_{\mathrm{acc}}$, $\crit_{\mathrm{curv}}$, or $\crit_{\mathrm{sens}}$.
\end{itemize}
An indicator that does not shrink with $|I_j|$, such as the average of a criticality score over $I_j$, would not decrease under bisection, so that refinement would stop only when the budget is exhausted. The first three indicators target the error of integrating along the path; the last concentrates nodes where the learned transport is difficult and, as noted in Section~\ref{sec:quadrature}, need not reduce the quadrature error most efficiently. If $e_j$ exceeds a prescribed tolerance $\mathrm{tol}>0$, the subinterval is bisected at $t_{\mathrm{mid}}=(t_{j-1}+t_j)/2$. The procedure is repeated until every indicator falls below the tolerance or a prescribed evaluation budget is exhausted, after which the nodes are relabelled in increasing order, so that the final mesh is again written $0=t_0<\cdots<t_J=1$, with $J$ now denoting the number of refined subintervals. The resulting mesh is pair-specific and concentrates nodes where the path is statistically, geometrically, or numerically difficult to resolve.

\paragraph{Deterministic quadrature.}
To approximate the pairwise reference integral $I_{\theta,\pathx}$ by \eqref{eq:adaptive_quad}, the nodes must be accompanied by the weights of a valid quadrature rule on the non-uniform mesh. Since $\refdens$ enters through the integrand $f_{\theta,\pathx}=\refdens\,\ell_{\theta,\pathx}$, these are the weights of an ordinary rule with respect to $\dd t$; for the composite trapezoidal rule, for example, the weight of each node is half the total length of the subintervals adjacent to it. Averaging the residuals uniformly over a non-uniform mesh would instead overweight densely refined regions, and would therefore correspond to a different effective objective.

\paragraph{Stratified sampling.}
As noted in Section~\ref{sec:quadrature}, a deterministic rule evaluates the residual at the same nodes whenever the mesh recurs, and its error biases the objective for any finite mesh. Both issues are avoided by using the refined mesh for stratified sampling instead. Let $R_j:=\int_{I_j}\refdens(t)\,\dd t$ be the reference mass of $I_j$, and allocate $n_j\geq1$ draws to each subinterval with $R_j>0$; subintervals with $R_j=0$ contribute nothing and are skipped. The total budget $N=\sum_jn_j$ must therefore be at least the number of such subintervals; otherwise, the mesh should be coarsened. Draw $T_{j1},\ldots,T_{jn_j}$ independently from the restricted density $\refdens(t)\,\mathbf 1\{t\in I_j\}/R_j$, and form
\begin{equation*}
    \widehat I^{\,\mathrm{strat}}_{\theta,\pathx}
    :=
    \sum_{j:\,R_j>0}
    \frac{R_j}{n_j}
    \sum_{k=1}^{n_j}
    \ell_{\theta,\pathx}(T_{jk}).
\end{equation*}
Each term is unbiased for the contribution of its subinterval, since
\begin{equation*}
    \E\bigl[R_j\,\ell_{\theta,\pathx}(T_{jk})\bigr]
    =
    R_j\int_{I_j}\frac{\refdens(t)}{R_j}\,\ell_{\theta,\pathx}(t)\,\dd t
    =
    \int_{I_j}\refdens(t)\,\ell_{\theta,\pathx}(t)\,\dd t,
\end{equation*}
and summing over $j$ gives $\E[\widehat I^{\,\mathrm{strat}}_{\theta,\pathx}]=I_{\theta,\pathx}$. Alternatively, $T_{jk}$ may be drawn uniformly on $I_j$ with $R_j$ replaced by $|I_j|\,\refdens(T_{jk})$; this estimator is also unbiased but has a different variance. Unbiasedness requires only that the mesh be fixed before the times are drawn: it may depend on the current model, the criticality indicators, and earlier iterations, but not on the draws themselves. Because draws in different subintervals are independent,
\begin{equation*}
    \Var\bigl(\widehat I^{\,\mathrm{strat}}_{\theta,\pathx}\bigr)
    =
    \sum_{j:\,R_j>0}\frac{R_j^2\,\sigma_j^2}{n_j},
    \qquad
    \sigma_j^2:=\Var\bigl(\ell_{\theta,\pathx}(T_{j1})\bigr),
\end{equation*}
with $T_{j1}$ drawn from the restricted density. Two consequences follow.
\begin{itemize}[leftmargin=1.5em]
    \item \emph{Stratification does not hurt.} With proportional allocation $n_j=NR_j$, assuming these are integers, the variance equals $N^{-1}\sum_jR_j\sigma_j^2$. By the law of total variance, this does not exceed the variance $N^{-1}\Var_{T\sim\refdens}(\ell_{\theta,\pathx}(T))$ of the average of $N$ independent draws from $\refdens$, whatever the mesh.
    \item \emph{Optimal allocation.} The variance has the form of the proxy error in \eqref{eq:allocation_problem}, with $a_j=R_j^2$ and $s_j=\sigma_j$. 
    \color{black}
    Proposition~\ref{prop:allocation} gives the optimal allocation $n_j\propto R_j\,\sigma_j$ when every $\sigma_j>0$. Under the constraint $n_j\geq 1$, the optimal continuous allocation is $n_j^\star=\max\{1,cR_j\sigma_j\}$, where $c\geq 0$ is chosen such that $\sum_{j:R_j>0}n_j^\star=N$, provided that at least one $R_j\sigma_j$ is positive.
    \color{black}
\end{itemize}
The within-stratum standard deviations $\sigma_j$ are unknown in practice and must be estimated. Natural sources are the residuals already evaluated during refinement (their sample standard deviation over the probes lying in $I_j$, when $I_j$ contains at least two probes), residuals cached from earlier iterations, or a learned critic such as $c_\psi$ that predicts the local spread of $\ell_\theta$. Where no reliable estimate is available, for example in a newly created subinterval, $\sigma_j$ may be replaced by that of its parent interval or by a pooled value. \color{black} Using estimated rather than exact $\sigma_j$ affects only the efficiency of the allocation, not the unbiasedness of $\widehat I^{\,\mathrm{strat}}_{\theta,\pathx}$, provided the estimates, like the mesh, are fixed before the times are drawn. With the mesh held fixed during the parameter update, as for $q_\phi$, replacing $\ell_{\theta,\pathx}$ by $g_{\theta,\pathx}$ gives an unbiased stratified estimate of the pairwise gradient.

In summary, refinement decides where the strata lie, the allocation decides how many evaluations each receives, and randomization within the strata keeps the estimate of the reference objective unbiased.
\color{black}

\color{black}
\section{What Adaptive Collocation Improves and When}
\label{app:positioning}

This appendix section states the position of the framework explicitly: what it changes, what it leaves unchanged, when its benefits should be expected, and what it cannot achieve. It complements the discussion in Section~\ref{sec:role_of_q} and the cost analysis of Appendix~\ref{app:sgd_cost}.

\paragraph{An efficiency method, not a new target.}
A new training method is usually motivated either by greater accuracy or by greater efficiency, and adaptive collocation belongs to the second category. By Theorem~\ref{thm:importance}, importance correction leaves the population objective $\mathcal L_{\mathrm{FM}}$, and hence its population minimizer $\vstar$, unchanged for every admissible proposal: with unlimited training, adaptive collocation and reference sampling aim at the same velocity field. What changes is the precision with which each training step estimates that objective, and therefore the computation needed to approach its minimizer. The claim of the framework is accordingly \emph{the same target, reached with fewer model evaluations}, or equivalently \emph{a better approximation of the same target within a fixed budget}.

\paragraph{Which part of the error is affected.}
Integrating \eqref{eq:risk_decomp} over $t\sim\refdens$ gives, for any parameters $\theta$,
\begin{equation*}
    \mathcal L_{\mathrm{FM}}(\theta)
    =
    \E\bigl\|v_\theta(X_t,t)-\vstar(X_t,t)\bigr\|_2^2
    +
    \E\bigl[\tr\SigU(X_t,t)\bigr],
\end{equation*}
with $(X_0,X_1)\sim\pi$ and $t\sim\refdens$ in both expectations. Let $\theta^\circ$ minimize $\mathcal L_{\mathrm{FM}}$ over the model class, and let $\theta_K$ be the parameters after $K$ training steps. The error of the trained model then splits into three parts:
\begin{equation*}
    \mathcal L_{\mathrm{FM}}(\theta_K)
    =
    \underbrace{\E\bigl[\tr\SigU\bigr]}_{\text{irreducible}}
    +
    \underbrace{\min_\theta\E\bigl\|v_\theta-\vstar\bigr\|_2^2}_{\text{approximation}}
    +
    \underbrace{\mathcal L_{\mathrm{FM}}(\theta_K)-\mathcal L_{\mathrm{FM}}(\theta^\circ)}_{\text{finite-budget}} .
\end{equation*}
The irreducible part is a property of the coupling $\pi$, the path $\gamma$, and the reference density $\refdens$; the approximation part is a property of the model class together with the target, that is, of $\pi$, $\gamma$, and $\refdens$; neither involves the proposal. Only the finite-budget part, the gap between where training stops and the best attainable parameters, depends on $q_\phi$, through the noise of the stochastic gradients. Adaptive collocation can reduce this part, and only this part. In non-convex training $\theta^\circ$ need not be reached at all, and the finite-budget part is then controlled through a stationarity measure, as in Proposition~\ref{prop:sgd_cost}.

\paragraph{Three quantities that should not be confused.}
The \emph{minimum value} of $\mathcal L_{\mathrm{FM}}$ is unchanged by the proposal. The \emph{expected value of the weighted per-sample loss} is also unchanged; this is precisely what unbiasedness means. What can be smaller is the \emph{reference loss after a fixed budget}, $\mathcal L_{\mathrm{FM}}(\theta_K)$, because the optimizer makes more progress with less noisy gradients. Only this third quantity reflects a benefit of adaptive collocation, and it is the quantity that future experiments should report.

\paragraph{How variance translates into savings.}
By Proposition~\ref{prop:sgd_cost}, the number of iterations sufficient to reach a given stationarity level is the sum of a deterministic term, independent of the proposal, and a noise term proportional to the per-sample gradient variance $\sigma^2$. In the noise-dominated regime, reducing $\sigma^2$ by some factor therefore reduces this budget by roughly the same factor. Propositions~\ref{prop:loss_optimal_q}, \ref{prop:grad_optimal_q} and~\ref{prop:proxy_variance} quantify how far the variance can be reduced and when a practical proposal achieves a reduction, and \eqref{eq:variance_split} identifies the floor below which no proposal can go. This is the same kind of claim made for importance sampling in stochastic optimization \citep{needell2014sgd,zhao2015importance,katharopoulos2018samples} and for the Neyman allocation of stratified sampling (Proposition~\ref{prop:allocation}).

\paragraph{When savings can be expected.}
The analysis identifies the following favourable conditions.
\begin{itemize}[leftmargin=1.5em]
    \item \emph{Uneven difficulty along paths.} The within-pair variance under reference sampling is large relative to its oracle floor when the gradient contributions of a pair are concentrated in narrow temporal windows, as near path crossings under the independent coupling, for multimodal or heavy-tailed targets, or for transports with sharp features (Section~\ref{sec:intro}).
    \item \emph{Difficulty that differs across pairs.} When different pairs are difficult at different times, no global schedule can match the oracle allocation, whereas a pair-conditioned proposal can; this is the setting in which pair-conditioning, and hence importance correction, is essential (Appendix~\ref{app:why_ic}).
    \item \emph{A large within-pair share of the variance.} The saving is limited by the share of the variance that comes from time sampling within pairs rather than from variation across pairs (Proposition~\ref{prop:sgd_cost}(iii)).
    \item \emph{The noise-dominated regime.} Small batches or tight tolerances, more precisely $B\epsilon<2\sigma^2$, for which the noise term dominates the iteration count \eqref{eq:sgd_iterations}. Because the irreducible dispersion $\tr\SigU$ keeps the per-sample variance positive even at the minimizer, this regime persists as training approaches stationarity.
    \item \emph{Cheap and informative criticality.} The overhead factor $1+c_q$ must be outweighed by the variance reduction, which favours critics, cached statistics, or coarse probes over expensive exact scores; and the induced proposal must be closer than the reference to the relevant oracle in the $\chi^2$ sense \eqref{eq:variance_improvement_condition}.
\end{itemize}

\paragraph{When savings cannot be expected.}
Conversely, the analysis identifies conditions under which little or nothing is gained.
\begin{itemize}[leftmargin=1.5em]
    \item \emph{Homogeneous difficulty.} When difficulty is spread evenly along and across paths, the oracle proposals are close to $\refdens$; the method then reduces, at best, to standard FM ($\alpha=0$ or $\eta=0$) plus its overhead.
    \item \emph{A high oracle floor.} When variation across pairs dominates, or the parameter gradient changes direction substantially along each path, even the oracle proposal leaves most of the variance in place (Section~\ref{sec:optimal_q}, \eqref{eq:variance_split}).
    \item \emph{The deterministic regime.} With very large batches or loose tolerances, $B\epsilon\geq2\sigma^2$, the deterministic term of \eqref{eq:sgd_iterations} dominates and variance reduction has little effect.
    \item \emph{The capacity-limited regime.} When accuracy is limited by the approximation part of the error, no proposal can help; only a richer model class or a different objective can.
    \item \emph{Expensive or poor criticality.} If $(1+c_q)\,\sigma^2(q)\geq\sigma^2(\refdens)$, the method costs more than it saves. A poorly estimated proposal may even increase the variance, although the safe mixture limits the increase to a factor $1/(1-\eta)$ in second moment (Proposition~\ref{prop:bounded_weights}, Corollary~\ref{cor:mixture_chi2}).
    \item \emph{Non-convex effects.} Different gradient noise can lead training to different local minima. This is not a guaranteed gain in either direction, and it is not what the framework claims.
\end{itemize}

\paragraph{Obtaining a different accuracy profile.}
If the aim is a field that is more accurate where it matters most for inference, for example in solver-critical time windows under limited capacity, the objective itself must change, not the sampler. The least intrusive change is to replace $\refdens$ by a time-only density that emphasizes those windows: by Proposition~\ref{prop:weighted_minimizer}(i), this leaves the population minimizer $\vstar$ unchanged and affects only how capacity is traded across times. This is a modelling choice separate from adaptive collocation, and the two compose naturally: $\refdens$ may be any global schedule, including the logit-normal or U-shaped schedules in common use \citep{lee2024improvingrf}, and the pair-conditioned proposal then allocates computation relative to it. By contrast, omitting the importance correction for a pair-conditioned proposal changes the minimizer itself (Appendix~\ref{app:why_ic}).

\paragraph{Relation to other lines of work.}
The framework is thus orthogonal to, and composable with, the other design choices in FM training. Couplings and paths \citep{tong2023otcfm,liu2023rectified,albergo2023stochastic,chen2024geometry} change the target $\vstar$ itself; global time schedules change $\refdens$, and hence the trade-off between times under finite capacity but not $\vstar$; inference-time step adaptation \citep{li2026catflow} changes how a fixed learned field is integrated. Adaptive collocation changes none of these. It changes only how precisely each training step estimates the objective that these choices define, and it can be applied on top of any combination of them. Variance-reduction schemes that couple evaluations across times \citep{maduabuchi2026tpc} act on the same estimator and could in principle be combined with it.

\paragraph{What a fair evaluation should measure.}
Because the claim concerns efficiency, comparisons should hold the coupling, path, reference density, and architecture fixed, and match total computation, including the overhead of constructing the proposal. Informative measurements include:
\begin{itemize}[leftmargin=1.5em]
    \item the within-pair and across-pair components of the gradient variance under $q_\phi$ and under $\refdens$;
    \item the overhead factor $c_q$;
    \item the reference loss $\mathcal L_{\mathrm{FM}}$, estimated on held-out pairs with times drawn from $\refdens$, and sample quality, both plotted against the number of model evaluations and against wall-clock time;
    \item the number of evaluations needed to reach a target loss or sample quality;
    \item sensitivity to $\eta$, $\alpha$, and the frequency with which the proposal is refreshed.
\end{itemize}
A gain at matched computation supports the claim. Equal final quality after unlimited training is the expected outcome under Theorem~\ref{thm:importance}, and is not evidence against the framework.
\color{black}

\color{black}
\section{Alternative Path Families}
\label{app:paths}

Our main development treats the transport path $\gamma$ as given and adapts only where along that path computation is allocated. This appendix section records several path families that could be combined with adaptive collocation in future work; they are neither required by the method nor contributions of this paper. Every such path must satisfy the endpoint conditions \eqref{eq:endpoint_conditions}, so that the interpolation still transports $p_0$ to $p_1$. Proposition~\ref{prop:disp_acc_relation} assumes straight conditional paths, $\dot U_t=0$, and therefore does not apply to the curved paths below, nor to straight paths traversed at non-constant speed. Retaining the term $\E[\dot U_tf(X_t)]$ in its proof adds the conditional mean $\E[\dot U_t\mid X_t=z]$ of the path acceleration to the right-hand side of \eqref{eq:disp_acc_relation}. The scores of Section~\ref{sec:criticality} and the importance correction of Theorem~\ref{thm:importance} apply unchanged.

\subsection{Cubic Hermite paths}

Given endpoint velocities $\dot\gamma_0$ and $\dot\gamma_1$, specified as functions of the pair $(x_0,x_1)$, the cubic Hermite path
\begin{equation*}
    \gamma(t)
    =
    H_{00}(t)\,x_0+H_{10}(t)\,\dot\gamma_0+H_{01}(t)\,x_1+H_{11}(t)\,\dot\gamma_1,
\end{equation*}
with the standard basis functions $H_{00}(t)=2t^3-3t^2+1$, $H_{10}(t)=t^3-2t^2+t$, $H_{01}(t)=-2t^3+3t^2$, and $H_{11}(t)=t^3-t^2$, satisfies $\gamma(0)=x_0$, $\gamma(1)=x_1$, $\partial_t\gamma(0)=\dot\gamma_0$, and $\partial_t\gamma(1)=\dot\gamma_1$. The choice $\dot\gamma_0=\dot\gamma_1=x_1-x_0$ recovers the straight path \eqref{eq:linear_path}; other choices bend the path while keeping its conditional velocity $\partial_t\gamma$ available in closed form.

\subsection{Acceleration-regularized paths}

A smooth path may be obtained by solving
\begin{equation*}
    \gamma^\star
    =
    \arg\min_{\gamma\in\mathcal A}
    \int_0^1
    \bigl(\|\dot\gamma_t\|_2^2+\lambda_{\mathrm{sm}}\|\ddot\gamma_t\|_2^2\bigr)\,\dd t,
\end{equation*}
where $\mathcal A$ is an admissible class of paths satisfying the endpoint conditions and $\lambda_{\mathrm{sm}}\geq0$ controls the acceleration penalty. If $\mathcal A$ imposes only the endpoint conditions in $\R^d$, the straight constant-speed path minimizes both terms simultaneously, so the penalty has no effect. It becomes meaningful when $\mathcal A$ imposes further requirements, such as prescribed endpoint velocities, obstacles, or the constraints below; the construction then trades transport energy against dynamical smoothness.

\subsection{Metric-aware paths}

Given a positive-definite metric tensor $G(z)$, one may define a path by minimizing the energy
\begin{equation*}
    \gamma^\star
    =
    \arg\min_{\gamma\in\mathcal A}
    \int_0^1
    \dot\gamma_t^\top G(\gamma_t)\,\dot\gamma_t\,\dd t.
\end{equation*}
Where minimizers exist, they are geodesics of $G$ traversed at constant speed with respect to $G$. The metric can encode regions or directions in state space that are expensive or undesirable to traverse, and the construction is related to flow matching on non-Euclidean spaces \citep{chen2024geometry}.

\subsection{Constrained path families}

The constraints of Section~\ref{sec:levels} can be imposed by restricting $\mathcal A$ to paths satisfying $c(\gamma(t),t)=0$ for all $t$, or corresponding inequality constraints. This requires the endpoints themselves to be admissible, $c(x_0,0)=0$ and $c(x_1,1)=0$, so the coupling $\pi$ must be supported on admissible pairs. Path design then determines which trajectories are admissible, while the proposal $q_\phi(t\mid x_0,x_1)$ determines where along an admissible trajectory computation is concentrated.

\subsection{Joint path and collocation design}

A broader extension is to parameterize the path as $\gamma_\beta$, satisfying the endpoint conditions for every $\beta$, and to adapt it jointly with the proposal $q_\phi$. Schematically, one may consider
\begin{equation*}
    \min_{\beta,\phi}
    \quad
    \mathcal J_{\mathrm{transport}}(\gamma_\beta)
    +
    \lambda_{\mathrm{joint}}\,
    \mathcal J_{\mathrm{compute}}(q_\phi;\gamma_\beta),
\end{equation*}
subject to any geometric or physical constraints. Here $\mathcal J_{\mathrm{transport}}$ measures the quality or complexity of the transport, for example the expected directional dispersion, and $\mathcal J_{\mathrm{compute}}$ measures the difficulty of learning it, for example the variance of the importance-corrected estimator under $q_\phi$. The two variables play different roles. Changing $\beta$ changes the conditional velocities and hence the target $\vstar$, so it changes the FM objective itself. Under importance correction, changing $\phi$ affects only the precision with which that objective is estimated (Theorem~\ref{thm:importance}).

This formulation emphasizes the distinction developed throughout the paper: $\gamma_\beta$ determines \emph{what transport is taken}, whereas $q_\phi$ determines \emph{where finite computation is spent learning it}. Persistent criticality that cannot be resolved efficiently by adapting $q_\phi$ alone may therefore signal that the coupling or the path family should be reconsidered (Section~\ref{sec:levels}).
\color{black}

\section{Proofs}
\label{app:proofs}

\subsection{Proof of \cref{thm:risk_decomp}}
\label{app:proof_risk_decomp}

\begin{proof}
Fix $t$ and define
\begin{equation*}
    \zeta_t
    :=
    U_t-\vstar(X_t,t).
\end{equation*}
By the \rev{definitions} of the conditional mean \rev{and covariance},
\begin{equation*}
    \E[\zeta_t\mid X_t,t]=0,
    \qquad
    \E[\|\zeta_t\|_2^2\mid X_t,t]
    =
    \tr\SigU(X_t,t).
\end{equation*}
For any measurable vector field $v$,
\begin{align*}
    \|v(X_t,t)-U_t\|_2^2
    &=
    \|v(X_t,t)-\vstar(X_t,t)-\zeta_t\|_2^2
    \\
    &=
    \|v(X_t,t)-\vstar(X_t,t)\|_2^2
    +
    \|\zeta_t\|_2^2
    \nonumber\\
    &\qquad
    -
    2
    \bigl(v(X_t,t)-\vstar(X_t,t)\bigr)^\top
    \zeta_t.
\end{align*}
\rev{Since $\E[\zeta_t\mid X_t,t]=0$, the cross term has zero conditional expectation}. Therefore, \rev{taking expectations conditional on $t$},
\begin{equation*}
    \E\!\left[
        \|v(X_t,t)-U_t\|_2^2
        \,\middle|\,
        t
    \right]
    =
    \E\!\left[
        \|v(X_t,t)-\vstar(X_t,t)\|_2^2
        \,\middle|\,
        t
    \right]
    \nonumber
    +
    \E\!\left[
        \tr\SigU(X_t,t)
        \,\middle|\,
        t
    \right],
\end{equation*}
which is \eqref{eq:risk_decomp}.
\end{proof}

\color{black}
\subsection{Proof of \cref{prop:disp_acc_relation}}\label{app:proof_disp_acc_relation}
\begin{proof}
\rev{Fix an arbitrary test function} $f\in C_c^\infty(\mathbb{R}^d)$\rev{, that is, an infinitely differentiable scalar-valued function with compact support}.

\paragraph{Continuity \rev{equation}.}
By the chain rule \rev{(with differentiation under the expectation justified by the integrability assumption)},
\begin{align}
    \dfrac{d}{dt}\E [f(X_t)] &= \E[\nabla f(X_t)^\top U_t]\label{eq:int_phi}\\
    &= \E[\nabla f(X_t)^\top \E[U_t\mid X_t]]\notag\\
    &= \int_{\mathbb{R}^d}\nabla f(z)^\top \vstar(z,t) \rho_t(z) dz.\notag
\end{align}
\rev{The second equality follows from the tower property, $\E[Y]=\E[\E[Y\mid X_t]]$ with $Y=\nabla f(X_t)^\top U_t$, together with the fact that $\nabla f(X_t)$ is a function of $X_t$ and can therefore be taken outside the inner conditional expectation; $Y$ is integrable because $\nabla f$ is bounded and $\E\|U_t\|_2<\infty$. The third equality uses $\E[\nabla f(X_t)^\top\vstar(X_t,t)]=\int\nabla f(z)^\top\vstar(z,t)\rho_t(z)\,dz$, since $\rho_t$ is the density of $X_t$.}

For each $j\in\{1,\ldots,d\}$, integration by parts gives
\begin{align}\label{eq:exp_phi_ver1}
    \int\partial_{z_j} f(z) \vstar_j(z,t) \rho_t(z) dz = - \int f(z) \partial_{z_j}(\vstar_j(z,t) \rho_t(z)) dz.
\end{align}
\rev{Indeed, by Fubini's theorem we may first integrate over $z_j$ with the remaining coordinates fixed. One-dimensional integration by parts then gives
\[
    \int_{-\infty}^{\infty}\partial_{z_j}f\,(\vstar_j\rho_t)\,dz_j
    =
    \Bigl[f\,\vstar_j\rho_t\Bigr]_{z_j=-\infty}^{z_j=\infty}
    -
    \int_{-\infty}^{\infty}f\,\partial_{z_j}(\vstar_j\rho_t)\,dz_j,
\]
and the boundary term vanishes because $f$ has compact support, so that $f\,\vstar_j\rho_t=0$ for $|z_j|$ sufficiently large.} Here, $z_j$ denotes the $j$th coordinate of $z$, and $\vstar_j$ denotes the $j$th component of $\vstar$. \rev{Summing \eqref{eq:exp_phi_ver1} over $j$ and using $\nabla f^\top\vstar\rho_t=\sum_j\partial_{z_j}f\,\vstar_j\rho_t$ and $\sum_j\partial_{z_j}(\vstar_j\rho_t)=\nabla_z\cdot(\rho_t\vstar)$, we obtain
\[
    \dfrac{d}{dt}\E[f(X_t)]
    =
    -\int f(z)\,\nabla_z\cdot\{\vstar(z,t)\rho_t(z)\}\,dz.
\]}

The left-hand side of \eqref{eq:int_phi} can also be written as
\begin{align}
    \dfrac{d}{dt}\E [f(X_t)] &= \dfrac{d}{dt}\int_{\mathbb{R}^d}f(z)\rho_t(z)dz\notag\\
    &= \int f(z) \partial_t\rho_t(z)dz, \label{eq:exp_phi_ver2}
\end{align}
\rev{where differentiation under the integral is permitted because $f$ is bounded with compact support and $\partial_t\rho_t$ is continuous, hence bounded on that support.}
\rev{Equating the two expressions for $\frac{d}{dt}\E[f(X_t)]$}, we obtain
\[
    \int f(z) [\partial_t\rho_t(z) + \nabla_z \cdot \{\vstar(z,t) \rho_t(z)\}]dz = 0 .
\]
Since this holds for all $f\in C_c^\infty(\mathbb{R}^d)$, the continuity equation \rev{follows}:
\[
\partial_t\rho_t(z) + \nabla_z \cdot \{\vstar(z,t) \rho_t(z)\} = 0.
\]

\paragraph{Dispersion-acceleration \rev{identity}.}
For straight conditional paths, $\dot U_t=0$. Hence\rev{,} by the chain rule,
\begin{align}\label{eq:exp_u_phi}
    \dfrac{d}{dt} \E[U_t f(X_t)] = \E [U_t U_t^\top \nabla f(X_t)]\rev{.}
\end{align}
By the definition of $\SigU$,
\[
\SigU(X_t,t) = \E [U_t U_t^\top \mid X_t] - \vstar{\vstar}^\top.
\]
Therefore,
\begin{align*}
    \E [U_t U_t^\top \nabla f(X_t)]
    &= \E [\E[U_t U_t^\top\mid X_t] \nabla f(X_t)]\\
    &= \E [(\SigU(X_t,t) +\vstar{\vstar}^\top)\nabla f(X_t)]\\
    &= \int (\SigU +\vstar{\vstar}^\top)\nabla_z f(z) \rho_t(z) dz.
\end{align*}
Applying integration by parts componentwise gives
\begin{align*}
    \int (\SigU +\vstar{\vstar}^\top)\nabla_z f(z) \rho_t(z) dz  = - \int f(z)  \nabla_z \cdot\{ (\SigU +\vstar{\vstar}^\top)\rho_t(z)\} dz\rev{.}
\end{align*}

On the other hand, the left-hand side of \eqref{eq:exp_u_phi} can be written as
\begin{align*}
    \dfrac{d}{dt} \E[U_t f(X_t)] &= \dfrac{d}{dt} \E[f(X_t) \E[U_t \mid X_t]]\\
    &= \dfrac{d}{dt}\E[f(X_t) \vstar(X_t,t)]\\
    &= \dfrac{d}{dt}\int_{\mathbb{R}^d} f(z)\vstar(z,t) \rho_t(z) dz\\
    &= \int f(z) \partial_t (\vstar(z,t) \rho_t(z)) dz.
\end{align*}
It follows that
\[
 \int f(z)[\nabla_z \cdot\{ (\SigU +\vstar{\vstar}^\top)\rho_t(z)\} + \partial_t (\vstar \rho_t(z)) ]\,dz = 0.
\]
Since this holds for all $f\in C_c^\infty(\mathbb{R}^d)$,
\begin{align}\label{eq:mo_iden}
    \nabla_z \cdot\{\rho_t(z) (\SigU +\vstar{\vstar}^\top)\} + \partial_t (\rho_t(z)\vstar ) = 0.
\end{align}

Using
\[
 \partial_t(\rho_t\vstar) = \rho_t\partial_t\vstar + \vstar\partial_t\rho_t
\]
and
\[
 \nabla_z \cdot(\rho_t\vstar{\vstar}^\top ) = \vstar\, \nabla_z \cdot(\rho_t\vstar) + \rho_t J_{\vstar}\vstar,
\]
equation \eqref{eq:mo_iden} becomes
\[
\rho_t(\partial_t \vstar + J_{\vstar}  \vstar) + \vstar [\partial_t\rho_t + \nabla_z\cdot(\rho_t\vstar)] + \nabla_z \cdot (\rho_t \SigU)= 0.
\]
The middle term vanishes by the continuity equation. Hence,
\[
\rho_t(\partial_t \vstar + J_{\vstar}  \vstar) + \nabla_z \cdot (\rho_t \SigU)= 0.
\]
Since
\[
    \astar:=\partial_t \vstar + J_{\vstar}\vstar,
\]
we obtain
\begin{align*}
    \astar(z,t) = -\dfrac{1}{\rho_t(z)} \nabla_z\cdot (\rho_t(z) \SigU(z,t)),
\end{align*}
where $\rho_t(z)>0$.

\end{proof}
\color{black}

\subsection{Proof of \cref{thm:importance}}
\label{app:proof_importance}

\begin{proof}
Fix a source-target pair $\pathx=(x_0,x_1)$. Under the support condition in \eqref{eq:support_condition},
\begin{align*}
    &\E_{T\sim q_\phi(\cdot\mid\pathx)}
    \left[
        \frac{\refdens(T)}
             {q_\phi(T\mid\pathx)}
        \ell_{\theta,\pathx}(T)
    \right]
    \\
    &\qquad=
    \int_0^1
    q_\phi(t\mid\pathx)
    \frac{\refdens(t)}
         {q_\phi(t\mid\pathx)}
    \ell_{\theta,\pathx}(t)
    \dd t
    \\
    &\qquad=
    \int_0^1
    \refdens(t)
    \ell_{\theta,\pathx}(t)
    \dd t.
\end{align*}
Taking \rev{expectations} over $\pathx\sim\pi$ recovers the reference FM objective in \eqref{eq:fm_objective_intro}, yielding \eqref{eq:importance_loss}.
\end{proof}

\subsection{Proof of \cref{prop:bounded_weights}}
\label{app:proof_bounded_weights}

\begin{proof}
Fix a source-target pair $\pathx=(x_0,x_1)$. From \eqref{eq:mixture_q},
\begin{equation*}
    q_{\eta,\phi}(t\mid\pathx)
    =
    (1-\eta)\refdens(t)
    +
    \eta\widetilde q_\phi(t\mid\pathx)
    \geq
    (1-\eta)\refdens(t),
\end{equation*}
because $\widetilde q_\phi$ is nonnegative.

\rev{\emph{Part~(i).} Since $\eta<1$, the lower bound gives $q_{\eta,\phi}(t\mid\pathx)>0$ wherever $\refdens(t)>0$, which is the support condition \eqref{eq:support_condition}. Moreover, $q_{\eta,\phi}(\cdot\mid\pathx)$ is nonnegative and integrates to one, being a convex combination of the two densities $\refdens$ and $\widetilde q_\phi(\cdot\mid\pathx)$. Neither property requires $\widetilde q_\phi$ itself to satisfy the support condition. Part~(i) therefore follows from Theorem~\ref{thm:importance}.}

\rev{\emph{Part~(ii).}} For every $t$ in the support of $\refdens$, \rev{dividing $\refdens(t)$ by the lower bound on $q_{\eta,\phi}(t\mid\pathx)$ gives}
\begin{equation*}
    0
    \leq
    \frac{\refdens(t)}
         {q_{\eta,\phi}(t\mid\pathx)}
    \leq
    \rev{\frac{\refdens(t)}{(1-\eta)\refdens(t)}
    =}
    \frac{1}{1-\eta},
\end{equation*}
\rev{where the lower bound holds because both densities are nonnegative.} This proves \eqref{eq:weight_bound}.

\rev{\emph{Part~(iii).} Write $w(t):=\refdens(t)/q_{\eta,\phi}(t\mid\pathx)$ for $t$ with $\refdens(t)>0$, and $w(t):=0$ otherwise. By part~(i), $q_{\eta,\phi}(t\mid\pathx)>0$ wherever $\refdens(t)>0$, so $w$ is well defined and finite. Since $T$ has density $q_{\eta,\phi}(\cdot\mid\pathx)$ on $[0,1]$, the definition of expectation gives
\begin{equation*}
    \E_{T\sim q_{\eta,\phi}}\!\left[w(T)^2\,\ell_{\theta,\pathx}(T)^2\,\middle|\,\pathx\right]
    =
    \int_0^1 q_{\eta,\phi}(t\mid\pathx)\,w(t)^2\,\ell_{\theta,\pathx}(t)^2\,\dd t .
\end{equation*}
We simplify the integrand pointwise. Where $\refdens(t)>0$, one factor of $w(t)$ cancels the proposal density:
\begin{equation*}
    q_{\eta,\phi}(t\mid\pathx)\,w(t)^2
    =
    q_{\eta,\phi}(t\mid\pathx)\,
    \frac{\refdens(t)}{q_{\eta,\phi}(t\mid\pathx)}\,
    w(t)
    =
    \refdens(t)\,w(t).
\end{equation*}
Where $\refdens(t)=0$, both sides vanish because $w(t)=0$. Hence the identity $q_{\eta,\phi}\,w^2=\refdens\,w$ holds for every $t\in[0,1]$, and
\begin{equation*}
    \E_{T\sim q_{\eta,\phi}}\!\left[w(T)^2\,\ell_{\theta,\pathx}(T)^2\,\middle|\,\pathx\right]
    =
    \int_0^1 \refdens(t)\,w(t)\,\ell_{\theta,\pathx}(t)^2\,\dd t .
\end{equation*}
The integrand is a product of nonnegative factors, and by part~(ii), $w(t)\leq 1/(1-\eta)$ wherever $\refdens(t)>0$. Bounding $w(t)$ by this constant can therefore only increase the integral, and the constant may be taken outside:
\begin{equation*}
    \int_0^1 \refdens(t)\,w(t)\,\ell_{\theta,\pathx}(t)^2\,\dd t
    \leq
    \frac{1}{1-\eta}
    \int_0^1 \refdens(t)\,\ell_{\theta,\pathx}(t)^2\,\dd t
    =
    \frac{1}{1-\eta}\,
    \E_{T\sim\refdens}\!\left[\ell_{\theta,\pathx}(T)^2\,\middle|\,\pathx\right],
\end{equation*}
where the final equality holds because $\refdens$ is the density of $T$ under reference sampling. Combining the last two displays proves part~(iii). In particular, \textit{the second moment of the corrected estimator is finite whenever that of the residual under reference sampling is finite}.}

\rev{\emph{Variance comparison.} By part~(i), the corrected estimator $w(T)\,\ell_{\theta,\pathx}(T)$ with $T\sim q_{\eta,\phi}(\cdot\mid\pathx)$ and the unweighted residual $\ell_{\theta,\pathx}(T)$ with $T\sim\refdens$ have the same mean, $I_{\theta,\pathx}$, defined in \eqref{eq:pair_loss_integral}. Subtracting $I_{\theta,\pathx}^2$ from both sides of part~(iii) and using $1/(1-\eta)-1=\eta/(1-\eta)$ gives
\begin{equation*}
    \Var_{T\sim q_{\eta,\phi}}\!\left(w(T)\,\ell_{\theta,\pathx}(T)\,\middle|\,\pathx\right)
    \leq
    \Var_{T\sim\refdens}\!\left(\ell_{\theta,\pathx}(T)\,\middle|\,\pathx\right)
    +
    \frac{\eta}{1-\eta}\,
    \E_{T\sim\refdens}\!\left[\ell_{\theta,\pathx}(T)^2\,\middle|\,\pathx\right],
\end{equation*}
so that the worst-case increase in variance relative to reference sampling vanishes as $\eta\to0$.}
\end{proof}

\subsection{Proof of \cref{prop:allocation}}
\label{app:proof_allocation}

\begin{proof}
\rev{We first recall the quantities involved. Space-time is partitioned into regions $\mathcal B_1,\ldots,\mathcal B_J$. For each region $\mathcal B_j$, $a_j>0$ is its reference importance, $s_j^2=\E[\tr\SigU(X_t,t)\mid(X_t,t)\in \mathcal B_j]>0$ is its average conditional velocity variance, and $n_j>0$ is the number of local velocity observations allocated to it. The allocation must satisfy the budget constraint $\sum_{j=1}^J n_j=N$, and its quality is measured by the proxy estimation error
\begin{equation*}
    \mathcal E
    =
    \sum_{j=1}^J\frac{a_j s_j^2}{n_j}.
\end{equation*}
Each term $a_j s_j^2/n_j$ is the variance $s_j^2/n_j$ of a local mean estimated from $n_j$ observations, cf.~\eqref{eq:sample_mean_cov}, weighted by the importance $a_j$ of the region.

The proof proceeds in two steps: we first derive a lower bound on $\mathcal E$ that holds for every feasible allocation, and then show that the allocation \eqref{eq:neyman_like} attains it.

\emph{Step 1: a lower bound.} Recall the Cauchy--Schwarz inequality: for any vectors $u,v\in\R^J$,
\begin{equation*}
    \Bigl(\sum_{j=1}^J u_j v_j\Bigr)^2
    \leq
    \Bigl(\sum_{j=1}^J u_j^2\Bigr)
    \Bigl(\sum_{j=1}^J v_j^2\Bigr),
\end{equation*}
with equality if and only if $u$ and $v$ are linearly dependent. We apply it with
\begin{equation*}
    u_j=\frac{\sqrt{a_j}\,s_j}{\sqrt{n_j}},
    \qquad
    v_j=\sqrt{n_j},
    \qquad
    j=1,\ldots,J,
\end{equation*}
which are well defined because $a_j$, $s_j$, and $n_j$ are positive. These vectors are chosen so that their product removes the dependence on $n_j$, while their squared norms reproduce the two quantities appearing in the problem:
\begin{equation*}
    u_j v_j=\sqrt{a_j}\,s_j,
    \qquad
    \sum_{j=1}^J u_j^2=\sum_{j=1}^J\frac{a_j s_j^2}{n_j}=\mathcal E,
    \qquad
    \sum_{j=1}^J v_j^2=\sum_{j=1}^J n_j=N.
\end{equation*}
Substituting into the Cauchy--Schwarz inequality gives}
\begin{align*}
    \left(
        \sum_{j=1}^J
        \sqrt{a_j}\,s_j
    \right)^2
    &=
    \left(
        \sum_{j=1}^J
        \frac{\sqrt{a_j}\,s_j}{\sqrt{n_j}}
        \sqrt{n_j}
    \right)^2
    \\
    &\leq
    \left(
        \sum_{j=1}^J
        \frac{a_js_j^2}{n_j}
    \right)
    \left(
        \sum_{j=1}^J n_j
    \right)
    \\
    &=
    \rev{\mathcal E\cdot N,}
\end{align*}
\rev{where the first equality simply writes $\sqrt{a_j}\,s_j=u_jv_j$, the inequality is Cauchy--Schwarz, and the final equality uses the definition of $\mathcal E$ for the first factor and the budget constraint for the second.} Therefore,
\begin{equation*}
    \mathcal E
    \geq
    \frac{
        \left(
            \sum_{j=1}^J
            \sqrt{a_j}\,s_j
        \right)^2
    }{N}
    \rev{.}
\end{equation*}
\rev{The right-hand side depends only on the problem data $a_j$, $s_j$, and $N$, and not on the allocation, so this lower bound holds for every feasible choice of $n_1,\ldots,n_J$.

\emph{Step 2: the bound is attained.} Since $v\neq0$, equality in Cauchy--Schwarz holds if and only if $u=c\,v$ for some scalar $c$, that is,}
\begin{equation*}
    \frac{\sqrt{a_j}\,s_j}{\sqrt{n_j}}
    \rev{=c}\,
    \sqrt{n_j},
    \rev{\qquad j=1,\ldots,J,}
\end{equation*}
or equivalently,
\begin{equation*}
    n_j
    \rev{=\frac{1}{c}}\,
    \sqrt{a_j}\,s_j\rev{,}
\end{equation*}
\rev{where $c>0$ because both sides of the preceding equation are positive.} Imposing $\sum_{j=1}^J n_j=N$ \rev{determines the constant, $1/c=N/\sum_{k=1}^J\sqrt{a_k}\,s_k$, and} gives
\begin{equation*}
    n_j
    =
    N
    \frac{\sqrt{a_j}\,s_j}
         {\sum_{k=1}^J\sqrt{a_k}\,s_k},
\end{equation*}
which is \eqref{eq:neyman_like}. \rev{This allocation is feasible: each $n_j$ is positive and the $n_j$ sum to $N$. Since it achieves equality in Step~1, it attains the lower bound and is therefore a minimizer; and since equality in Cauchy--Schwarz requires exactly this proportionality, it is the unique minimizer. The minimal proxy error is
\begin{equation*}
    \mathcal E_{\min}
    =
    \frac{1}{N}
    \Bigl(\sum_{j=1}^J\sqrt{a_j}\,s_j\Bigr)^2 .
\end{equation*}
Finally, the assumption $s_j>0$ is what guarantees $n_j>0$ for every region; if some $s_j$ were zero, \eqref{eq:neyman_like} would assign that region no observations, which is consistent with the absence of directional dispersion there but falls outside the constraint $n_j>0$ in the proposition.}
\end{proof}

\subsection{Proof of \cref{prop:loss_optimal_q}}
\label{app:proof_loss_optimal_q}

\begin{proof}
Fix $\pathx$ and define the nonnegative function
\begin{equation*}
    f_{\theta,\pathx}(t)
    :=
    \refdens(t)\ell_{\theta,\pathx}(t).
\end{equation*}
Then
\begin{equation*}
    I_{\theta,\pathx}
    =
    \int_0^1
    f_{\theta,\pathx}(t)
    \dd t
    >0.
\end{equation*}
For an admissible proposal $q(\cdot\mid\pathx)$,
\begin{align*}
    \E\!\left[
        \widehat I_{\theta,\pathx}^{\,2}
        \,\middle|\,
        \pathx
    \right]
    &=
    \int_0^1
    \frac{
        f_{\theta,\pathx}(t)^2
    }{
        q(t\mid\pathx)
    }
    \dd t.
\end{align*}
Applying \rev{Cauchy--Schwarz},
\begin{align*}
    I_{\theta,\pathx}^2
    &=
    \left(
        \int_0^1
        \frac{f_{\theta,\pathx}(t)}
             {\sqrt{q(t\mid\pathx)}}
        \sqrt{q(t\mid\pathx)}
        \dd t
    \right)^2
    \\
    &\leq
    \left(
        \int_0^1
        \frac{
            f_{\theta,\pathx}(t)^2
        }{
            q(t\mid\pathx)
        }
        \dd t
    \right)
    \left(
        \int_0^1
        q(t\mid\pathx)
        \dd t
    \right)
    \\
    &=
    \E\!\left[
        \widehat I_{\theta,\pathx}^{\,2}
        \,\middle|\,
        \pathx
    \right].
\end{align*}
\rev{Equality holds if and only if}
\begin{equation*}
    q(t\mid\pathx)
    \propto
    f_{\theta,\pathx}(t)
    =
    \refdens(t)\ell_{\theta,\pathx}(t)
\end{equation*}
\rev{for almost every $t\in[0,1]$; in particular, $q$ must vanish wherever $f_{\theta,\pathx}$ does.} Normalization therefore gives
\begin{equation*}
    q^\star_{\mathrm{loss}}(t\mid\pathx)
    =
    \frac{
        \refdens(t)\ell_{\theta,\pathx}(t)
    }{
        I_{\theta,\pathx}
    },
\end{equation*}
which is \eqref{eq:q_loss_optimal}. Since
$\E[\widehat I_{\theta,\pathx}\mid\pathx]=I_{\theta,\pathx}$
is independent of $q$, minimizing the second moment also minimizes the conditional variance. Under $q^\star_{\mathrm{loss}}$, the importance-weighted estimator equals $I_{\theta,\pathx}$ almost surely, so the minimum conditional variance is zero.
\end{proof}

\subsection{Proof of \cref{prop:grad_optimal_q}}
\label{app:proof_grad_optimal_q}

\begin{proof}
Fix $\pathx$ and define
\begin{equation*}
    h_{\theta,\pathx}(t)
    :=
    \refdens(t)
    \|g_{\theta,\pathx}(t)\|_2,
\end{equation*}
together with
\begin{equation*}
    A_{\theta,\pathx}
    =
    \int_0^1
    h_{\theta,\pathx}(t)
    \dd t.
\end{equation*}
The conditional second moment of the importance-weighted gradient is
\begin{align*}
    \E\!\left[
        \|\widehat g_{\theta,\pathx}\|_2^2
        \,\middle|\,
        \pathx
    \right]
    &=
    \int_0^1
    \frac{
        \refdens(t)^2
        \|g_{\theta,\pathx}(t)\|_2^2
    }{
        q(t\mid\pathx)
    }
    \dd t
    \\
    &=
    \int_0^1
    \frac{
        h_{\theta,\pathx}(t)^2
    }{
        q(t\mid\pathx)
    }
    \dd t.
\end{align*}
By \rev{Cauchy--Schwarz},
\begin{equation*}
    A_{\theta,\pathx}^2
    \leq
    \int_0^1
    \frac{
        h_{\theta,\pathx}(t)^2
    }{
        q(t\mid\pathx)
    }
    \dd t,
\end{equation*}
with equality \rev{if and only if}
\begin{equation*}
    q(t\mid\pathx)
    \propto
    h_{\theta,\pathx}(t)
\end{equation*}
\rev{for almost every $t\in[0,1]$}.
Normalizing yields
\begin{equation*}
    q^\star_{\mathrm{grad}}(t\mid\pathx)
    =
    \frac{
        \refdens(t)\|g_{\theta,\pathx}(t)\|_2
    }{
        A_{\theta,\pathx}
    },
\end{equation*}
which is \eqref{eq:q_grad_optimal}. Because
$\E[\widehat g_{\theta,\pathx}\mid\pathx]$
does not depend on $q$, minimizing this second moment also minimizes
$\tr\Cov(\widehat g_{\theta,\pathx}\mid\pathx)$.
\end{proof}

\subsection{Proof of \cref{prop:proxy_variance}}
\label{app:proof_proxy_variance}

\begin{proof}
Fix $\pathx$ and write
\begin{equation*}
    f_{\theta,\pathx}(t)
    :=
    \refdens(t)\ell_{\theta,\pathx}(t).
\end{equation*}
From \eqref{eq:q_loss_optimal},
\begin{equation*}
    q^\star_{\mathrm{loss}}(t\mid\pathx)
    =
    \frac{
        f_{\theta,\pathx}(t)
    }{
        I_{\theta,\pathx}
    }.
\end{equation*}
For any admissible proposal $q$,
\begin{align*}
    \E\!\left[
        \widehat I_{\theta,\pathx}^{\,2}
        \,\middle|\,
        \pathx
    \right]
    &=
    \int_0^1
    \frac{
        f_{\theta,\pathx}(t)^2
    }{
        q(t\mid\pathx)
    }
    \dd t
    \\
    &=
    I_{\theta,\pathx}^2
    \int_0^1
    \frac{
        q^\star_{\mathrm{loss}}(t\mid\pathx)^2
    }{
        q(t\mid\pathx)
    }
    \dd t.
\end{align*}
By the definition of the chi-squared divergence,
\begin{align*}
    \chi^2\!\left(
        q^\star_{\mathrm{loss}}
        \,\middle\|\,
        q
    \right)
    &=
    \int_0^1
    \frac{
        \bigl(q^\star_{\mathrm{loss}}(t)-q(t)\bigr)^2
    }{
        q(t)
    }
    \dd t
    \\
    &=
    \int_0^1
    \frac{
        q^\star_{\mathrm{loss}}(t)^2
    }{
        q(t)
    }
    \dd t
    -1,
\end{align*}
where the dependence on $\pathx$ is suppressed in the second display. Hence
\begin{equation*}
    \E\!\left[
        \widehat I_{\theta,\pathx}^{\,2}
        \,\middle|\,
        \pathx
    \right]
    =
    I_{\theta,\pathx}^2
    \left[
        1+
        \chi^2\!\left(
            q^\star_{\mathrm{loss}}(\cdot\mid\pathx)
            \,\middle\|\,
            q(\cdot\mid\pathx)
        \right)
    \right].
\end{equation*}
Since
\begin{equation*}
    \E[
        \widehat I_{\theta,\pathx}
        \mid
        \pathx
    ]
    =
    I_{\theta,\pathx},
\end{equation*}
subtracting the squared mean gives
\begin{equation*}
    \Var\!\left(
        \widehat I_{\theta,\pathx}
        \,\middle|\,
        \pathx
    \right)
    =
    I_{\theta,\pathx}^2
    \chi^2\!\left(
        q^\star_{\mathrm{loss}}(\cdot\mid\pathx)
        \,\middle\|\,
        q(\cdot\mid\pathx)
    \right),
\end{equation*}
which is \eqref{eq:variance_chi2}. Comparing this expression for
$q$ and for the reference density $\refdens$ immediately gives
\eqref{eq:variance_improvement_condition}.
\end{proof}

\subsection{Derivation of the gradient variance relation in \eqref{eq:gradient_chi2}}
\label{app:derivation_gradient_chi2}

\begin{proof}
Using
\begin{equation*}
    q^\star_{\mathrm{grad}}(t\mid\pathx)
    =
    \frac{
        \refdens(t)\|g_{\theta,\pathx}(t)\|_2
    }{
        A_{\theta,\pathx}
    },
\end{equation*}
we obtain
\begin{align*}
    \E\!\left[
        \|\widehat g_{\theta,\pathx}\|_2^2
        \,\middle|\,
        \pathx
    \right]
    &=
    \int_0^1
    \frac{
        \refdens(t)^2
        \|g_{\theta,\pathx}(t)\|_2^2
    }{
        q(t\mid\pathx)
    }
    \dd t
    \\
    &=
    A_{\theta,\pathx}^2
    \int_0^1
    \frac{
        q^\star_{\mathrm{grad}}(t\mid\pathx)^2
    }{
        q(t\mid\pathx)
    }
    \dd t
    \\
    &=
    A_{\theta,\pathx}^2
    \left[
        1+
        \chi^2\!\left(
            q^\star_{\mathrm{grad}}(\cdot\mid\pathx)
            \,\middle\|\,
            q(\cdot\mid\pathx)
        \right)
    \right],
\end{align*}
which is \eqref{eq:gradient_chi2}.
\end{proof}

\end{document}